%% file: main.tex
\pdfoutput=1
\documentclass{article}

\PassOptionsToPackage{numbers,square,sort&compress}{natbib}
\usepackage[main, final]{neurips_2026}

\title{\titlelong}

\input{preamble.tex}

\input{commands.tex}

\author{%
  Johannes V. S. Busch\thanks{corresponding author}\hspace{0.4em} and Roberto Calandra\\
  Learning, Adaptive Systems, and Robotics (LASR) Lab\\
  TU Dresden, Germany \\
  \texttt{\{jbusch, rcalandra\}@lasr.org}\\
}

\begin{document}

\maketitle
\setcounter{footnote}{0}

\begin{abstract}
  \input{0_abstract}
\end{abstract}

\section{Introduction}
	
	\input{1_introduction.tex}

\section{Background}
\label{sec:background}

	\input{2_background.tex}

\section{Related Work}
\label{sec:related-work}

	\input{3_related-work.tex}

\section{Temperature-Guided Diffusion Planning} 
\label{sec:approach}

	\input{4_approach.tex}

\section{Experiments And Results}
\label{sec:results}

	\input{5_results.tex}

\section{Limitations And Future Work}
\label{sec:limitations}

	\input{6_limitations.tex}

\section{Conclusion}
\label{sec:conclusion}

	\input{7_conclusion.tex}

\begin{ack}
\input{99_acknowledgments.tex}
\end{ack}

\bibliographystyle{abbrvnat}
\bibliography{references.bib}

\newpage
\appendix
\input{999_appendices}

\end{document}

%% file: preamble.tex
\usepackage[english]{babel}

\usepackage[utf8]{inputenc} %
\usepackage[T1]{fontenc}    %

\usepackage{graphicx}
\usepackage{xcolor}
\usepackage{microtype}
\usepackage{animate}
\usepackage{epsfig} 				%
\usepackage{epstopdf}
\usepackage{booktabs}
\usepackage{tabularx}
\usepackage{enumitem}

\usepackage{listings}
\usepackage{color}
\usepackage{nameref}
\usepackage{hyperref}
\usepackage{amsmath}	 			%
\usepackage{amssymb}  				%
\usepackage{amsfonts}
\usepackage{nicefrac}

\usepackage{dsfont}			%
\usepackage{mathtools}

\usepackage{epigraph}
\usepackage{lscape}
\usepackage[]{nomencl}				%
\usepackage{algorithm}
\usepackage[algo2e,ruled,vlined]{algorithm2e}
\usepackage{multicol}
\usepackage{multirow}
\usepackage{etoolbox}

\usepackage{caption}
\usepackage{subcaption}
\usepackage{wrapfig}

\usepackage{siunitx}

\usepackage{floatflt}

\usepackage{url}

\usepackage{enumitem}

\usepackage{dcolumn}

%% file: commands.tex
\newcommand{\email}[1]{\href{mailto:#1}{\nolinkurl{#1}}}

\def\tabref#1{Table~\ref{#1}}
\def\Tabref#1{Table~\ref{#1}}
\def\figref#1{Figure~\ref{#1}}
\def\Figref#1{Figure~\ref{#1}}

\def\secref#1{Section~\ref{#1}}

\def\appref#1{Appendix~\ref{#1}}
\def\Appref#1{Appendix~\ref{#1}}
\def\twoapprefs#1#2{Appendices~\ref{#1} and \ref{#2}}

\def\eqref#1{Equation~\ref{#1}}
\renewcommand{\eqref}[1]{Equation~\ref{#1}}

\newcommand{\titlelong}[0]{Temperature Guidance For Robust Reward Conditioning In Diffusion Planning}

\newcommand{\website}[0]{\url{https://github.com/lasr-lab/tgdp}}

%% file: 0_abstract.tex
Diffusion planners enable long-horizon planning through a generative process over full trajectories, mitigating compounding errors of autoregressive methods while handling multimodal futures.
Reward conditioning via classifier-free guidance (CFG) yields high-performing plans but is brittle with respect to per-task hyperparameter choices, limiting its scalability.
Our analysis reveals that guidance performance hinges on careful adaptation to the data manifold and reward distribution, contributing to CFG's hyperparameter fragility.
We propose temperature-guided diffusion planning (TGDP), which adapts CFG to self-calibrate to these characteristics through temperature-conditioned sample reweighting during training and adaptive guidance at inference.
TGDP mitigates the hyperparameter fragility of CFG and achieves competitive performance across standard benchmarks without per-task tuning, thus enabling more robust and practical diffusion-based planning.

%% file: 1_introduction.tex
Model-based decision-making approaches use world models to plan action sequences and predict their outcomes in imagination.
While they offer better sample efficiency and cross-task generalization than their model-free counterparts, they are often hindered by inaccuracies in learned models.
These can lead to compounding errors during multi-step predictions, resulting in unrealistic plans~\citep{chua_deep_2018}. 
Furthermore, objective mismatch, where the training objective of predicting the future is misaligned with the goal of obtaining high returns, can exacerbate these issues~\citep{lambert_objective_2020}. 
Recent advances in diffusion planners for offline reinforcement learning (e.g.,~\citet{ajay_is_2023}) have demonstrated remarkable success in overcoming these limitations by reimagining planning as generative modeling over trajectory distributions. 
They leverage diffusion models to generate globally coherent, long-horizon plans at once without iterative unrolling.
During inference, the learned diffusion planner can be guided---via classifier guidance (CG)~\citep{dhariwal_diffusion_2021} or classifier-free guidance (CFG)~\citep{ho_classifier-free_2022}---to sample trajectories that achieve state-of-the-art performance on diverse reward-driven benchmarks.
While CG allows for simpler integration with post hoc constraints, CFG is easier to train and deploy and has emerged as the predominant approach in image generation, matching CG's sample quality~\citep{ho_classifier-free_2022}.
However, reward conditioning via CFG is brittle with respect to hyperparameter choices and requires per-task online tuning, undermining offline reinforcement learning's promise of avoiding expensive and risky experimentation prior to deployment.

To address this limitation, we extend CFG for reward-conditioned diffusion planning by introducing a mechanism that adapts guidance to dataset characteristics.
During training, rather than conditioning the diffusion model on trajectory returns, we weight batch samples according to their discounted returns and a randomly sampled temperature.
At inference, conditioning on temperature enables generation of trajectories with targeted performance levels without task-specific calibration of the conditioning input. 
Following conventional CFG methodology, we linearly combine unconditional and conditional denoising predictions via a scaling parameter, which in CFG necessitates meticulous tuning.
We identify ``overguidance'', wherein non-convex prediction combinations divert generated samples away from the data manifold, and ``underguidance'', where insufficient scaling fails to steer sampling toward high-reward distribution tails, as dual failure modes.
To mitigate these, our framework adaptively scales guidance, amplifying it toward high-reward regions while limiting it where it would leave the data manifold.
We term this approach temperature-guided diffusion planning (TGDP).
Empirical results show that TGDP is robust to hyperparameter choices, matching per-task performance of other guidance methods while optimizing a single configuration across the D4RL locomotion benchmark~\citep{fu_d4rl_2020}.
The same configuration largely transfers to other benchmarks and another planner architecture.
More broadly, temperature guidance offers a robust mechanism for reward conditioning in diffusion planning, reducing the burden of per-task hyperparameter tuning.
Our contributions are:
\begin{enumerate}[itemsep=-1pt, topsep=-1pt]
    \item A temperature-based variant of CFG that combines temperature-weighted training with a guide scale adapting to the alignment of denoising predictions throughout sampling.
    \item A theoretical and experimental analysis of the failure modes of ``underguidance'' and ``overguidance'', which contribute to the hyperparameter brittleness of CFG.
    \item Empirical evidence that TGDP increases hyperparameter robustness and reduces tuning effort, with default settings largely competitive across benchmarks and architectures.
\end{enumerate}

%% file: 2_background.tex
\paragraph{Offline reinforcement learning}
Sequential decision making is often formalized as a Markov Decision Process, defined by \((\mathcal{S}, \mathcal{A}, \mathcal{T}, \mathcal{R}, \gamma)\). Here, \(\mathcal{S}\) denotes the set of states, \(\mathcal{A}\) the set of actions, \(\mathcal{T}(s_{t+1}|s_t,a_t)\) the transition dynamics, \(\mathcal{R}(s_t,a_t)\) the reward function, and \(\gamma \in [0,1)\) the discount factor. The goal is to find a policy that maximizes the expected discounted return \(\mathbb{E}\left[\sum_{t=0}^\infty \gamma^t \mathcal{R}(s_t, a_t)\right]\).
\textit{Reinforcement learning} (RL) methods address this by  allowing agents to interact with the environment, thus learning through trial and error to optimize long-term rewards~\citep{sutton_reinforcement_2018}. 
However, acquiring sufficient experience through online interaction can be expensive or unsafe in many real-world scenarios.
\textit{Offline RL} bypasses environment interaction by learning from offline datasets of suboptimal demonstrations \(\mathcal{D} = \{(s_i,a_i,r_i)\}\), while recovering high-return behaviors that can surpass the demonstrated trajectories~\citep{kumar_conservative_2020, fujimoto_off-policy_2019}. 
This facilitates cost‑efficient deployment of high‑performing policies in real‑world systems without risky online exploration.
\paragraph{Diffusion generative models}
Diffusion models are a class of generative models that achieve impressive performance in complex domains like image generation~\citep{ho_classifier-free_2022,dhariwal_diffusion_2021}.
They learn to sample from a data distribution through an iterative denoising process that reverses a predefined noise corruption procedure. 
We adopt the formulation of \citet{karras_elucidating_2022} for the case of \(s(t) = 1\) and \(\sigma(t) = t\).
The forward process gradually adds Gaussian noise to data \(\mathbf{x}_0 \sim p_{data}\) according to a noise schedule \(\sigma(t)\) to obtain a noised sample \(\mathbf{x}_t = \mathbf{x}_0 + \sigma(t)\cdot\mathbf{n},\; \mathbf{n}\sim \mathcal{N}(\boldsymbol{0},\boldsymbol{I})\).
A neural network \( D_\theta(\mathbf{x}_t; \sigma)\) is trained to predict the original sample by minimizing the weighted mean-squared error
\begin{equation}\label{eq:edm-denoising-loss}
    \mathcal{L} = \mathbb{E}_{\mathbf{x},\mathbf{n},\sigma}\left[\lambda(\sigma)\cdot\|D_\theta(\mathbf{x} + \sigma\cdot\mathbf{n}; \sigma) - \mathbf{x}\|_2^2\right],
\end{equation}
where \(\lambda(\sigma)\) weighs the noise levels.
During inference, samples are generated through initializing \(\mathbf{x}_T \sim \mathcal{N}(\boldsymbol{0}, \sigma^2(T)\cdot \boldsymbol{I})\)
and solving the reverse-time differential equation from \(T\) to \(0\)
\begin{equation}\label{eq:edm-probability-flow-ode}
\frac{d\mathbf{x}}{dt} = - \sigma \cdot \nabla_\mathbf{x}\log p^{\sigma}(\mathbf{x})\approx \frac{\mathbf{x} - D_\theta(\mathbf{x};\sigma)}{\sigma}\,.
\end{equation} 
Guidance enables control over the generation process:
\textit{Classifier Guidance}~\citep{dhariwal_diffusion_2021} trains an additional classifier \(p_\rho(c|\mathbf{x}, \sigma)\) to predict sample properties \(c\) (e.g., class labels) at different noise levels and follows its gradients during denoising: \(
\nabla_\mathbf{x}\log \hat{p}^\sigma(\mathbf{x}|c) = \nabla_\mathbf{x}\log p^\sigma(\mathbf{x}) + s \cdot \nabla_\mathbf{x} \log p^\sigma(c|\mathbf{x})\).
\textit{Classifier‐Free Guidance} (CFG) trains a single conditional denoising network \(D_\theta(\mathbf{x};\sigma,c)\). 
At training, the condition is randomly dropped (replaced by a null token \(\emptyset\)) so that the network learns both conditional and unconditional denoising. 
At inference, the model is evaluated twice per step: with a target condition (\(c\)) and without it (\(\emptyset\)) and the outputs are linearly combined via a guide scale \(s\)
\begin{equation}\label{eq:cfg-target-combination}
\hat{D}_\theta(\mathbf{x};\sigma,c)
= (1 - s)\cdot D_\theta(\mathbf{x};\sigma,\emptyset)
+ s\cdot D_\theta(\mathbf{x};\sigma,c)\,.
\end{equation}
In practice, optimal performance often occurs for \(s>1\), suggesting an interpretation of adding a vector in guidance direction to the unconditional target rather than simple interpolation.
For optimal performance, \(s\) has to be independently tuned for each task.
CFG is widely adopted for its superior balance of performance and implementation simplicity~\citep{ho_classifier-free_2022}.
\paragraph{Diffusion models for decision making}
Recent work leverages the ability of diffusion models to sample from complex, multimodal distributions and generate coherent, high-dimensional samples in a variety of decision-making contexts.
In \citet{zhu_diffusion_2023} approaches were broadly categorized into three subfields: 
\textit{Diffusion policies} replace simpler policy representations (e.g., Gaussian policies) to capture multimodal action distributions (e.g., \citet{chen_offline_2023}).
\textit{Diffusion data synthesizers} generate synthetic datasets to support other learning processes (e.g., \citet{alonso_diffusion_2024}).
\textit{Diffusion planners} treat plan generation as a trajectory-level denoising problem, sampling full sequences of states~\citep{ajay_is_2023, li_hierarchical_2023, dong_diffuserlite_2024, lu_what_2025}, actions~\citep{chi_diffusion_2025}, or state–action pairs~\citep{janner_planning_2022, liang_adaptdiffuser_2023, lee_refining_2023} over a fixed horizon \(H\).

\begin{wrapfigure}{R}{0.65\linewidth}
    \vspace{-\intextsep}
    \centering
    \includegraphics[width=\linewidth]{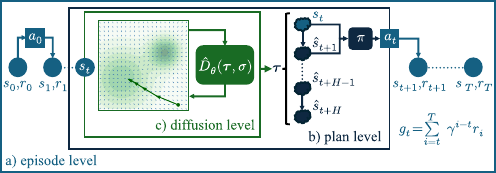}
    \caption{Operational levels of diffusion planning. a) Episode: full rollouts of repeated planning and environment interaction. b) Plan: samples obtained through iterative denoising. c) Diffusion: score function of the plan distribution/targets in data space.}
    \label{fig:diffusion-planning-operational-levels}
\end{wrapfigure}
\Figref{fig:diffusion-planning-operational-levels} illustrates a diffusion planner that plans in state space and generates actions via an inverse dynamics model. 
The figure delineates three distinct operational levels of the diffusion planner: \textit{a)~episode level}, which encompasses episodes consisting of repeated interactions between the agent and the environment; \textit{b)~plan level}, where imagined future state trajectories are generated at each decision step; and \textit{c)~diffusion level}, which concerns the iterative denoising process used to sample these plans.
By treating planning as a generative process over full trajectories, diffusion planners refine all plan segments in parallel, capturing long-range dependencies and complex state-action interactions. 
This reduces error accumulation common in autoregressive schemes while modeling rich, multimodal future distributions.
Diffusion planners typically execute plans in a receding-horizon fashion to account for unexpected events or inaccuracies in the prediction.
To ground the diffusion model in the agent’s current context, many methods employ inpainting conditioning---where a part of the sample is fixed to known values~\citep{janner_planning_2022, ajay_is_2023, li_hierarchical_2023,dong_diffuserlite_2024,lee_refining_2023,liang_adaptdiffuser_2023}.
Many approaches use temporal abstraction or hierarchies to improve long-horizon planning:
HDMI~\citep{li_hierarchical_2023} uses hierarchical subgoal generation; DiffuserLite~\citep{dong_diffuserlite_2024}, coarse-to-fine refinement; and Diffusion Veteran~\citep{lu_what_2025}, jump-step planning.

%% file: 3_related-work.tex
To maximize rewards, diffusion planners rely on guidance paradigms to bias the generation process towards high-reward subspaces of the data distribution.
To this end, previous works have adopted CG~\citep{janner_planning_2022, liang_adaptdiffuser_2023, lee_refining_2023} or CFG~\citep{ajay_is_2023, li_hierarchical_2023,dong_diffuserlite_2024} to empower diffusion planners to synthesize trajectories that are not only coherent and feasible, but also aligned with the reward signal. 
Despite CFG’s prevalence in other domains (e.g., image synthesis), many works in the decision-making context make use of CG~\citep{lu_what_2025}.
However, as classifiers are not explicitly trained to yield meaningful gradients, they risk exploiting ``shortcuts'' in their predictions, leading to suboptimal gradient directions that degrade sample quality~\citep{dieleman_guidance_2022}.
To counterbalance this, \citet{janner_planning_2022} employ relatively weak CG and use the learned classifier to select the most promising plan from an ensemble.
Like CG, CFG shows considerable brittleness, requiring extensive hyperparameter tuning tailored to each specific task~\citep{ajay_is_2023, dong_cleandiffuser_2024, dong_diffuserlite_2024, lu_what_2025}. 
One explanation, as noted by \citet{lu_what_2025}, is that the optimal conditioning value for CFG may shift throughout an episode, since the range of achievable future rewards can vary significantly depending on the agent’s progress. 
Yet, in practice, CFG relies on a fixed target value, potentially leading to misaligned state context and return conditions and yielding unrealistic plans.

Infeasible behaviors resulting from manifold deviation are a recognized challenge in guided diffusion planning.
Common practice constrains denoising targets to marginals via simple clipping; however, this often fails to produce meaningful behaviors and may bias samples towards boundary values~\citep{lou_reflected_2023}.
Advanced approaches address manifold deviation in various ways:
by predicting plan feasibility---through stability estimation under renoising and subsequent denoising steps~\citep{lee_refining_2023} or via exploratory value estimates~\citep{liu_curiosity-diffuser_2025}---and using these predictions to guide sampling toward the data manifold; 
by replacing the classifier's MSE loss with a contrastive energy-based objective that enables exact and stable classifier guidance estimation~\citep{lu_contrastive_2023};
by leveraging human feedback during generation to steer samples away from implausible or low-quality regions~\citep{wang_inference-time_2025};
by generating plan ensembles and using tree-based state aggregation to identify and prioritize reliable states through consensus-based weighting~\citep{feng_resisting_2024};
or by locally approximating the data tangent space and projecting denoising targets onto it during sampling to enforce manifold consistency~\citep{lee_local_2025}.

Recent work proposes Monte-Carlo sample selection (MCSS) to bypass guidance entirely, instead generating diverse, unbiased trajectory ensembles and selecting high-reward candidates via a classifier~\citep{lu_what_2025}. 
However, its success hinges on the generative model’s coverage: the ensemble must contain expert-like trajectories to ensure high-reward samples. 
This makes MCSS effectiveness tightly coupled to the data distribution. 
Furthermore, generating large plan ensembles escalates computational demands.
To address MCSS's high test-time compute requirements, \citet{ki_prior-guided_2025} propose Prior Guidance~(PG), which learns a state-conditioned prior distribution that replaces the standard Gaussian initialization. 
By leveraging the bijectivity of deterministic DDIM sampling, PG trains the prior to initialize samples in latent regions that reliably decode towards high-return trajectories, eliminating multi-candidate evaluation at inference at the cost of an additional training stage with its own task-specific hyperparameters.
Tree-Guided Diffusion Planner~(TDP)~\citep{jeon_tree-guided_2025} improves on MCSS's coverage limitation with a bi-level, training-free tree search over a user-specified guide function. 
Parent trajectories are generated via particle guidance, a repulsive kernel term that pushes samples apart to diversify control-state dimensions (those with zero guide-function gradient), while observation-state dimensions (non-zero gradient) are steered by ordinary gradient guidance toward the reward. 
Each parent is then refined via sub-tree expansion, where a trajectory is produced by renoising a randomly chosen suffix and re-denoising it under gradient guidance, with the prefix held fixed. 
This yields candidates that are both more diverse and more concentrated in high-performing regions than the base generative model's unconditional coverage would provide.
The final trajectory is then selected as the highest-scoring leaf among the resulting set of parent and child candidates.
TDP outperforms MCSS on several tasks with complex non-convex or non-differentiable reward landscapes, but requires per-task tuning of several guidance-related hyperparameters and the specification of a guide function and a differentiable surrogate for the gradient-guidance step.

%% file: 4_approach.tex
\begin{wrapfigure}[23]{r}{0.65\linewidth}
    \vspace{-\intextsep}
    \centering
    \includegraphics{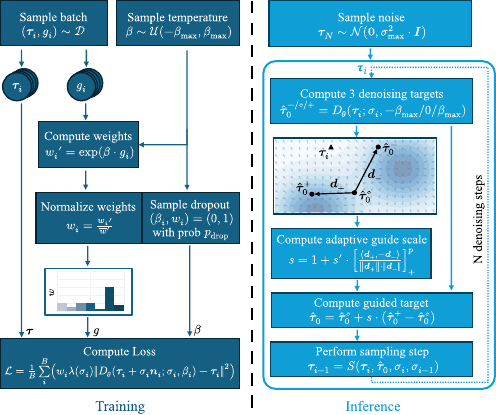}
    \caption{Overview of TGDP. Left: during training, samples are weighted by randomly drawn temperatures. Right: during inference, temperature-conditioned and unconditional denoising targets are combined into an adaptive guidance mechanism.}
    \label{fig:tgdp-training-inference-overview}
\end{wrapfigure}
We present temperature-guided diffusion planning (TGDP), a method designed to mitigate classifier-free guidance's (CFG) reliance on tuning its two primary hyperparameters---the conditioning input and the guide scale---by integrating temperature as a central control mechanism.
First, we describe the temperature-weighted training scheme and analyze the sampling distribution induced by temperature conditioning. 
Next, we propose to guide sampling through a temperature-conditioned CFG variant.
We examine how the data manifold and return distribution affect the guidance mechanism, giving rise to the pathologies of \textit{underguidance}, where guide scales are too weak to guide samples to the long tail of the return distribution, and \textit{overguidance}, where overly strong guide scales push samples off the data distribution.
We conclude by introducing a dynamic adaptation approach tailored to these characteristics.
To progressively motivate our design decisions, we first explain each component's intuition and realization, then discuss qualitative evaluations to illustrate its effect.
\Figref{fig:tgdp-training-inference-overview} visualizes training and inference in TGDP.
Derivations appear in \appref{app:formalization}, additional qualitative evaluations in \appref{app:qualitative-analysis}, and pseudocode in \appref{subapp:implementation-algorithm}.

\paragraph{Temperature-weighted training}
We propose a temperature-weighted training scheme that decouples conditioning from fixed return targets. 
For each batch, a temperature \(\beta\) is sampled uniformly from \([-\beta_\text{max}, \beta_\text{max}]\) and provided to the network as an auxiliary input.
During training, for a batch of samples \(\boldsymbol{\tau}_i\) and normalized discounted returns \(g_i\) (zero mean, unit variance across the full dataset), each sample is assigned an importance weight \(w(\beta, g_i)\).
In analogy to CFG's dropout probability, each sample's temperature is set to zero and its weight to one with probability \(p_\text{drop}\).
To prevent high-temperature batches from dominating the loss, we normalize the weights to average to one
\begin{equation}
    w(\beta, g_i) = \frac{b\cdot w'(\beta,g_i)}{\sum_{j=0}^{b-1}w'(\beta,g_j)}\,, w'(\beta,g_i) = \exp(\beta\cdot g_i
    )\label{eq:temperature-sample-weights}\,,
\end{equation}
where \(b\) is the number of samples in the batch of size \(B\) whose temperature was not dropped.
At inference, plan generation solves \eqref{eq:edm-probability-flow-ode}, with denoising targets \(D_\theta(\boldsymbol{\tau};\sigma,\beta_\text{target})\).
This temperature-modulated reweighting progressively emphasizes trajectories aligned with the return objective for \(\beta_\text{target}>0\), deemphasizes them for \(\beta_\text{target}<0\), and yields no reweighting at \(\beta_\text{target}=0\).
As detailed in \appref{subapp:formalization-skewing-by-reweighting} this yields a sampling distribution \(\tilde{p}(\boldsymbol{\tau})\propto p(\boldsymbol{\tau}) \cdot \mathbb{E}_{g\sim p(g|\boldsymbol{\tau})}(\exp(\beta_\text{target}\cdot g))\).
Prior methods that condition on a specific target return risk out-of-distribution sampling when desired returns conflict with the system’s current contextual constraints, potentially inducing unstable or suboptimal behaviors---a limitation typically mitigated via task-specific optimization of the conditioning input. 
In contrast, temperature conditioning reallocates probability mass toward higher-return subspaces without imposing exact return values, thereby reducing misalignment between return targets and environmental context.

\begin{figure}[t]
    \centering
    \includegraphics{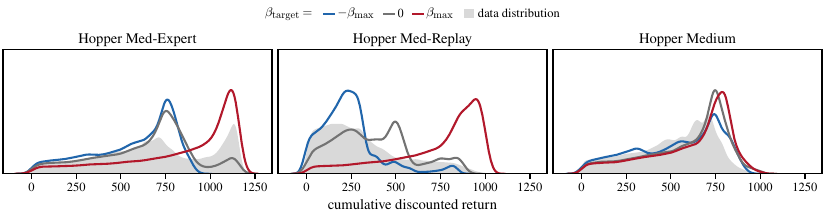}
    \caption{Distribution of cumulative discounted returns for the D4RL hopper datasets (shaded) and for data generated via environment interaction under varying temperatures \(\beta_\text{target}\). Temperature conditioning reallocates probability mass towards behavioral modes of high/low performance, but fails to consistently push behaviors to the high-return tail of the data distribution.}
    \label{fig:return-distribution-hopper}
\end{figure}

To illustrate the effect of temperature conditioning, \figref{fig:return-distribution-hopper} shows the distributions of cumulative discounted returns for the three hopper datasets from the D4RL locomotion suite (shaded) and discounted return distributions of collected experiences for different temperatures \(\beta_\text{target} \in \{-\beta_{\text{max}},0,\beta_{\text{max}}\}\). 
The \textit{medium} dataset encompasses trajectories of intermediate performance; \textit{medium-expert}, a mixture of intermediate and expert behaviors; and \textit{medium-replay} is a sequence of improving behaviors up to intermediate performance.
Further dataset details are in \appref{app:environment-details}.
Crucially, temperature conditioning skews the plan distribution (level b in \figref{fig:diffusion-planning-operational-levels}), not the episode returns directly (level a). 
Optimal performance therefore necessitates highly consistent sampling of optimal plans throughout full episodes, as few bad decisions may strongly decrease returns.
Even when the dynamics would allow recovery, the planner will likely keep sampling low-performing plans once the agent reaches states where only low-performing behavior has support in the data.
The results demonstrate that varying temperature settings bias sampled plans toward low- or high-return data subspaces with dataset-specific effects: 
In \textit{medium-expert}, high temperature selects the expert mode, whereas both zero and low temperature remain in the medium mode, presumably because a single poor plan can drop a closed-loop rollout out of the expert mode.
For \textit{medium-replay}, high temperature approximately recovers the medium mode, while low temperature yields very low returns as behaviors are sampled from the low-performing tail of the replay mode.
In the \textit{medium} dataset, temperature conditioning has limited effect and is unable to reliably bias sampling towards peak performance.
Altogether, temperature conditioning seems to be able to coarsely select a mode of the data distribution but fails to consistently push behaviors towards its high-performing long tail.
This is further supported by the quantitative evaluation of the influence of temperature conditioning in \appref{subapp:analysis-temperature-reweighting}.

\paragraph{Temperature-guided sampling}
CFG combines unbiased and biased predictions via a guide scale \(s\), which must be tuned carefully per dataset to achieve optimal planning performance (see \eqref{eq:cfg-target-combination}).
We similarly combine predictions to steer samples towards high returns using
\begin{equation}\label{eq:temperature-guided-target}
\hat{D}_\theta(\boldsymbol{\tau};\sigma) = (1-s) \cdot D_\theta(\boldsymbol{\tau}; \sigma, 0) + s \cdot D_\theta(\boldsymbol{\tau}; \sigma, \beta_\text{max})\,,
\end{equation}
which can be interpreted as adding a scaled guidance vector to the unbiased target.
Previous studies observed that datasets that mix experience from different policies (medium-expert and medium-replay) often require smaller guide scales \(s\) than single-policy ones (medium)~\citep{dong_cleandiffuser_2024}, consistent with our \tabref{tab:results-guidance-mechanisms-locomotion}.
We illustrate in \appref{subapp:formalization-guidance-with-reweights} that this divergence stems from differences in how unconditional and conditional denoising targets interact, contingent on the latent geometry of the learned distribution and the shift induced through reweighting:
During \textit{intra-mode} guidance, where targets are constrained to the same compact component of the data distribution, the guidance vector approximately aligns with local gradients of the discounted return.
This permits strong scaling along the value gradient within the mode, with the guide scale \(s\) approximately acting as a multiplicative factor on the temperature \(\beta_\text{max}\). 
Here, overly conservative scales risk \textit{underguidance}, failing to sufficiently exploit latent return gradients and yielding suboptimal plans.
During \textit{inter-mode} guidance, where targets reside on spatially disjoint components, guidance vectors may not represent meaningful directions in data space, prohibiting aggressive extrapolation of denoising targets.
Here, large guide scales risk \textit{overguidance}, diverting samples away from the data manifold and yielding infeasible plans.
Consequently, the guide scale \(s\) must be set to match each dataset.

\begin{figure}[t]
  \centering
  \includegraphics{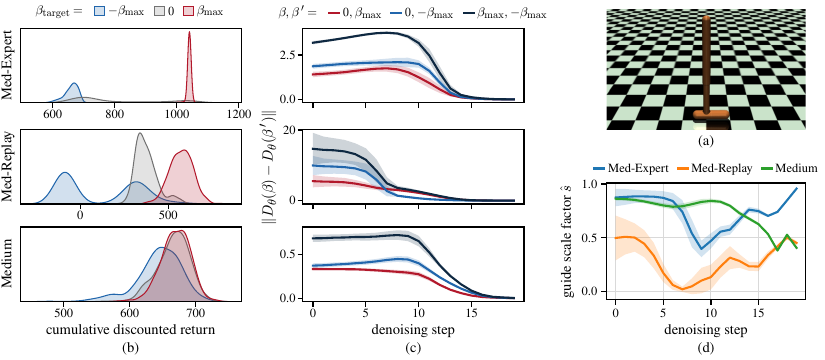}
  \caption{(a) Initial hopper state. (b) Distributions of cumulative discounted return of potential futures starting from (a) for different datasets and temperatures \(\beta_\text{target}\). (c) Pairwise Euclidean distances of temperature-conditioned denoising targets. (d) Adaptive guide scale factor based on collinearity of denoising targets. The strength of guidance crucially depends on whether unbiased and conditioned predictions originate from the same or different probabilistic modes on the data manifold.}
  \label{fig:guidance-regimes-hopper}
\end{figure}

To illustrate this, \figref{fig:guidance-regimes-hopper}b shows the distribution over predicted discounted future return of an ensemble of sampled plans (level b in \figref{fig:diffusion-planning-operational-levels}), from the initial state in \figref{fig:guidance-regimes-hopper}a, where all policies have support, for the three hopper datasets and for different conditioning temperatures. 
For the multi-policy datasets, conditioning aligns denoising targets with different behavioral modes, such that the guidance vectors connect potentially disjoint components. 
This is reflected as large magnitudes in \figref{fig:guidance-regimes-hopper}c, which shows the distributions of pairwise Euclidean distances between the denoising targets \(D_\theta(\boldsymbol{\tau}; \sigma, \beta),\;\beta\in\{-\beta_\text{max},0,\beta_\text{max}\}\) throughout a denoising process (level c in \figref{fig:diffusion-planning-operational-levels}).
Here, the guide scale \(s\) should be chosen carefully to avoid overguidance.
Conversely, the single-mode dataset yields denoising targets from the same mode, resulting in smaller guidance vectors that align with the gradients of the return surface as showcased in \appref{subapp:analysis-value-gradient-ascent}.
Here, large guide scales exploit the latent return gradients and avoid underguidance.
This is further supported by our experiments in \appref{subapp:analysis-static-guide-scale}, where we show that some datasets necessitate high guide scales to reach maximal performance, whereas others show steep performance drops due to excessive guidance.

\paragraph{Adaptive guide scales}
We now propose temperature conditioning across return regimes to dynamically estimate guidance sensitivity, enabling adaptive scaling to mitigate under/overguidance.
As detailed in \appref{subapp:formalization-adaptive-guidance}, under a smooth return surface (\appref{subapp:analysis-value-surfaces-behavioral-modes}), denoising targets conditioned on different temperatures exhibit approximate collinearity when confined to the same probabilistic mode. 
Conversely, targets originating from distinct modes generally violate collinearity.
From these geometric considerations we propose an adaptive guide scale based on cosine similarity
\begin{align}\label{eq:adaptive-guide-scale}
\begin{split}
    s(\boldsymbol{\tau}) &:= 1 + s' \cdot  \underbrace{\left[ \frac{\langle \mathbf{d}_+(\boldsymbol{\tau}), -\mathbf{d}_-(\boldsymbol{\tau}) \rangle}{\|\mathbf{d}_+(\boldsymbol{\tau})\| \cdot \|\mathbf{d}_-(\boldsymbol{\tau})\|} \right]_+^p}_{:=\hat{s}(\boldsymbol{\tau})}\,,\,\mathbf{d}_{\pm}(\boldsymbol{\tau}) := D_\theta(\boldsymbol{\tau};\pm\beta_\text{max}) - D_\theta(\boldsymbol{\tau};0) \,,
\end{split}
\end{align}
where \([\cdot]_+ := \max(0,\cdot)\) restricts guidance amplification to anti-aligned \(\mathbf{d}_+\) and \(\mathbf{d}_-\), and \(s'\) and \(p\) are hyperparameters that define the range of the guidance signal and the strength of attenuation from non-collinearity, respectively.
Note that we have omitted \(\sigma\) for conciseness.
Other collinearity measures based on geometric projections yielded comparable results.
This adaptive guidance mechanism incurs additional computational cost, requiring an additional function evaluation (low, zero, and high temperature) over the two in CFG (conditional and unconditional).

\Figref{fig:guidance-regimes-hopper}d shows the distribution of \(\hat{s}(\boldsymbol{\tau},\sigma)\) throughout the denoising process for the potential futures from the state shown in \figref{fig:guidance-regimes-hopper}a for the three datasets.
Notably, there appear to be critical timepoints during the denoising process at which probabilistic modes diverge, manifesting as drops in the collinearity \(\hat{s}\) of the guidance vectors. 
This supports our earlier conjecture regarding the existence of two qualitatively distinct regimes: intra-mode and inter-mode guidance.
When such mode separation is detected, our method adaptively reduces the guide scale, thus preventing overguidance, while permitting stronger guidance when steering toward the long tail of the return distribution within a single mode.
This reduces reliance on fixed guide scales, which inherently struggle to optimally exploit return gradients while preventing manifold deviation.
Adaptive guidance thus mitigates the burden of per-dataset tuning of the static guide scale.

The full TGDP algorithm combines temperature-weighted training in \eqref{eq:temperature-sample-weights} with temperature-conditioned guidance in \eqref{eq:temperature-guided-target}, and the adaptive guide scale in \eqref{eq:adaptive-guide-scale}.
Ablations to isolate individual contributions of components and highlight their synergistic effects appear in \appref{subapp:experiments-component-ablation}.
\Appref{subapp:analysis-mode-separation} illustrates the full mechanism on individual start states.

%% file: 5_results.tex
We here show experimental evaluation of TGDP.
Models were trained for 1M steps on an NVIDIA GeForce RTX 4090 or H100 GPU. 
Training takes about two hours for our default settings; evaluating 100 episodes of 1000 decision steps each takes two minutes.
Additional experiments and ablations appear in \appref{app:additional-experiments}, parameter settings in \appref{subapp:implementation-parameter-settings} and dataset details in \appref{app:environment-details}.\footnote{Code is available at \website{}.}

\paragraph{Comparison of guidance mechanisms}\label{sec:results-guidance-comparison}
\begin{table*}[t]
\centering
\caption{Guidance methods on D4RL locomotion: performance, cost per planning step, and per-task hyperparameters (CG: guide scale \(s_\text{CG}\) and number \(k\) of final denoising steps without classifier gradient; CFG and CFG+MCSS: guide scale \(s_\text{CFG}\) and normalized target return \(c\)), tuned with Optuna~\citep{akiba_optuna_2019} over 100 trials on one of the five training runs. MCSS and CFG+MCSS use \(n = 50\) and \(n = 25\) samples; TGDP uses its default hyperparameters. \(D_\mathrm{fw}\), \(C_\mathrm{fw}\): denoiser and classifier forward cost; \(C_\mathrm{bw}\): classifier backward cost. Mean ± standard error over five trainings $\times$ 300 evaluations; higher is better. Best per row in \textbf{bold}; within 5\% of the best \underline{underlined}. TGDP is the only method that shows strong performance at low compute cost and without per-task tuning of hyperparameters.}
\footnotesize
\setlength{\tabcolsep}{3.5pt}
\resizebox{\textwidth}{!}{%
\begin{tabular}{ll@{\hspace{12pt}}r@{\hspace{6pt}}r@{\,$\mid$\,}l@{\hspace{12pt}}c@{\hspace{12pt}}r@{\hspace{6pt}}r@{\,$\mid$\,}l@{\hspace{12pt}}r@{\hspace{6pt}}r@{\,$\mid$\,}l@{\hspace{12pt}}c}
\toprule
 & & \multicolumn{3}{c}{\textbf{CG}} & \textbf{MCSS} & \multicolumn{3}{c}{\textbf{CFG}} & \multicolumn{3}{c}{\textbf{CFG+MCSS}} & \textbf{TGDP} \\
\cmidrule(lr){3-5} \cmidrule(lr){6-6} \cmidrule(lr){7-9} \cmidrule(lr){10-12} \cmidrule(lr){13-13}
\multicolumn{2}{r}{Cost per planning step:}
 & \multicolumn{3}{c}{\(20 D_{\mathrm{fw}} {+} (20{-}k)(C_{\mathrm{fw}} {+} C_{\mathrm{bw}})\)}
 & \(1000 D_{\mathrm{fw}} {+} 50 C_\mathrm{fw}\)
 & \multicolumn{3}{c}{\(40 D_{\mathrm{fw}}\)}
 & \multicolumn{3}{c}{\(1000 D_{\mathrm{fw}} {+} 25 C_\mathrm{fw}\)}
 & \(60 D_{\mathrm{fw}}\) \\
\multicolumn{2}{r}{Tuned per task:} & \multicolumn{3}{c}{yes} & no & \multicolumn{3}{c}{yes} & \multicolumn{3}{c}{yes} & no \\
\midrule
\textbf{Environment} & \textbf{Dataset} & Value & \(s_\text{CG}\) & \(k\) & Value & Value & \(s_\text{CFG}\) & \(c\) & Value & \(s_\text{CFG}\) & \(c\) & Value \\
\midrule
\multirow{3}{*}{Halfcheetah}
 & Med-Expert & \underline{93.6 ± 0.1} & 1.1e$-$2 & 8 & \underline{90.7 ± 0.1} & \textbf{94.1 ± 0.1} & 1.5 & 1.01 & \underline{93.9 ± 0.1} & 2.0 & 1.00 & \underline{92.8 ± 0.1} \\
 & Med-Replay & 35.9 ± 0.2 & 6.2e$-$1 & 9 & 41.0 ± 0.0 & \textbf{43.7 ± 0.1} & 1.4 & 0.95 & \underline{43.5 ± 0.1} & 1.6 & 0.95 & \underline{43.0 ± 0.1} \\
 & Medium     & 44.6 ± 0.0 & 7.9e$-$2 & 4 & 42.7 ± 0.1 & \textbf{48.8 ± 0.0} & 6.3 & 0.97 & \underline{46.7 ± 0.1} & 4.6 & 1.00 & 45.2 ± 0.0 \\
\midrule
\multirow{3}{*}{Hopper}
 & Med-Expert & \underline{110.5 ± 0.1} & 2.1e$-$2 & 6 & \underline{108.3 ± 0.3} & \underline{111.4 ± 0.1} & 4.9 & 0.94 & \textbf{111.5 ± 0.1} & 4.0 & 0.95 & \underline{110.6 ± 0.1} \\
 & Med-Replay & 54.1 ± 0.7 & 7.5e$-$2 & 4 & 90.9 ± 0.3 & \underline{95.0 ± 0.2} & 1.3 & 0.92 & \underline{96.0 ± 0.0} & 1.5 & 0.90 & \textbf{96.1 ± 0.0} \\
 & Medium     & \underline{94.4 ± 0.2} & 6.4e$-$1 & 1 & 67.4 ± 0.4 & \underline{97.5 ± 0.2} & 6.4 & 0.85 & 93.0 ± 0.3 & 6.0 & 0.90 & \textbf{98.0 ± 0.1} \\
\midrule
\multirow{3}{*}{Walker2D}
 & Med-Expert & \underline{107.8 ± 0.1} & 7.2e$-$2 & 10 & \underline{107.7 ± 0.1} & \underline{108.8 ± 0.1} & 0.6 & 1.02 & \textbf{109.7 ± 0.0} & 0.5 & 1.00 & \underline{108.5 ± 0.0} \\
 & Med-Replay & 53.3 ± 0.7 & 2.2e$-$1 & 6 & 70.1 ± 0.5 & 74.6 ± 0.5 & 1.7 & 0.90 & \underline{75.4 ± 0.5} & 1.5 & 0.90 & \textbf{79.0 ± 0.4} \\
 & Medium     & \underline{77.2 ± 0.4} & 2.0e$-$1 & 6 & 77.1 ± 0.3 & \underline{79.2 ± 0.3} & 5.0 & 0.91 & \textbf{81.2 ± 0.2} & 6.0 & 0.90 & \underline{78.3 ± 0.3} \\
\midrule
 & \textbf{Average} & 74.6 & \multicolumn{2}{c}{} & 77.3 & \textbf{83.7} & \multicolumn{2}{c}{} & \underline{83.4} & \multicolumn{2}{c}{} & \underline{83.5} \\
\bottomrule
\end{tabular}%
}
\label{tab:results-guidance-mechanisms-locomotion}
\end{table*}
\begin{figure*}
    \centering
    \includegraphics[width=\textwidth]{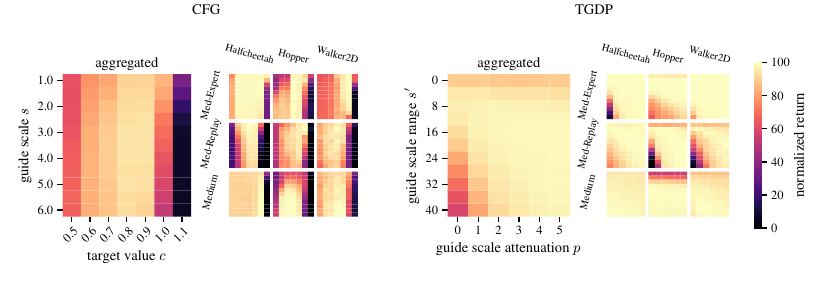}
    \caption{Hyperparameter grids of sampling parameters for CFG (left) and TGDP (right) on individual locomotion environments and aggregated across tasks. Colors show mean episode return normalized to the per‑task maximum, averaged over three trainings × 300 evaluations; higher is better. CFG's brittle per-task hyperparameter optima prevent a single configuration that consistently reaches high performance. TGDP’s adaptive mechanism mitigates brittleness and yields broad high‑performing regions, enabling unified defaults that reach \(\sim99\%\) of the observed per-task maxima on average.}
    \label{fig:hp-grid-cfg-vs-tgdp-locomotion}
\end{figure*}%
We first compare our temperature-guided diffusion planning~(TGDP) approach against other conditioning approaches: classifier guidance~(CG), Monte-Carlo sample selection~(MCSS), classifier-free guidance with explicit return conditioning~(CFG), and the combination of the latter two~(CFG+MCSS).
For a fair comparison, we alter only the guidance mechanism and keep all other experimental settings identical.
The exception is MCSS, which relies on high sample diversity and thus skips low-temperature sampling.
For CG, CFG, and CFG+MCSS we optimize the sampling hyperparameters per task: guide scale \(s_\text{CG}\) and the number \(k\) of final denoising steps without classifier gradient for CG, and guide scale \(s_\text{CFG}\) and conditioning input \(c\) for CFG and for CFG+MCSS at a fixed \(n=25\). MCSS and TGDP use a single configuration throughout (\(n=50\); \(\beta_\text{max}=3\), \(s'=20\), \(p=4\)).
\Tabref{tab:results-guidance-mechanisms-locomotion} compares performance, sampling complexity, and optimal hyperparameters on the D4RL locomotion benchmark.
Hyperparameters were tuned with Optuna~\citep{akiba_optuna_2019} over 100 trials on one training run.
MCSS and TGDP show stable performance across reasonable settings, whereas locating the narrow per-task optima of CG, CFG, and CFG+MCSS requires significantly more trials (see \appref{subapp:experiments-hpo-burden}).
Empirically, TGDP performs on par with CFG and CFG+MCSS and outperforms CG and MCSS, with MCSS struggling in regimes where high‑return behavior has weak support under the dataset.
For computational analysis, let \(D_\mathrm{fw}\) and  \(C_\mathrm{fw}\) denote the forward‑pass costs of the diffusion model and classifier, respectively, and let \(C_\mathrm{bw}\) denote the classifier’s backward‑pass cost. 
TGDP increases CFG's sampling cost by 50\%, due to an additional evaluation for the adaptive guidance. 
CG is typically more expensive as it requires forward and backward passes of the classifier to obtain gradients, and MCSS and CFG+MCSS are the most compute‑intensive owing to their linear scaling from parallel planning of \(n\) futures.
Further evaluations of trading off TGDP's task performance and inference cost are in \appref{subapp:experiments-runtime-tradeoffs}.

To investigate TGDP's hyperparameter robustness, we analyze cross‐task performance sensitivity. 
\Figref{fig:hp-grid-cfg-vs-tgdp-locomotion} displays hyperparameter grids for CFG (guide scale \(s_\text{CFG}\), target value \(c\); left) and TGDP (guide scale range \(s'\), guide scale attenuation \(p\); right), showing individual D4RL locomotion task performance and task‐aggregated results.
Here, TGDP's temperature hyperparameter is not swept over but fixed to \(\beta_\text{max}=3\) (grids for $\beta_{\max} \in \{1, 5\}$ are in \appref{subapp:analysis-adaptive-guidance-temperatures}).
In practice, it should be large enough for temperature-conditioned denoising targets to diverge during inter-mode steering, which is critical for the validity of the adaptive guide scale, but small enough to prevent single samples from dominating the loss as excessive weighting can destabilize training (see \appref{subapp:formalization-practical-considerations}).
CFG exhibits narrow, task-specific optima, underscoring its sensitivity to tuning and hindering robust high performance under a single default configuration.
In contrast, TGDP’s adaptive guidance produces broader plateaus of high performance.
At the borders of reasonable settings, underguidance manifests as depressed returns for very low \(s'\), and overguidance as sharp drops at high \(s'\) when \(p\) is small.
Across environments, TGDP supports a broad spectrum of settings that achieve approximately 99\% of the per-task maxima on average.
Consequently, TGDP reproduces CFG’s competitive performance using a default hyperparameter configuration.

\paragraph{Comparison of diffusion planners}
\begin{table*}[t]
\centering
\caption{Performance of diffusion planners and other methods on D4RL locomotion, maze2d, antmaze, and kitchen benchmarks. TGDP and TGDP-V results show mean ± standard error over five trainings $\times$ 300 evaluations; higher is better. Best per row in \textbf{bold}; within 5\% of the best \underline{underlined}. Other results are from~\citet{dong_cleandiffuser_2024} or respective papers. TGDP-V combines the TGDP guidance framework with architectural advances from DV~\citep{lu_what_2025}. TGDP matches other diffusion planners on locomotion and maze2d using a default configuration. TGDP-V largely closes the performance gap to DV on kitchen and leaves a residual gap on antmaze.}
\resizebox{\textwidth}{!}{
\begin{tabular}{llccccccccccc}
\toprule
& & \multicolumn{2}{c}{\textbf{Diffusion Data Synth./Policy}} & \multicolumn{9}{c}{\textbf{Diffusion Planners}} \\
\cmidrule(lr){3-4} \cmidrule(lr){5-13}
\textbf{Environment} & \textbf{Dataset}  & \textbf{SynthER} & \textbf{DQL} & \textbf{Diffuser} & \textbf{DD} & \textbf{AdaptDiff} & \textbf{HDMI} & \textbf{DiffuserLite} & \textbf{DV} & \textbf{PG} & \textbf{TGDP (Ours)} & \textbf{TGDP-V (Ours)} \\
\midrule
\multirow{3}{*}{Halfcheetah} 
    & Med-Expert & \underline{94.8 ± 0.0} & \textbf{95.5 ± 0.1} & 90.3 ± 0.1 & 88.9 ± 1.9 & 90.4 ± 0.1 & \underline{92.1 ± 1.4} & \underline{90.8 ± 0.9} & \underline{92.7 ± 0.3} & \underline{95.2 ± 0.1} & \underline{92.8 ± 0.1} & \underline{92.9 ± 0.1} \\
    & Med-Replay & 43.4 ± 0.0 & \textbf{47.9 ± 0.0} & 36.0 ± 0.7 & 42.9 ± 0.1 & 36.7 ± 0.8 & 44.9 ± 2.0 & 42.9 ± 0.4 & \underline{45.8 ± 0.1} & \underline{46.4 ± 0.4} & 43.0 ± 0.1 & 43.0 ± 0.1 \\
    & Medium & 48.3 ± 0.0 & \textbf{52.3 ± 0.2} & 43.8 ± 0.1 & 45.3 ± 0.3 & 44.3 ± 0.2 & 48.0 ± 0.9 & 48.6 ± 0.7 & \underline{50.4 ± 0.0} & 45.6 ± 0.5 & 45.2 ± 0.0 & 45.2 ± 0.0 \\
\cmidrule(lr){2-13}
\multirow{3}{*}{Hopper} 
    & Med-Expert & 76.6 ± 0.4 & \underline{111.1 ± 0.4} & 107.2 ± 0.9 & \underline{110.4 ± 0.6} & \underline{109.3 ± 0.3} & \textbf{113.5 ± 0.9} & \underline{110.3 ± 0.3} & \underline{110.0 ± 0.5} & \underline{110.4 ± 0.1} & \underline{110.6 ± 0.1} & \underline{110.3 ± 0.1} \\
    & Med-Replay & 24.7 ± 0.1 & \textbf{101.6 ± 0.0} & 91.8 ± 0.5 & \underline{99.2 ± 0.2} & 91.2 ± 0.1 & \underline{99.6 ± 1.5} & \underline{97.8 ± 1.3} & 91.9 ± 0.0 & 91.3 ± 0.3 & 96.1 ± 0.0 & 93.4 ± 0.2 \\
    & Medium & 51.9 ± 0.1 & \underline{96.5 ± 1.3} & 89.5 ± 0.7 & \underline{98.2 ± 0.1} & \underline{95.5 ± 1.1} & 76.4 ± 2.6 & \textbf{99.5 ± 0.7} & 83.6 ± 1.2 & \underline{97.5 ± 0.6} & \underline{98.0 ± 0.1} & \underline{97.4 ± 0.0} \\
\cmidrule(lr){2-13}
\multirow{3}{*}{Walker2D} 
    & Med-Expert & \underline{110.0 ± 0.0} & \textbf{111.6 ± 0.0} & \underline{107.4 ± 0.1} & \underline{108.4 ± 0.1} & \underline{107.7 ± 0.1} & \underline{107.9 ± 1.2} & \underline{106.4 ± 0.3} & \underline{109.2 ± 0.0} & \underline{109.4 ± 0.1} & \underline{108.5 ± 0.0} & \underline{108.7 ± 0.0} \\
    & Med-Replay & 88.6 ± 0.4 & \textbf{98.2 ± 0.1} & 58.3 ± 1.8 & 75.6 ± 0.6 & 82.9 ± 1.5 & 80.7 ± 2.1 & 84.6 ± 1.7 & 85.0 ± 0.5 & 83.7 ± 1.0 & 79.0 ± 0.4 & 81.7 ± 0.3 \\
    & Medium & \underline{86.6 ± 0.0} & \textbf{86.8 ± 0.0} & 79.4 ± 1.0 & 79.6 ± 0.9 & \underline{83.8 ± 1.1} & 79.9 ± 1.8 & \underline{85.1 ± 0.5} & \underline{82.8 ± 0.1} & 82.3 ± 0.2 & 78.3 ± 0.3 & 79.1 ± 0.3 \\
\cmidrule(lr){2-13}
    & \textbf{Average} & 69.4 & \textbf{89.0} & 78.2 & 83.2 & 82.4 & 82.6 & \underline{85.1} & 83.5 & \underline{84.6} & 83.5 & 83.5 \\
\midrule
\multirow{3}{*}{Maze2D} 
    & Umaze & -- & -- & 113.9 ± 3.1 & 116.2 ± 2.7 & \underline{135.1 ± 5.8} & 120.1 ± 2.5 & -- & \underline{136.6 ± 1.3} & \textbf{139.2 ± 1.3} & \underline{135.5 ± 1.1} & \underline{137.7 ± 1.1} \\
    & Medium & -- & -- & 121.5 ± 2.7 & 122.3 ± 2.1 & 129.9 ± 4.6 & 121.8 ± 1.6 & -- & 150.7 ± 1.0 & \textbf{159.5 ± 0.8} & 150.0 ± 0.9 & \underline{153.7 ± 0.8} \\
    & Large & -- & -- & 123.0 ± 6.4 & 125.9 ± 1.6 & 167.9 ± 5.0 & 128.6 ± 2.9 & -- & \textbf{203.6 ± 1.4} & \underline{195.2 ± 2.3} & 192.1 ± 1.4 & \underline{202.3 ± 1.1} \\
\cmidrule(lr){2-13}
    & \textbf{Average} & -- & -- & 119.5 & 121.5 & 144.3 & 123.5 & -- & \underline{163.6} & \textbf{164.6} & \underline{159.2} & \textbf{164.6} \\
\midrule
\multirow{4}{*}{AntMaze}
    & Medium-Play & 0.0 ± 0.0 & \underline{86.0 ± 1.8} & 6.7 ± 5.7 & 8.0 ± 4.3 & 12.0 ± 7.5 & -- & \underline{88.0 ± 2.2} & \textbf{89.0 ± 1.6} & \underline{87.8 ± 1.5} & 24.2 ± 1.1 & 80.7 ± 1.0 \\
    & Medium-Diverse & 0.0 ± 0.0 & \textbf{94.7 ± 2.5} & 2.0 ± 1.6 & 4.0 ± 2.8 & 6.0 ± 3.3 & -- & 89.2 ± 2.0 & 87.4 ± 1.6 & 87.3 ± 1.7 & 24.1 ± 1.1 & 70.9 ± 1.2 \\
    & Large-Play & 0.0 ± 0.0 & \textbf{83.3 ± 2.5} & 17.3 ± 1.9 & 0.0 ± 0.0 & 5.3 ± 3.4 & -- & 72.4 ± 2.3 & 76.4 ± 2.0 & \underline{82.4 ± 2.1} & 0.0 ± 0.0 & 70.7 ± 1.2 \\
    & Large-Diverse & 0.0 ± 0.0 & 61.3 ± 8.4 & 27.3 ± 2.4 & 0.0 ± 0.0 & 8.7 ± 2.5 & -- & \textbf{80.4 ± 5.1} & \underline{80.0 ± 1.8} & 76.0 ± 1.9 & 0.0 ± 0.0 & 75.8 ± 1.1 \\
\cmidrule(lr){2-13}
    & \textbf{Average} & 0.0 & \underline{81.3} & 13.3 & 3.0 & 8.0 & -- & \underline{82.5} & \underline{83.2} & \textbf{83.4} & 12.1 & 74.5 \\
\midrule
\multirow{2}{*}{Kitchen} 
    & Mixed & 0.0 ± 0.0 & 62.5 ± 1.5 & 52.5 ± 2.5 & \textbf{75.0 ± 0.0} & 51.8 ± 0.8 & 69.2 ± 1.8 & \underline{71.9 ± 1.4} & \underline{73.6 ± 0.1} & \underline{74.6 ± 0.4} & 67.7 ± 0.3 & 69.9 ± 0.3 \\
    & Partial & 0.0 ± 0.0 & 63.5 ± 1.8 & 55.7 ± 1.3 & 56.5 ± 5.8 & 55.5 ± 0.4 & -- & 69.9 ± 0.7 & \textbf{94.0 ± 0.3} & 88.0 ± 3.1 & 71.9 ± 0.9 & \underline{93.6 ± 0.5} \\
\cmidrule(lr){2-13}
    & \textbf{Average} & 0.0 & 63.0 & 54.1 & 65.8 & 53.7 & -- & 70.9 & \textbf{83.8} & \underline{81.3} & 69.8 & \underline{81.7} \\
\bottomrule
\end{tabular}
}
\label{tab:results-diffusion-planners}
\end{table*}
We now compare the performance of TGDP with other diffusion planners (Diffuser~\citep{janner_planning_2022}, Decision Diffuser (DD)~\citep{ajay_is_2023}, AdaptDiffuser~\citep{liang_adaptdiffuser_2023}, HDMI~\citep{li_hierarchical_2023}, DiffuserLite~\citep{dong_diffuserlite_2024}, Diffusion Veteran (DV)~\citep{lu_what_2025}, PG~\citep{ki_prior-guided_2025}), a diffusion policy (DQL~\citep{wang_diffusion_2023}) and a diffusion data synthesizer (SynthER~\citep{lu_synthetic_2023}) on the D4RL locomotion, maze2d, antmaze, and kitchen benchmarks in \tabref{tab:results-diffusion-planners}.
Additional results on complex manipulation tasks can be found in \appref{subapp:experiments-manipulation-tasks}.
Performance for other methods follows~\citet{dong_cleandiffuser_2024}, which offers a unified implementation for reliable cross-method comparison. 
For approaches not included in that framework, we report results of original publications.
To further investigate the robustness of TGDP with respect to hyperparameter choices, we use the configuration that was optimized for the D4RL locomotion tasks (\(\beta_\text{max}=3,s'=20,p=4\)) across all benchmarks without retuning.
On the locomotion tasks, TGDP matches performance of other diffusion planners that require per-task optimization of guidance parameters (DV~\citep{lu_what_2025}, which bypasses guidance at high computational cost, needs no such tuning).
On maze2d, TGDP stays competitive, whereas on kitchen and in particular antmaze it underperforms, failing entirely on the large mazes.
We attribute this gap to architectural rather than guidance-related factors, as most top planners on these benchmarks employ some form of temporal abstraction, which TGDP's base architecture lacks.
We test this hypothesis by introducing TGDP-Veteran~(TGDP-V), which adopts two of DV's architectural advances: jump-step planning and diffusion inverse-dynamics models.
TGDP-V matches the strongest planners on maze2d and kitchen, indicating that the locomotion-tuned guidance configuration transfers across planner architectures.
A residual gap remains on antmaze, where retuning of the guidance hyperparameters is required to fully recover the performance of competing planners (see \appref{subapp:experiments-hyperparameter-retuning}), indicating that improved robustness reduces but does not fully eliminate the need for manual tuning.

%% file: 6_limitations.tex
We here discuss limitations of TGDP and identify directions for further refinement of the method.
Firstly, even though TGDP shows moderate computational complexity compared to other guidance paradigms, it does add one additional neural evaluation per denoising step compared to regular CFG.
In addition, the temperature-weighted training scheme prohibits the use of pretrained weights, thus requiring full retraining, further increasing computational cost.
This may prove problematic under constrained compute or time budgets.
Common strategies to decrease computational complexity include diffusion variants that reduce the number of denoising steps required for high-quality samples~\citep{salimans_progressive_2022,liu_flow_2023}, warm-starting the diffusion process with partially re-noised plans from a previous decision step~\citep{dong_cleandiffuser_2024}, or distilling the trained planner into a lightweight policy~\citep{lu_habitizing_2025}.
In \appref{subapp:experiments-runtime-tradeoffs}, we provide initial insights into trade-offs between computational complexity and performance for our framework.
However, it remains unclear how TGDP's adaptive guide scale interacts with rectified flows or warm-started samples, leaving space for further research.

Secondly, the derivations in \appref{app:formalization} assume datasets with well-separated probabilistic modes, smooth per-component value surfaces, and returns that vary little within each mode. 
While this is a reasonable assumption for many offline reinforcement learning benchmarks (see \appref{subapp:formalization-practical-considerations}), datasets violating these assumptions may interact adversely with our framework, and we hypothesize that the residual gap of TGDP-V on robomimic (\appref{subapp:experiments-hyperparameter-retuning}) reflects such a mismatch. 
At this point, we cannot reliably identify datasets that require retuning, such as antmaze, before deployment.
Characterizing which dataset properties drive these mismatches would sharpen the boundary of settings where TGDP's robustness gains hold and those requiring alternative approaches.

Thirdly, our adaptive guide scale is a heuristic motivated by approximate geometric properties rather than a procedure with formal guarantees. 
We do not prove that the collinearity criterion reliably distinguishes intra- from inter-mode regimes (see \appref{subapp:formalization-adaptive-guidance}), nor do we characterize the distribution that guided sampling produces.
A formal analysis of convergence and failure modes would further elucidate the influence of the pathologies of inter- and intra-mode guidance and may uncover better mitigation strategies that could further reduce the need for hyperparameter tuning.

Finally, the temperature guidance method is not exclusive to offline RL.
It applies whenever samples carry a scalar goodness signal and generation should be steered toward higher values of that signal at inference time.
Conversely, TGDP requires such a signal, so reward-free datasets need an external per-sample measure, and preference data a reward model trained on preference pairs.
Since only the aggregate per-trajectory return enters the reweighting, sparse reward signals are admissible, although they provide weaker within-mode gradients than dense ones.
We focus on trajectories from offline RL datasets because return provides a natural per-sample signal and because in decision-making systems, such as robotics, search over inference hyperparameters can be costly.
However, our method could be applied in other domains, including text-to-image generation, where diffusion models are fine-tuned against a scalar per-sample signal such as an aesthetic or preference-based reward score~\citep{fan_reinforcement_2023, venkatraman_amortizing_2024, domingo-enrich_adjoint_2025}.
Extending temperature guidance to these settings is another direction for future work.

%% file: 7_conclusion.tex
This work introduces Temperature-Guided Diffusion Planning (TGDP), a guidance framework that addresses limitations of static guide scales and conditioning inputs of classifier-free guidance in diffusion planning. 
Our analysis suggests that multimodal datasets induce guidance vectors that connect distinct modes and require attenuation during inter-mode steering, while single-mode datasets benefit from amplified intra-mode guidance---a distinction prior fixed-scale approaches handle only through per-task tuning.
By integrating temperature-conditioned loss reweighting as a central control mechanism and deriving adaptive guidance from geometric relationships between denoising targets, TGDP dynamically balances the exploitation of latent return gradients with fidelity to the data manifold. 
Empirical evaluations show that a default hyperparameter setting achieves strong performance across all D4RL locomotion tasks, where other diffusion planners require per-task tuning or incur high compute cost. 
The same setting largely transfers to additional benchmarks and an alternative planning architecture without retuning, demonstrating increased robustness and mitigating the burden of per-task tuning.
More broadly, TGDP demonstrates that adapting guidance to local properties of the diffusion process can reduce tuning effort by leveraging structural information already present in the model.

%% file: 99_acknowledgments.tex
This work was partly supported by the project GeniusRobot (01IS24083) funded by the Federal Ministry of Research, Technology and Space (BMFTR), by BMFTR in the DAAD project 57616814 (SECAI, School of Embedded Composite AI) as part of the program Konrad Zuse Schools of Excellence in Artificial Intelligence, by BMFTR under the Robotics Institute Germany (RIG), and by the Deutsche Forschungsgemeinschaft (DFG, German Research Foundation) under Germany's Excellence Strategy -- EXC 3115 -- Project number 533767731 (CARE: Climate-Neutral And Resource-Efficient Construction).
The authors acknowledge the computing time made available to them on the high-performance computer at the NHR Center of TU Dresden.
The authors acknowledge the use of Claude for coding and debugging, data visualization, and language polishing; all AI-assisted output was reviewed and verified by the authors.
The authors declare no competing interests.

%% file: 999_appendices.tex
\section{Formalization of Temperature-Guided Diffusion Planning}\label{app:formalization}
This appendix develops the theoretical foundations underlying loss reweighting for diffusion models when the data distribution is a mixture of components and the loss is modulated by sample-dependent weights.
\Appref{subapp:formalization-skewing-by-reweighting} shows how reweighting induces a skewed sampling distribution and alters mixture masses and component shapes.
Building on these results, \appref{subapp:formalization-guidance-with-reweights} shows how the reweighting propagates through Gaussian smoothing to the score, derives a classifier-free style guidance rule that combines unskewed and skewed scores, and analyzes when guidance acts intra-mode versus inter-mode.
\Appref{subapp:formalization-adaptive-guidance} investigates over/underguidance regimes and proposes a heuristic adaptive guide scale that mitigates these pathologies.
We conclude with practical notes on implementation and applicability of our framework in the decision-making context in \appref{subapp:formalization-practical-considerations}.

In the derivations in this appendix, we largely use \(p(\mathbf{x})\) to denote arbitrary data distributions and \(p(y|\mathbf{x})\) to denote the conditional distributions over a scalar measure used for reweighting.
In the main text, we discuss the special case of diffusion planning in the offline reinforcement learning setting, where we deal with distributions over temporally extended behaviors \(p(\boldsymbol{\tau})\) with corresponding discounted return distributions \(p(g|\boldsymbol{\tau})\).
We distinguish these to emphasize that our framework is not exclusive to the offline reinforcement learning domain, but could be applied to other generative tasks that establish a scalar preference measure over the data distribution. 
For notational simplicity, we here discuss the case of an unconditional data distribution \(p(\mathbf{x})\).
The treatment can be easily extended to conditional distributions \(p(\mathbf{x}|c)\), such as state-conditional behavior distributions.

\subsection{Skewing Sampling Distributions Through Reweighting} \label{subapp:formalization-skewing-by-reweighting}
We first discuss the implications of reweighting the loss in the EDM objective, specifically if the data distribution is a mixture of components.
We then propose and discuss a reweighting scheme.

\paragraph{EDM objective and sampling distribution under reweighting}
Recall the EDM objective function from \eqref{eq:edm-denoising-loss}. 
We now introduce a weight \(w(y)\) that depends on a conditional random variable \(y \sim p(y|\mathbf{x})\). 
The objective function then becomes
\begin{align}
    \tilde{\mathcal{L}} &= \mathbb{E}_{\mathbf{x} \sim p(\mathbf{x})} \mathbb{E}_{y \sim p(y|\mathbf{x})}\mathbb{E}_{\sigma \sim p(\sigma)} \mathbb{E}_{\mathbf{n} \sim \mathcal{N}(\boldsymbol{0},\boldsymbol{I})} \left[ w(y) \cdot \lambda(\sigma) \cdot \left\| D_\theta(\mathbf{x} + \sigma \cdot \mathbf{n}; \sigma) - \mathbf{x} \right\|^2 \right] \,,\label{eq:reweighted-loss-expectation}\\
    &= \mathbb{E}_{\mathbf{x} \sim p(\mathbf{x})} \left[ \mathbb{E}_{y \sim p(y|\mathbf{x})} \left[ w(y) \right] \cdot\mathbb{E}_{\sigma \sim p(\sigma)} \mathbb{E}_{\mathbf{n} \sim \mathcal{N}(\boldsymbol{0},\boldsymbol{I})} \left[ \lambda(\sigma) \cdot \left\| D_\theta(\mathbf{x} + \sigma \cdot \mathbf{n}; \sigma) - \mathbf{x} \right\|^2 \right]\right]\,,\\
    &= \int_\mathbf{x} p(\mathbf{x}) \cdot \mathbb{E}_{y \sim p(y|\mathbf{x})} \left[ w(y) \right] \cdot \mathbb{E}_{\sigma \sim p(\sigma)} \mathbb{E}_{\mathbf{n} \sim \mathcal{N}(\boldsymbol{0},\boldsymbol{I})} \left[ \lambda(\sigma) \cdot \left\| D_\theta(\mathbf{x} + \sigma \cdot \mathbf{n}; \sigma) - \mathbf{x} \right\|^2 \right] d\mathbf{x} \,.
\end{align}

We can now define \(\tilde{p}(\mathbf{x}) = p(\mathbf{x}) \cdot \mathbb{E}_{y \sim p(y|\mathbf{x})} \left[ w(y) \right]\) to obtain the objective function based on the skewed distribution \( \tilde{\mathcal{L}} = \mathbb{E}_{\mathbf{x} \sim \tilde{p}(\mathbf{x})} \mathbb{E}_{\sigma \sim p(\sigma)} \mathbb{E}_{\mathbf{n} \sim \mathcal{N}(\boldsymbol{0},\boldsymbol{I})} \left[\lambda(\sigma) \cdot \left\| D_\theta(\mathbf{x} + \sigma \cdot \mathbf{n}; \sigma) - \mathbf{x} \right\|^2 \right] \).
Following the rationale of diffusion models, sampling from this model using \eqref{eq:edm-probability-flow-ode} will yield samples of \(\tilde{p}(\mathbf{x})\). 
We set the reweighting function \(w(y) = \frac{w'(y)}{Z}\) to obtain \(\tilde{p}(\mathbf{x}) = p(\mathbf{x}) \cdot \mathbb{E}_{y \sim p(y|\mathbf{x})} \left[ \frac{w'(y)}{Z} \right] = \frac{p(\mathbf{x}) \cdot \mathbb{E}_{y \sim p(y|\mathbf{x})} \left[ w'(y)\right]}{Z}\).
From the requirement \(\int_\mathbf{x} \tilde{p}(\mathbf{x})d\mathbf{x} = 1\) we obtain the normalizing constant \(Z = \int_\mathbf{x} p(\mathbf{x}) \cdot \mathbb{E}_{y \sim p(y|\mathbf{x})} \left[ w'(y) \right] d\mathbf{x} = \mathbb{E}_{\mathbf{x} \sim p(\mathbf{x})} \mathbb{E}_{y \sim p(y|\mathbf{x})} \left[ w'(y) \right]\), so our sampling distribution is
\begin{align}
    \tilde{p}(\mathbf{x}) = p(\mathbf{x}) \cdot \frac{\mathbb{E}_{y \sim p(y|\mathbf{x})} \left[ w'(y)\right]}{\mathbb{E}_{\mathbf{x} \sim p(\mathbf{x})} \mathbb{E}_{y \sim p(y|\mathbf{x})} \left[ w'(y) \right]}\,.\label{eq:skewed-sampling-distribution}%
\end{align}
Note that the skewed distribution's support is confined to the original distribution's support.
If \(w'(y)>0, \, \forall  y\), the support matches exactly. 
We can now replace the expectations in \eqref{eq:reweighted-loss-expectation} by the consistent batch estimate
\begin{align}
    \tilde{\mathcal{L}} &\approx \frac{1}{B} \cdot \sum_{i=0}^{B-1} w(y_i) \cdot \lambda(\sigma_i) \cdot \left\| D_\theta(\mathbf{x}_i + \sigma_i \cdot \mathbf{n}_i; \sigma_i) - \mathbf{x}_i \right\|^2,\quad w(y_i) = \frac{B \cdot w'(y_i)}{\sum_{j=0}^{B-1} w'(y_j)} \,,\label{eq:reweighted-loss-batch-estimator}
\end{align}
where \(B\) is the batch size. 
Equivalently, \(\tilde{p}(\mathbf{x})\) can be obtained by sampling training data with probability proportional to \(w'(y)\) instead of reweighting the loss.
We here note that for finite \(B\) the self-normalized estimator has \(\mathcal{O}(1/B)\) bias and risks introducing unstable gradients if the weights concentrate on few samples.
We discuss this in \appref{subapp:formalization-practical-considerations}.

\paragraph{Reweighting mixture distributions}
Suppose that our original data distribution consists of a weighted mixture of underlying distributions \(p(\mathbf{x}) = \sum_{i \in \mathcal{I}} \alpha_i \cdot p_i(\mathbf{x})\), where \(\sum_{i \in \mathcal{I}} \alpha_i = 1\), with mixture components \(p_i(\mathbf{x})\), mixture weights \(\alpha_i\), and each component emitting its own independent smooth measure distribution \(y \sim p_i(y|\mathbf{x})\), so that the joint distribution factorizes as \(p(\mathbf{x}, y) = \sum_{i \in \mathcal{I}} \alpha_i \cdot p_i(\mathbf{x}) \cdot p_i(y|\mathbf{x})\).
We do not assume any specific form of the mixture components.
However, we require that the individual mixture components represent well-separated manifolds within the data space.
In practice the overlap of the support of the components should be limited.
We discuss the validity of these assumptions in the context of generative planning for offline reinforcement learning in \appref{subapp:formalization-practical-considerations}.

We now apply the reweighting scheme from \eqref{eq:skewed-sampling-distribution} to obtain the reweighted mixture distribution \(\tilde{p}(\mathbf{x})\).
Using the joint distribution we can rewrite the numerator
\begin{align}
    \mathbb{E}_{y \sim p(y|\mathbf{x})} \left[ w'(y) \right] &= \int p(y|\mathbf{x}) \cdot w'(y) \, dy = \int \frac{p(\mathbf{x},y)}{p(\mathbf{x})} \cdot w'(y) \, dy \,,\\
    &= \sum_{i \in \mathcal{I}} \frac{\alpha_i\cdot p_i(\mathbf{x})}{p(\mathbf{x})} \cdot \int p_i(y|\mathbf{x}) \cdot w'(y) \, dy \,,\\
    &= \sum_{i \in \mathcal{I}} \frac{\alpha_i\cdot p_i(\mathbf{x})}{p(\mathbf{x})} \cdot \mathbb{E}_{y \sim p_i(y|\mathbf{x})}\left[ w'(y) \right]\,,
\end{align}
and the denominator
\begin{align}
    \mathbb{E}_{\mathbf{x} \sim p(\mathbf{x})} \mathbb{E}_{y \sim p(y|\mathbf{x})} \left[ w'(y) \right] &= \int p(\mathbf{x}) \cdot \sum_{j \in \mathcal{I}} \frac{\alpha_j\cdot p_j(\mathbf{x})}{p(\mathbf{x})}\cdot \mathbb{E}_{y \sim p_j(y|\mathbf{x})}\left[ w'(y) \right] \,d\mathbf{x} \,,\\
    &= \sum_{j\in\mathcal{I}} \alpha_j \cdot \int p_j(\mathbf{x}) \cdot \mathbb{E}_{y \sim p_j(y|\mathbf{x})} \left[ w'(y) \right] \, d\mathbf{x} \,,\\
    &= \sum_{j\in\mathcal{I}} \alpha_j \cdot \underbrace{\mathbb{E}_{\mathbf{x} \sim p_j(\mathbf{x})} \mathbb{E}_{y \sim p_j(y|\mathbf{x})} \left[ w'(y) \right]}_{:=Z_j} \,,
\end{align}
to obtain the reweighted mixture distribution
\begin{align}
        \tilde{p}(\mathbf{x}) &= p(\mathbf{x}) \cdot \frac{\sum_{i \in \mathcal{I}} \frac{\alpha_i\,p_i(\mathbf{x})}{p(\mathbf{x})} \cdot \mathbb{E}_{y \sim p_i(y|\mathbf{x})}\left[ w'(y) \right]}{\sum_{j\in\mathcal{I}} \alpha_j \cdot Z_j} \,,\\
        &= \sum_{i \in \mathcal{I}} \alpha_i \cdot p_i(\mathbf{x}) \frac{\mathbb{E}_{y \sim p_i(y|\mathbf{x})}[w'(y)]}{\sum_{j\in\mathcal{I}} \alpha_j \cdot Z_j} \,,\\
        &= \sum_{i \in \mathcal{I}} \underbrace{\frac{Z_i}{\sum_{j \in \mathcal{I}}\alpha_j\cdot Z_j}\cdot \alpha_i}_{:=m_i\cdot \alpha_i:=\tilde{\alpha}_i}\cdot \underbrace{\frac{\mathbb{E}_{y \sim p_i(y|\mathbf{x})}[w'(y)]}{Z_i}\cdot p_i(\mathbf{x})}_{:=s_i(\mathbf{x})\cdot p_i(\mathbf{x}):=\tilde{p}_i(\mathbf{x})}\label{eq:skewed-mixture-distribution} \,,
\end{align}
where \(Z_i\) are the respective normalizing constants of the reweighting of component \(i\) (we assume \(0<Z_i<\infty\) for all \(i\)).
As we can see, the reweighting of the samples in the loss function both skewed the original mixture components and reweighted the original mixture weights. 
We here introduce the mass factors \(m_i\) and the skewing function \(s_i(\mathbf{x})\).
The new mixture weights \(\tilde{\alpha}_i\) depend on the relative expected values \(Z_i\) of \(w'(y)\) of the individual mixture components, i.e., mixture components that achieve high expected \(w'(y)\) will be favored in the resulting sampling distribution.
The new mixture components \(\tilde{p}_i(\mathbf{x})\) are individually skewed versions of the original components.

\paragraph{Boltzmann value reweighting for offline reinforcement learning}
In the decision-making framework, \(\mathbf{x}\) may represent a description of system behavior (this may include states, actions, or higher level behavior) and \(y\) a fitness measure such as the stochastic discounted future return, the value function, or an indicator of constraint violation.
In the main text we specifically deal with the quantities \(\boldsymbol{\tau}\) as temporally extended plans and \(g\) as the discounted future return, but here stick to \((\mathbf{x},y)\) for notational consistency.
We now propose an exponential reweighting function
\begin{align}
    w'(y) :=\exp(\beta \cdot y)\,, \label{eq:boltzmann-weight}
\end{align}
where \(\beta\) is a temperature parameter that controls the strength of reweighting.
Assuming access to the component value functions \(V_i(\mathbf{x})\) (i.e., the expected discounted future return under the \(i\)-th component) we choose \(y = V_i(\mathbf{x})\) on the support of \(p_i(\mathbf{x})\), such that \(\mathbb{E}_{y \sim p_i(y|\mathbf{x})}[w'(y)] = \exp(\beta \cdot V_i(\mathbf{x}))\) (in practice \(V_i\) is unavailable and we reweight directly with stochastic returns; see \appref{subapp:formalization-practical-considerations}).
This exponential form---common in softmax action selection in RL---tilts the sampling distribution toward regions of higher expected fitness under each mixture component and can also be associated with the likelihood of the specific behavior being optimal \citep{levine_reinforcement_2018}.

To optimize for high return we can now sample from the reweighted mixture distribution
\begin{align}
    \tilde{p}(\mathbf{x}) = \sum_{i\in\mathcal{I}} \frac{\mathbb{E}_{\mathbf{x} \sim p_i(\mathbf{x})}[\exp(\beta \cdot V_i(\mathbf{x}))]\cdot\alpha_i}{Z}\cdot \tilde{p}_i(\mathbf{x})\,,\quad \tilde{p}_i(\mathbf{x}) =  \frac{\exp(\beta \cdot V_i(\mathbf{x}))}{Z_i}\cdot p_i(\mathbf{x})\,.
\end{align}
For a reasonably chosen $\beta$, sufficiently distinct expected values $\mathbb{E}_{\mathbf{x}\sim p_i(\mathbf{x})}[V_i(\mathbf{x})]$ across components $i$, and small variations of $V_i(\mathbf{x})$ within each component, we get $\mathbb{E}_{\mathbf{x}\sim p_k(\mathbf{x})}[V_k(\mathbf{x})] > \mathbb{E}_{\mathbf{x}\sim p_i(\mathbf{x})}[V_i(\mathbf{x})] \implies \mathbb{E}_{\mathbf{x}\sim p_k(\mathbf{x})}[\exp(\beta \cdot V_k(\mathbf{x}))] \gg \mathbb{E}_{\mathbf{x}\sim p_i(\mathbf{x})}[\exp(\beta \cdot V_i(\mathbf{x}))],\ \forall i \neq k$, such that, unless the high-performing component is very rare in the data, the reweighted mixture weights are dominated by $\tilde{\alpha}_k$, thus concentrating probability mass on the high-performing component, i.e., \(\tilde{p}(\mathbf{x}) \approx p_{k}(\mathbf{x})\cdot\frac{\exp(\beta \cdot V_{k}(\mathbf{x}))}{Z_k}\).
This extends to multiple high-performing components.

In theory, for sufficiently large $\beta$, the intra-component factor should also strongly bias the sampling distribution towards high-performing behaviors within the component, even if values vary only little within it. 
However, several practical limitations may weaken this effect. 
First, $V_i(\mathbf{x})$ represents the value of behaving according to $\mathbf{x}$ (e.g., a plan of action for $H$ steps into the future) and following the data-generating policy thereafter, such that much of the variation in return may stem from behavior after the plan rather than from $\mathbf{x}$ itself. 
Second, due to limited data and model capacity, the model may not resolve fine value differences within a component, even when the component's average value is captured well, an effect exacerbated if $y$ is stochastic and exhibits high variance. 
Third, $\beta$ must be chosen moderately to keep training stable, and the batch-dependent normalization further dampens strong reweighting (see \appref{subapp:formalization-practical-considerations}). 
This asymmetrically constrains intra-component skewing when within-component value differences are smaller than between-component differences (which is a reasonable assumption for many offline reinforcement learning datasets). 
Together, these limitations may restrict reweighting to selecting the better component without strongly reallocating mass within it.

\Figref{fig:value-surfaces-hopper-medium-expert} illustrates for the hopper-medium-expert-v2 dataset that medium and expert behaviors show distinct value functions that vary smoothly within each \textit{behavioral mode}.
We here refer to the data distribution that results from the interaction of one policy (e.g., medium) with the environment as a \textit{behavioral mode}, not to be confused with the term \textit{probabilistic mode}, which describes one of the well-separated mixture components \(p_i(\mathbf{x})\).
We discuss the relation between the two in \appref{subapp:formalization-practical-considerations}.
This value structure of high inter-mode differences and weaker intra-mode variations allows reweighting to shift probability mass towards the expert mode, but limits internal mass reallocation within either mode.
This is reinforced if a behavioral mode separates into several contained clusters with little value variation within and between them (see \appref{subapp:formalization-practical-considerations}).
Our experiments are consistent with this pattern (see \figref{fig:sweep-temperature-reweighting-only}): strong reweighting led to near-optimal performance in the D4RL locomotion \textit{medium-expert} datasets---which exhibit a narrow, optimal behavioral mode to select during the decision process---whereas it led to moderate improvement on the \textit{medium-replay} datasets---which feature less defined behavioral modes---and minimal improvement on the \textit{medium} datasets---which consist of a single behavioral mode with a narrow return distribution.

\subsection{Guiding Diffusion Sampling Through Different Reweights}\label{subapp:formalization-guidance-with-reweights}
As discussed above, simply reweighting the loss may not always lead to optimal performance.
We now analyze the implications of reweighting loss functions on the score function.
We will then propose and discuss a variant of classifier-free guidance that can be used to further bias the sampling distribution towards high performance.

\paragraph{Score of smoothed mixture distributions}
We create a series of probability distributions from our mixture distribution
\begin{align}
    p^\sigma(\mathbf{x}) := (p * \mathcal{N}(0,\sigma^2 \mathbf{I}))(\mathbf{x}) = \sum_{i\in\mathcal{I}} \alpha_i \cdot \underbrace{(p_i * \mathcal{N}(0, \sigma^2 \mathbf{I}))(\mathbf{x})}_{p_i^\sigma(\mathbf{x})}\,.\label{eq:smoothed-mixture-distribution}
\end{align}
Noising merges disconnected components, so \(p_i^\sigma(\mathbf{x})\) and \(p_j^\sigma(\mathbf{x})\) may overlap substantially even when the clean components \(p_i(\mathbf{x})\) and \(p_j(\mathbf{x})\) do not.
The score of this probability distribution is
\begin{align}
    \nabla_\mathbf{x} \log\,p^\sigma(\mathbf{x}) &= \frac{\nabla_\mathbf{x}\,p^\sigma(\mathbf{x})}{p^\sigma(\mathbf{x})} = \frac{\sum_{i\in\mathcal{I}} \alpha_i\cdot \nabla_\mathbf{x} p_i^\sigma(\mathbf{x})}{p^\sigma(\mathbf{x})} \,,\\
    &= \sum_{i\in\mathcal{I}} \alpha_i \cdot \frac{p_i^\sigma(\mathbf{x})}{p^\sigma(\mathbf{x})} \cdot \nabla_\mathbf{x} \log\,p_i^\sigma(\mathbf{x})\,.\label{eq:smoothed-mixture-score}
\end{align}
We thus get scores that are weighted combinations of the respective component scores, which increasingly align as \(\sigma\) grows for typical noisy samples.
The relative weights, which we call the prior responsibilities, depend on the original mixture weights \(\alpha_i\) and the likelihood of the noisy sample \(\mathbf{x}\) under the smoothed component \(p^\sigma_i(\mathbf{x}) = (p_i * \mathcal{N}(0, \sigma^2\mathbf{I}))(\mathbf{x}) = \int p_i(\mathbf{x}_\text{true}) \cdot \mathcal{N}(\mathbf{x}|\mathbf{x}_\text{true}, \sigma^2\mathbf{I}) \, d\mathbf{x}_\text{true}\), where \(\mathbf{x}_\text{true}\) denotes the unnoised sample that produced the noisy observation \(\mathbf{x}\) at noise level \(\sigma\).

For a tolerance \(\delta\), we choose the largest threshold \(\varepsilon(\mathbf{x},\sigma)\) such that
\begin{align}
    \mathcal{A}(\mathbf{x}, \sigma) := \left\{ i \;\middle|\; \frac{\alpha_i \cdot p_i^\sigma(\mathbf{x})}{p^\sigma(\mathbf{x})} \geq \varepsilon(\mathbf{x},\sigma) \right\}\,, \quad \frac{\sum_{i\in\mathcal{A}} \alpha_i \cdot p_i^\sigma(\mathbf{x})}{p^\sigma(\mathbf{x})}\geq 1- \delta\,.
\end{align}
For a suitable \(\delta\), the set \(\mathcal{A}\) thus contains the components that significantly contribute to the score, which we call the active components, and \(\nabla_\mathbf{x} \log\,p^\sigma(\mathbf{x}) \approx \sum_{i\in\mathcal{A}} \alpha_i \cdot p_i^\sigma(\mathbf{x})/p^\sigma(\mathbf{x}) \cdot \nabla_\mathbf{x} \log p_i^\sigma(\mathbf{x})\).
The structure of \(\mathcal{A}(\mathbf{x},\sigma)\) reflects the local smoothing regime at \((\mathbf{x},\sigma)\).
Under \textit{weak smoothing} (\(|\mathcal{A}| = 1\)), the noised components remain effectively separated near \(\mathbf{x}\) and a single component dominates the score.
Under \textit{intermediate smoothing} (\(|\mathcal{A}| > 1\)), multiple components are active and their \(p_i^\sigma\) partially overlap, so that \(p^\sigma\) retains distinguishable modes corresponding to the underlying clean components but bridged by regions of non-negligible density.
In this regime, the individual component scores \(\nabla_\mathbf{x} \log p_i^\sigma(\mathbf{x})\) are dominated by the spatial structure of the components and need not align.
Under \textit{strong smoothing}, the Gaussian width exceeds the scale of the local component arrangement, the \(p_i^\sigma\) overlap to the extent that no individual component remains identifiable in \(p^\sigma\), and the component scores align.
As \(\sigma \to \infty\) we are trivially in the strong regime, and as \(\sigma \to 0\) we approach the weak regime; in between, the regime depends on the local geometry of the underlying mixture, so at a single \(\sigma\) regions near tightly-clustered components may already be strongly smoothed while regions near well-separated components remain weakly or intermediately smoothed.
Depending on component structure, the regime may also be non-monotonic in \(\sigma\), as intermediate smoothing regimes may emerge throughout a denoising process while far away component clusters separate but then return to strong smoothing once one cluster drops from the active set.

\paragraph{Smoothing of reweighting measures}
Before we can derive the scores of the skewed distributions, we have to analyze the effect of the smoothed \(p^\sigma_i(\mathbf{x})\) on the conditionals \(p^\sigma_i(y|\mathbf{x})\) and the expectations \(\mathbb{E}_{y \sim p^\sigma_i(y|\mathbf{x})}\left[w'(y) \right]\).
Formally, the conditional becomes a mixture over all potential true \(\mathbf{x}_\text{true}\) that may have produced the noisy sample \(\mathbf{x}\)
\begin{align}
    p_i^\sigma(y|\mathbf{x}) = \frac{p^\sigma_i(\mathbf{x},y)}{p^\sigma_i(\mathbf{x})} = \frac{\int p_i(\mathbf{x}_\text{true})\cdot \mathcal{N}(\mathbf{x}|\mathbf{x}_\text{true},\sigma^2\mathbf{I})\cdot p_i(y|\mathbf{x}_\text{true}) d\mathbf{x}_\text{true}}{p^\sigma_i(\mathbf{x})}\,.\label{eq:smoothed-return-conditional}
\end{align}
We therefore get the smoothed expected weight of component \(i\) dependent on the noisy \(\mathbf{x}\)
\begin{align}
    \mathbb{E}_{y \sim p^\sigma_i(y|\mathbf{x})}\left[ w'(y) \right] &=\int_y\int_{\mathbf{x}_\text{true}}\frac{p_i(\mathbf{x}_\text{true})\cdot \mathcal{N}(\mathbf{x}|\mathbf{x}_\text{true},\sigma^2\mathbf{I})\cdot p_i(y|\mathbf{x}_\text{true})}{p^\sigma_i(\mathbf{x})} \cdot w'(y)d\mathbf{x}_\text{true}dy\,,\\
    &= \frac{\int_{\mathbf{x}_\text{true}} p_i(\mathbf{x}_\text{true}) \cdot \mathcal{N}(\mathbf{x} | \mathbf{x}_\text{true}, \sigma^2\mathbf{I}) \cdot \mathbb{E}_{y \sim p_i(y|\mathbf{x}_\text{true})}[w'(y)] d\mathbf{x}_\text{true}}{p^\sigma_i(\mathbf{x})}\,,\\
    &=\mathbb{E}_{\mathbf{x}_\text{true}\sim p^\sigma_i(\mathbf{x}_\text{true}|\mathbf{x})}\mathbb{E}_{y \sim p_i(y|\mathbf{x}_\text{true})}\left[ w'(y) \right]\,,
\end{align}
where \(p^\sigma_i(\mathbf{x}_\text{true}|\mathbf{x}) = p_i(\mathbf{x}_\text{true})\cdot \mathcal{N}(\mathbf{x} | \mathbf{x}_\text{true}, \sigma^2\mathbf{I})/p_i^\sigma(\mathbf{x})\) is the posterior over latent clean data \(\mathbf{x}_\text{true}\) given the noisy observation \(\mathbf{x}\) in component \(i\) under the noise-level \(\sigma\).
Smoothing the reweighting measure thus corresponds to averaging the unnoised conditional expected weight over likely latent true data that could have generated the noisy observation.
The log-gradient of the expected weight is
\begin{align}
    \nabla_\mathbf{x}\log\mathbb{E}_{y \sim p_i^\sigma(y|\mathbf{x})}[w'(y)] &= \frac{\nabla_\mathbf{x} \int p_i^\sigma(y|\mathbf{x}) \cdot w'(y) \, dy}{\mathbb{E}_{y \sim p_i^\sigma(y|\mathbf{x})}[w'(y)]}\,,\\
    &= \int \frac{p_i^\sigma(y|\mathbf{x}) \cdot w'(y)}{\mathbb{E}_{y \sim p_i^\sigma(y|\mathbf{x})}[w'(y)]} \cdot \nabla_\mathbf{x}\log p_i^\sigma(y|\mathbf{x}) \, dy\,,\\
    &= \mathbb{E}_{y \sim \tilde{p}^\sigma_{i}(y|\mathbf{x})} \left[\nabla_\mathbf{x}\log p^\sigma_i(y|\mathbf{x}) \right]\,,\\
    &= \mathbb{E}_{y \sim \tilde{p}_i^\sigma(y|\mathbf{x})}[\nabla_\mathbf{x}\log p_i^\sigma(\mathbf{x},y)] - \nabla_\mathbf{x}\log p_i^\sigma(\mathbf{x})\,,\label{eq:skewing-log-gradient}
\end{align}
where the reweighted noised conditional \(\tilde{p}_i^\sigma(y|\mathbf{x}) = p_i^\sigma(y|\mathbf{x}) \cdot w'(y) / \mathbb{E}_{y \sim p_i^\sigma(y|\mathbf{x})}[w'(y)]\) tilts \(p_i^\sigma(y|\mathbf{x})\) toward \(y\)-values favored by \(w'\).
The log-gradients therefore point toward regions of \(\mathbf{x}\) where \(y\)-values favored by \(w'\) have high joint density under component \(i\) and noise level \(\sigma\), representing a local, intra-component axis of improvement.

\paragraph{Scores under reweighting}
Using \(\tilde{p}_i(\mathbf{x}) = s_i(\mathbf{x}) \cdot p_i(\mathbf{x})\) with \(s_i(\mathbf{x}) = \mathbb{E}_{y \sim p_i(y|\mathbf{x})}[w'(y)]/Z_i\), a single smoothed and skewed component factorizes as
\begin{align}
    \tilde{p}^\sigma_i(\mathbf{x}) &= \int \frac{\mathbb{E}_{y \sim p_i(y|\mathbf{x}_\text{true})}[w'(y)]}{Z_i} \cdot p_i(\mathbf{x}_\text{true}) \cdot \mathcal{N}(\mathbf{x} | \mathbf{x}_\text{true}, \sigma^2\mathbf{I})\, d\mathbf{x}_\text{true}\,,\\
    &= \underbrace{\frac{\mathbb{E}_{y \sim p^\sigma_i(y|\mathbf{x})}[w'(y)]}{Z_i}}_{=:\, s^\sigma_i(\mathbf{x})} \cdot\, p^\sigma_i(\mathbf{x})\,, \label{eq:smoothed-skewing-function}
\end{align}
where we denote the smoothed skewing function \(s_i^\sigma(\mathbf{x})\) and \(\tilde{p}^\sigma := \tilde{p} * \mathcal{N}(0,\sigma^2\mathbf{I})\).
We can now substitute the skewed distribution \(\tilde{p}(\mathbf{x})\) from \eqref{eq:skewed-mixture-distribution} into \eqref{eq:smoothed-mixture-score}, to obtain the score of the reweighted mixture distribution
\begin{align}
    \nabla_\mathbf{x}\log \tilde{p}^\sigma(\mathbf{x}) &= \sum_{i\in\mathcal{I}}\tilde{\alpha}_i\cdot \frac{\tilde{p}^\sigma_i(\mathbf{x})}{\tilde{p}^\sigma(\mathbf{x})}\cdot \nabla_\mathbf{x} \log \tilde{p}^\sigma_i(\mathbf{x}) \,,\\
    &= \sum_{i\in\mathcal{I}} \underbrace{\frac{\alpha_i \cdot p^\sigma_i(\mathbf{x}) \cdot \mathbb{E}_{y \sim p^\sigma_i(y|\mathbf{x})}\left[w'(y) \right]}{\sum_{j\in\mathcal{I}}\alpha_j\cdot p^\sigma_j(\mathbf{x}) \cdot \mathbb{E}_{y \sim p^\sigma_j(y|\mathbf{x})}\left[w'(y) \right]}}_{:=\gamma^\sigma_i(\mathbf{x})} \cdot \nabla_\mathbf{x} \log \left( s^\sigma_i(\mathbf{x})\cdot p^\sigma_i(\mathbf{x})\right) \,,\label{eq:posterior-responsibilities}\\
    &= \sum_{i\in\mathcal{I}} \gamma^\sigma_i(\mathbf{x}) \cdot \left(\nabla_\mathbf{x} \log s^\sigma_i(\mathbf{x}) + \nabla_\mathbf{x} \log  p^\sigma_i(\mathbf{x})\right)\,.\label{eq:skewed-mixture-score}
\end{align}
The skewed score is therefore a weighted combination of the reweighted component scores, each of which is itself the sum of the smoothed component score and the log-gradient of the smoothed skewing function.
The weight \(\gamma^\sigma_i(\mathbf{x})\)---which in the further derivation we call the posterior responsibility of component \(i\)---corresponds to the relative ability of the noised and skewed mixture components to explain the sample.
The log-gradient of the skewing function of component \(i\) corresponds to the log-gradient of its smoothed expected weight.
The active set after reweighting
\begin{align}
       \tilde{\mathcal{A}}(\mathbf{x}, \sigma) := \left\{ i \;\middle|\; \gamma^\sigma_i(\mathbf{x}) \geq \tilde{\varepsilon}(\mathbf{x},\sigma) \right\}\,, \sum_{i\in\mathcal{\tilde{A}}} \gamma_i^\sigma(\mathbf{x})\geq 1- \delta\,,
\end{align}
need not coincide with the active set before reweighting. 
We here want to point out two special cases:
\textit{a) Weak posterior shift}:
If all active components locally approximately have the same expected weight and no inactive component has a much higher one, the posterior responsibilities differ only mildly from the prior ones \(\gamma_i^\sigma(\mathbf{x}) \approx \alpha_i\cdot p_i^\sigma(\mathbf{x})/p^\sigma(\mathbf{x})\) and the active components before and after reweighting are equivalent \(\tilde{\mathcal{A}}(\mathbf{x},\sigma) = \mathcal{A}(\mathbf{x},\sigma)\).
This is trivially true if only a single component is active before and after reweighting.
\textit{b) Strong posterior shift}:
If a single component \(j\) emits an expected weight high enough to outweigh the prior responsibilities of all others, the posterior responsibility and consequently the score will be dominated by this component: \(\gamma^\sigma_j(\mathbf{x})\geq 1-\delta,\ \gamma^\sigma_i(\mathbf{x}) \approx 0, \ \forall i\neq j\) and therefore \(\tilde{\mathcal{A}}(\mathbf{x},\sigma) = \{j\} \ne \mathcal{A}(\mathbf{x},\sigma)\).
This extends to the case of multiple active components falling into a cluster \(\tilde{\mathcal{A}}(\mathbf{x},\sigma)\ne \mathcal{A}(\mathbf{x},\sigma)\) that jointly exhibit significantly higher expected weights than other components \(\sum_{j\in\tilde{\mathcal{A}}}\gamma^\sigma_j(\mathbf{x}) \geq 1-\delta \text{, and }\gamma^\sigma_i(\mathbf{x}) \approx 0, \forall i \notin \tilde{\mathcal{A}}(\mathbf{x},\sigma)\).
These regimes should be understood as endpoints of a continuum of posterior responsibility patterns, which smoothly interpolate and transition between each other over the course of the denoising process.

\paragraph{Guiding the diffusion process by combining predictions}
In analogy to classifier-free guidance, that combines conditional and unconditional scores through \((1-s)\cdot\nabla_\mathbf{x} \log p(\mathbf{x}|\emptyset) + s\cdot \nabla_\mathbf{x} \log p(\mathbf{x}|c)\), we now propose to guide the sampling process using a combination of the original and the reweighted scores
\begin{align}
    \nabla_\mathbf{x}\log\hat{p}^\sigma(\mathbf{x}):=\nabla_\mathbf{x} \log p^\sigma(\mathbf{x}) + s \cdot \underbrace{(\nabla_\mathbf{x} \log \tilde{p}^\sigma(\mathbf{x}) - \nabla_\mathbf{x} \log p^\sigma(\mathbf{x}))}_{:=\mathbf{d}(\mathbf{x},\sigma)}\,,\label{eq:reweighting-guided-score}
\end{align}
where \(\mathbf{d}(\mathbf{x},\sigma)\) is the score mismatch of the skewed and the unskewed distribution and \(s\) is the guide scale that controls the strength of the applied guidance.
Empirically we know that in classifier-free guidance best results are often obtained for \(s>1\), which corresponds to guiding the sample along a vector that points in some direction in data space (e.g., towards higher return in a reinforcement learning setting), rather than merely interpolating between conditional and unconditional predictions.
Note that classifier-free guidance can be seen as a special case of our method, in that the weight is a Dirac delta \(w(y) = \delta(y - c)\) at the conditioning value \(c\), which yields \(\tilde{p}(\mathbf{x}) = p(\mathbf{x}|c)\).
Using \eqref{eq:smoothed-mixture-score} and \eqref{eq:skewed-mixture-score}, we obtain
\begin{align}
    \mathbf{d}(\mathbf{x},\sigma)
    &= \sum_{i\in\mathcal{I}} \left(\gamma^\sigma_{i}(\mathbf{x}) - \alpha_i \cdot \frac{p^\sigma_i(\mathbf{x})}{p^\sigma(\mathbf{x})}\right)\cdot \nabla_\mathbf{x}\log p^\sigma_i(\mathbf{x}) + \gamma^\sigma_{i}(\mathbf{x}) \cdot \nabla_\mathbf{x}\log s^\sigma_{i}(\mathbf{x})\,,\label{eq:score-mismatch-decomposition}
\end{align}
with \(0\leq\sum_{i\in\mathcal{I}}|\gamma^\sigma_{i}(\mathbf{x}) - \alpha_i\cdot p_i^\sigma(\mathbf{x})/p^\sigma(\mathbf{x})|<2\) and \(\sum_{i\in\mathcal{I}}\gamma^\sigma_{i}(\mathbf{x}) = 1\).
The score mismatch thus consists of two terms: an inter-component displacement term, induced by the reallocation of mass toward components favored under \(w'\), and an intra-component term, aggregating the within-component axes of improvement of those same favored components.

The behavior of the score mismatch depends on the local geometry of the data distribution and on the noise level \(\sigma\). 
We distinguish two regimes based on whether the conditional and unconditional scores point to the same or to different components of the data distribution, corresponding to weak and strong posterior shift, respectively.
In the \emph{inter-mode} regime, they point to different components, and, as we assume smooth intra-component value gradients and spatial separation of components, the inter-component term may dominate \eqref{eq:score-mismatch-decomposition}.
Extrapolating beyond the conditional score then follows a direction that need not correspond to a coherent axis of improvement.
In the \emph{intra-mode} regime, they point to the same component such that the inter-component term of \eqref{eq:score-mismatch-decomposition} approximately vanishes and the mismatch reduces to the intra-component skewing gradients \(\nabla_\mathbf{x}\log s^\sigma_i(\mathbf{x})\). 
Under our assumption of smooth value surfaces, these gradients track local value gradients within the active component. 
Extrapolation beyond the conditional score then follows a stable axis of intra-component improvement.

We can now re-introduce the weighting scheme from \eqref{eq:boltzmann-weight}.
With \(w'(y) = \exp(\beta \cdot y)\) and \(y = V_i(\mathbf{x}_\text{true})\) on the support of component \(i\), expanding in \(\beta\) gives
\begin{equation}\label{eq:skewing-cumulant-expansion}
    \log \mathbb{E}_{p_i^\sigma(\mathbf{x}_\text{true}|\mathbf{x})}[\exp(\beta \cdot V_i(\mathbf{x}_\text{true}))] = \beta \cdot V^\sigma_i(\mathbf{x}) + \frac{\beta^2}{2} \cdot \operatorname{Var}_{p_i^\sigma(\mathbf{x}_\text{true}|\mathbf{x})}[V_i(\mathbf{x}_\text{true})] + \mathcal{O}(\beta^3)\,,
\end{equation}
where \(V^\sigma_i(\mathbf{x}) := \mathbb{E}_{p_i^\sigma(\mathbf{x}_\text{true}|\mathbf{x})}[V_i(\mathbf{x}_\text{true})]\) is the smoothed value and the variance is taken over the clean samples compatible with \(\mathbf{x}\) at noise level \(\sigma\).
Since only the \(\mathbf{x}\)-dependence of the remaining terms enters the score, \(\nabla_\mathbf{x}\log s^\sigma_i(\mathbf{x}) \approx \beta \cdot \nabla_\mathbf{x} V^\sigma_i(\mathbf{x})\) holds if these change only slowly with \(\mathbf{x}\), e.g., at low \(\sigma\) and on smooth value surfaces.
As the posterior responsibilities remain close to the prior ones during intra-mode guidance, the combined prediction simplifies to
\begin{equation}
\nabla_\mathbf{x}\log p^\sigma(\mathbf{x})+s\cdot \mathbf{d}(\mathbf{x},\sigma) \approx \sum_{i\in\mathcal{I}} \gamma^\sigma_{i}(\mathbf{x}) \cdot \big(\nabla_\mathbf{x}\log p^\sigma_i(\mathbf{x}) + s \cdot \beta \cdot \nabla_\mathbf{x} V^\sigma_i(\mathbf{x})\big)\,.
\end{equation}
The guide scale \(s\) therefore approximately acts as a multiplier on the reweighting temperature \(\beta\) for the intra-component value gradients at each noise level (not for the resulting sampling distribution). 
This allows inference-time guidance to amplify the value-gradient signal beyond what reweighting alone can achieve, mitigating the batch-size bound and finite-data limitations on \(\beta\) identified in \appref{subapp:formalization-skewing-by-reweighting}.
\Figref{fig:sweep-static-guide-scale} suggests that a suitably strong \(s\) lifts downstream performance on the \emph{medium-replay} and \emph{medium} datasets beyond reweighting alone.

\subsection{Adaptive Diffusion Guidance}\label{subapp:formalization-adaptive-guidance}
As discussed above, we differentiate between two qualitatively different guidance regimes: \textit{intra-} and \textit{inter-mode guidance}.
We will now discuss how these different regimes give rise to the strong hyperparameter brittleness, observed in classifier-free guidance style return optimization.
Then we propose a methodology to adapt the guide scale to the prevalent pathology.

\paragraph{Under- and overguidance}
The two guidance regimes give rise to opposite failure modes under a misaligned guide scale \(s\).
\emph{Overguidance} arises when the guided score \(\nabla_\mathbf{x}\log\hat{p}^\sigma\) points outside the support of the noised marginal at noise level \(\sigma\).
The denoising process can then drift off the noised marginal and subsequent steps may not recover it, yielding unrealistic samples.
This is most pronounced in inter-mode regimes under intermediate smoothing, where \(\sigma\) is comparable to the inter-component distances in the active set and the noised marginal retains component structure.
Conversely, under strong smoothing, the noised marginal is dominated by the broad Gaussian kernel and the guided score remains aligned with its support.
\emph{Underguidance} arises when the guided score points within the high-density region of the active component rather than toward its high-performing long tail.
This is most pronounced in intra-mode regions, where the mismatch carries only the weak intra-component value gradient and small \(s\) leaves this signal underexploited.
This justifies the necessity of careful adaptation of \(s\) to the geometric and value structure of the dataset.
Datasets consisting of a single component with homogeneous value distribution typically require high \(s\) to exploit the weak intra-mode value gradients.
Datasets with multiple components of markedly different value distributions instead require moderate \(s\) to avoid overguidance during inter-mode steering.
We can observe these dual failure modes in \figref{fig:sweep-static-guide-scale}, where datasets exhibit different regions of high-performing guide scales \(s\) with performance dropping for values outside the respective optimal set.

More generally, the prevalent regime can shift within a single denoising trajectory and transition between phases prone to over- and to underguidance depending on the dataset's geometry and value structure.
The risk of overguidance arises when components separate at a given noise level \(\sigma\) and sampling should be steered toward the high-performing subspace without the guided score leaving the noised marginal.
Such transitions mark decision points at which the sample commits to a high-performing component, yielding substantial gains.
Once weaker components drop from the active set, the process enters the intra-mode regime, where a larger guide scale can avoid underguidance.
This motivates an adaptive guide scale that adjusts to the prevalent regime, mitigating hyperparameter brittleness across tasks and balancing high-return sampling with manifold fidelity within a single denoising process.

\paragraph{Distinguishing guidance modes}
Suppose we employ two different reweighting schemes \(w'_+(y)\) and \(w'_-(y)\) that satisfy \(\nabla_\mathbf{x}\log \mathbb{E}_{y \sim p^\sigma_i(y|\mathbf{x})}\left[ w_+'(y) \right] = - \nabla_\mathbf{x}\log \mathbb{E}_{y \sim p^\sigma_i(y|\mathbf{x})}\left[ w_-'(y) \right]\) and therefore \(\nabla_\mathbf{x}\log s_{+,i}^\sigma(\mathbf{x}) = - \nabla_\mathbf{x}\log s_{-,i}^\sigma(\mathbf{x})=:\nabla_\mathbf{x}\log s_{i}^\sigma(\mathbf{x})\).
We call these two reweightings conjugate as they skew the sampling distribution in opposite directions.
Reweighting the original data distribution with the two different weights individually yields two skewed distributions \(\tilde{p}_+(\mathbf{x})\) and \(\tilde{p}_-(\mathbf{x})\).
Given the noised scores of a skewed and the unskewed distribution we obtain the two score mismatches
\begin{align}
    \mathbf{d}_{-}(\mathbf{x},\sigma) &\approx \sum_{i\in\mathcal{I}} \left(\gamma^\sigma_{-,i}(\mathbf{x}) - \alpha_i \cdot\frac{p^\sigma_i(\mathbf{x})}{p^\sigma(\mathbf{x})} \right)\cdot \nabla_\mathbf{x}\log p^\sigma_i(\mathbf{x}) - \gamma^\sigma_{-,i}(\mathbf{x})\cdot\nabla_\mathbf{x}\log s_{i}^\sigma(\mathbf{x})\,,\\
    \mathbf{d}_{+}(\mathbf{x},\sigma) &\approx \sum_{i\in\mathcal{I}} \left(\gamma^\sigma_{+,i}(\mathbf{x}) - \alpha_i \cdot \frac{p^\sigma_i(\mathbf{x})}{p^\sigma(\mathbf{x})} \right) \cdot \nabla_\mathbf{x}\log p^\sigma_i(\mathbf{x}) + \gamma^\sigma_{+,i}(\mathbf{x})\cdot\nabla_\mathbf{x}\log s_{i}^\sigma(\mathbf{x})\,.
\end{align}
For inter-mode guidance, the posterior responsibilities \(\gamma^\sigma_{+,i}(\mathbf{x})\) and \(\gamma^\sigma_{-,i}(\mathbf{x})\) saturate on different component clusters and the posterior active sets \(\tilde{\mathcal{A}}_+(\mathbf{x},\sigma)\) and \(\tilde{\mathcal{A}}_-(\mathbf{x},\sigma)\) are effectively disjoint.
Both inter-component terms then point from the same prior-weighted mean of the component scores toward the scores of differently favored components, and the intra-component terms carry the skewing gradients of these components, such that the two score mismatches are different combinations of the gradient directions \(\nabla_\mathbf{x}\log p^\sigma_i(\mathbf{x})\) and \(\nabla_\mathbf{x}\log s^\sigma_{i}(\mathbf{x})\).
As the per-component directions are generically distinct and, in high-dimensional trajectory spaces, nearly orthogonal, the resulting score mismatches generally represent weakly correlated directions in the data space.
Conversely, in the \emph{intra-mode} guidance regime, the reweighting between components is negligible and the per-component skewing gradients dominate the score mismatches, such that \(\mathbf{d}_{+}(\mathbf{x},\sigma)\) and \(\mathbf{d}_{-}(\mathbf{x},\sigma)\) are approximately antiparallel.
From this observation we propose to identify the guidance regime from the geometric distinction of the conjugate score mismatch vectors: inter-mode guidance for weakly correlated vectors and intra-mode guidance for antiparallel ones.

We note that this geometric distinction can break down in three ways.
First, the per-component directions \(\nabla_\mathbf{x}\log p_i^\sigma(\mathbf{x})\) and \(\nabla_\mathbf{x}\log s_{i}^\sigma(\mathbf{x})\) can become aligned across components.
In high-dimensional trajectory spaces, this is generally unlikely, since independently chosen directions are nearly orthogonal with high probability; however, system level gradient alignment such as a common axis of improvement on \(w'(y)\) may exist in certain datasets.
Second, when few components are active, vectors span a low-dimensional subspace and the two mismatches may become collinear.
In the extreme case of active components that take only two value levels and weak skewing gradients \(\nabla_\mathbf{x}\log s_{i}^\sigma(\mathbf{x})\), both inter-component terms point from the shared prior-weighted mean in opposite directions, and we get antiparallel targets by construction, such that the adaptive guide scale does not attenuate guidance.
With two active components, attenuation therefore relies on non-negligible skewing gradients within the favored components.
Third, the distinction requires \(\beta\) to be large enough for the responsibilities \(\gamma^\sigma_{\pm,i}(\mathbf{x})\) to saturate on different components. 
To first order in \(\beta\), both mismatches reduce to \(\pm\beta\cdot\nabla_\mathbf{x}\sum_{i\in\mathcal{I}} \alpha_i\, p^\sigma_i(\mathbf{x})/p^\sigma(\mathbf{x})\cdot V^\sigma_i(\mathbf{x})\), the gradient of the mixture's smoothed value, and are antiparallel in either regime; for small \(\beta\) relative to the value gap between active components, inter-mode steering is thus not attenuated. This motivates the lower bound on \(\beta_\text{max}\) noted in \secref{sec:results}.

We now propose an adaptive guide scale that tests for the geometric distinction via the cosine similarity of the score mismatches
\begin{align}
    s(\mathbf{x},\sigma) &:= 1 + s'\cdot \hat{s}(\mathbf{x},\sigma)\,, \\
    \hat{s}(\mathbf{x},\sigma) &:= \big[ -\cos\vartheta(\mathbf{x},\sigma)\big]_+^p\,, \\
    \cos\vartheta(\mathbf{x},\sigma) &:= \frac{\langle \mathbf{d}_+(\mathbf{x},\sigma), \mathbf{d}_-(\mathbf{x},\sigma) \rangle}{\|\mathbf{d}_+(\mathbf{x},\sigma)\| \cdot \|\mathbf{d}_-(\mathbf{x},\sigma)\|}\,,
\end{align}
where \(s'\) sets the maximum guidance amplification and \(p\) controls the sharpness of attenuation away from the antiparallel regime.
Extending the weighting scheme derived in \eqref{eq:boltzmann-weight} for our offline reinforcement learning setting, we employ the pair of reweights \(w'_+(y) = \exp(\beta \cdot y)\) and \(w'_-(y) = \exp(-\beta \cdot y)\) that approximately exhibit conjugacy for smooth value surfaces (see \eqref{eq:skewing-cumulant-expansion}).
\Figref{fig:hp-grid-cfg-vs-tgdp-locomotion} shows that the resulting adaptive guidance substantially broadens the range of well-performing hyperparameter settings compared to return-conditioned CFG.

\subsection{Practical Considerations}\label{subapp:formalization-practical-considerations}
Above, we have derived the theoretical foundations and behavior of reweighting-induced skewing in diffusion models, including their effect on the score function and implications for guidance strategies.
We now discuss some practical considerations for our implementation and link our derivations to the specific context of generative planning for offline reinforcement learning.

\paragraph{Validity of our modeling assumptions for offline reinforcement learning data}
Our derivations in \appref{app:formalization} assume a data-generating distribution that decomposes into well-separated components~$i$ with density $p_i(\mathbf{x})$, each emitting its own smooth performance distribution $p_i(y\mid\mathbf{x})$. 
We refer to such a component as a \textit{probabilistic mode} of the data distribution. 
Our analysis of intra- vs. inter-mode steering and target collinearity results from this modeling assumption. 

The mixed-quality datasets analyzed in \appref{app:qualitative-analysis} and \secref{sec:approach} are instead constructed by recording interactions of one or more data-generating policies with a shared environment and task (e.g., hopper).
From these we model distributions over fixed-length state trajectory snippets \(\boldsymbol{\tau} = \boldsymbol{s}_{t:t+H}\) and corresponding discounted returns \(g_t\).
We refer to the trajectory distribution induced by a single such policy as a \textit{behavioral mode}. 
The different datasets (e.g., medium-expert) are then constructed by concatenating the resulting trajectories from different policies. 
Our qualitative analysis assumes a close correspondence between the two notions in the context of the D4RL locomotion datasets when generating data from the state-conditional trajectory distribution \(p(\boldsymbol{s}_{t+1:t+H}\mid \boldsymbol{s}_{t})\).

The relationship between behavioral and probabilistic modes is in general nontrivial.
For a linear Gaussian policy interacting with linear Gaussian dynamics, a single behavioral mode induces exactly one probabilistic mode, since the resulting trajectory distribution is itself Gaussian.
As stochasticity, nonlinearities in policy and environment, and the trajectory horizon $H$ grow, the trajectory distribution may fragment into several well-separated regions and thereby induce multiple probabilistic modes per behavioral mode.
These induced modes may in principle carry differing return statistics, but the \emph{medium} datasets (single behavioral mode) exhibit neither pronounced posterior shift towards high return (see \figref{fig:guidance-regimes-hopper} and \appref{subapp:analysis-mode-separation}) nor performance loss under reasonably strong guide scaling (see \figref{fig:sweep-static-guide-scale}), supporting the assumption of a small number of probabilistic modes with similar return distributions and thus predominantly weak posterior shift.
Conversely, distinct behavioral modes may generally induce probabilistic modes with overlapping support or similar return statistics.
In the D4RL locomotion datasets, however, the underlying policies differ markedly in proficiency, so that the \emph{medium} and \emph{expert} behavioral modes (the \emph{replay} technically constitutes multiple behavioral modes as the data is generated by a policy updated throughout the course of data collection) induce probabilistic modes that remain largely disjoint and emit clearly different return distributions, giving rise to components of strong posterior shift.

\paragraph{Value estimation}
In our derivations in \twoapprefs{subapp:formalization-skewing-by-reweighting}{subapp:formalization-guidance-with-reweights}, we assumed access to the true value function \(V_i(\boldsymbol{\tau}) = \mathbb{E}_{g \sim p_i(g|\boldsymbol{\tau})}\left[ g\right]\).
However, in practice, we cannot directly access this and instead have to estimate it using a parametrized model \(\hat{V}_\phi(\boldsymbol{\tau})\).
Experimentally (see \appref{subapp:analysis-sample-return-reweighting}) we obtained comparable performance when skipping the value-estimation, instead reweighting by the discounted cumulative future return \(g_i\) of the respective sample \(\boldsymbol{\tau}_i\) directly, \(w'(g_i) = \exp(\beta \cdot g_i)\).
The resulting sampling distribution becomes
\begin{align}
    \tilde{p}(\boldsymbol{\tau}) &\propto p(\boldsymbol{\tau}) \cdot \mathbb{E}_{g \sim p(g|\boldsymbol{\tau})} \left[ \exp(\beta \cdot g) \right]\,,\\ 
    &= p(\boldsymbol{\tau}) \cdot \exp(\beta \cdot V(\boldsymbol{\tau})) \cdot \mathbb{E}_{g \sim p(g|\boldsymbol{\tau})} \left[\exp(\beta\cdot(g-V(\boldsymbol{\tau})))\right]\,.
\end{align}
Beyond biasing towards regions of high expected return \(V(\boldsymbol{\tau})\), this formulation additionally favors behaviors with high return variance due to the convexity of \(\exp(\cdot)\).
Note that return variance in trajectory distributions may be a consequence of randomness of the environment and the data-generating policy.
In stochastic environments, this induces risk-seeking behavior, as behaviors with volatile, occasional high returns may be favored over robust but intermediate returns.
On the other hand, accentuating the tails of the return distribution mitigates the dependence of the value function on the data-generating policy.
As \(V(\boldsymbol{\tau})\) represents the expected value of the future discounted return when executing behavior \(\boldsymbol{\tau}\) and following the data-generating policy after, the bias towards higher values may help to approximate the optimal value function \(V^*(\boldsymbol{\tau})\).
With stochastic returns, the return variance of \(p_i(g|\boldsymbol{\tau})\) adds to the variance term in \eqref{eq:skewing-cumulant-expansion}, such that our collinearity assumption no longer holds if this variance varies significantly within a component.
In theory, the performance of our algorithm should thus be affected by high variance. 
We assume that modeling system behaviors \(\boldsymbol{\tau}\) as temporally extended plans of horizon \(H\) partially mitigates the effect of broad return distributions as the variance of the conditional distributions \(p_i(g|\boldsymbol{\tau})\) decreases for long horizons \(H\) if the environment and the data-generating policy exhibit weak stochasticity.

\paragraph{Finite batch size}
In \eqref{eq:reweighted-loss-batch-estimator}, we have shown a batch estimator for the reweighted loss function that includes a batch estimate of the weight \(w(y)\).
However, in further derivations we have not considered the influence of the batch size.
In practice, batch sizes are limited, which poses an upper bound on the amount of reweighting applied as \(0<w(y)<B\), where \(B\) is the batch size, effectively dampening the effect on the reweighted sampling distribution.
The sampling distribution after reweighting is therefore limited by \(0<\tilde{p}(\mathbf{x})< p(\mathbf{x})\cdot B\).
In practice, the reweighting should be even weaker, as single samples dominating the loss may destabilize training.
As a consequence, reweighting alone may not sufficiently skew the sampling distribution to robustly sample from subspaces that have limited support under the original data distribution but are strongly favored by the unnormalized weights \(w'(y)\).
This limitation is particularly pronounced for mixture distributions where high-performing components constitute a small fraction of the training data.
Recall that this led us to introduce the classifier-free guidance-style combination of skewed and unskewed score functions in \appref{subapp:formalization-guidance-with-reweights}.
In addition, the batch-dependent normalization constant \(\sum_{j=0}^{B-1}w'(y_j)\) exhibits high variance when \(B\) is small.
To avoid these batch-dependent limitations in our exponential reweighting from \eqref{eq:boltzmann-weight}, we tried out skipping batch normalization, instead setting \(Z \approx \exp\left(\beta^2/2\right)\,,\)
which is approximately valid as we normalize our returns to zero mean and unit variance.
However, employing batch normalization significantly stabilizes training convergence.
We therefore choose to select large batch sizes (256 in our experiments) to minimize these limitations and select \(\beta\) in a reasonable range to avoid destabilizing training, but acknowledge that this may degrade performance, especially on datasets with few high-performing samples.

\paragraph{Normalized utility function}
We so far have not posed any requirements on the measure \(y\).
However, as we deal with limited data and model capacity, in practice the scale of the measure has to match the reweighting scheme such that weights are not unbounded.
Typically this is achieved by normalizing \(y\) such that the weights \(w'_\text{min} \leq w'(y) \leq w'_\text{max}\), effectively preventing numerical instabilities.
However, in order to achieve relevant reweighting even in datasets with few extreme values of the measure \(y\), we here normalize to zero mean and unit variance to obtain \(y'_i = \frac{y_i-\mu_y}{\sigma_y}\), where \(\mu_y\) and \(\sigma_y\) are the empirical mean and standard deviation of \(y\) across the dataset.
For the special case of our reweighting scheme from \eqref{eq:boltzmann-weight}, we then compute the Boltzmann weights as \(w'(g'_i) = \exp\bigl(\beta \cdot g'_i\bigr)\), where \(g'_i\) is the normalized return.
This preserves sensitivity to both high- and low-utility samples without letting the scale of the raw returns dictate the weights.

\paragraph{Substituting the score to match EDM formulation}
 Up to now, our derivations were in terms of the score functions \(\nabla_\mathbf{x}\log p^\sigma(\mathbf{x})\) and \(\nabla_\mathbf{x}\log \tilde{p}^\sigma(\mathbf{x})\). 
 Since in this paper we utilize EDM as our diffusion formulation, in practice, we approximate the ideal denoisers \(D(\mathbf{x};\sigma)\) and \(\tilde{D}(\mathbf{x};\sigma)\), where the latter denotes the ideal denoiser for the reweighted distribution \(\tilde{p}(\mathbf{x})\) for the noise level \(\sigma\). 
 We here want to note that we can define an analogous argument based on the ideal denoisers as \(\nabla_\mathbf{x} \log p^\sigma(\mathbf{x}) = {(D(\mathbf{x};\sigma)-\mathbf{x})}/{\sigma^2}\).
We can therefore equivalently define the denoiser mismatch as
\begin{align}
    \mathbf{d}^\text{denoiser}(\mathbf{x},\sigma) := \tilde{D}(\mathbf{x};\sigma) - D(\mathbf{x};\sigma) = \sigma^2\cdot \mathbf{d}^\text{score}(\mathbf{x},\sigma)\,.
\end{align}
The cosine similarity is scale-invariant, so \(s(\mathbf{x},\sigma)\) is unaffected.

\section{Qualitative Analysis On Mixed-Quality Datasets}\label{app:qualitative-analysis}
This appendix extends the qualitative evaluations from \secref{sec:approach} of the TGDP framework in D4RL locomotion environments. 
It progressively investigates and motivates the design decisions and parameter settings of our final algorithm, alongside our derivations in \appref{app:formalization}.
The previous appendix has heavily leveraged the modeling assumption of \textit{probabilistic modes} as separated components in data space.
In this appendix we discuss \textit{behavioral modes} which refer to data from distinct generating policies.
We here largely assume a close connection between the two different mode terms (in particular: largely intra-mode guidance for datasets with a single behavioral mode; significant parts of inter-mode guidance for datasets with multiple behavioral modes) and analyze the validity of this connection in the context of generative planning for offline reinforcement learning in \appref{subapp:formalization-practical-considerations}.

\Appref{subapp:analysis-value-surfaces-behavioral-modes} shows that return manifolds are smooth within behavioral modes and exhibit pronounced discontinuities between modes.
We then ablate the individual parts of TGDP by (a) training with the temperature-based reweighted loss function and sampling for different temperatures \(\beta\) in \appref{subapp:analysis-temperature-reweighting}, (b) combining unbiased and reweighted scores in a classifier-free guidance fashion for different guide scales \(s\) without adaptation in \appref{subapp:analysis-static-guide-scale}, and (c) the full adaptive guidance for different temperatures $\beta_{\max}$ in \appref{subapp:analysis-adaptive-guidance-temperatures}.
\Appref{subapp:analysis-value-gradient-ascent} relates temperature-conditioned score functions to gradient ascent on the value function, and \appref{subapp:analysis-mode-separation} illustrates the full argument on single start states.
Finally, \appref{subapp:analysis-sample-return-reweighting} shows empirically that we can reweight directly by sample returns, bypassing value function estimation.

\subsection{Value Surfaces Within And Between Behavioral Modes}\label{subapp:analysis-value-surfaces-behavioral-modes}
\begin{figure}[t]
    \centering
    \includegraphics[width=\linewidth]{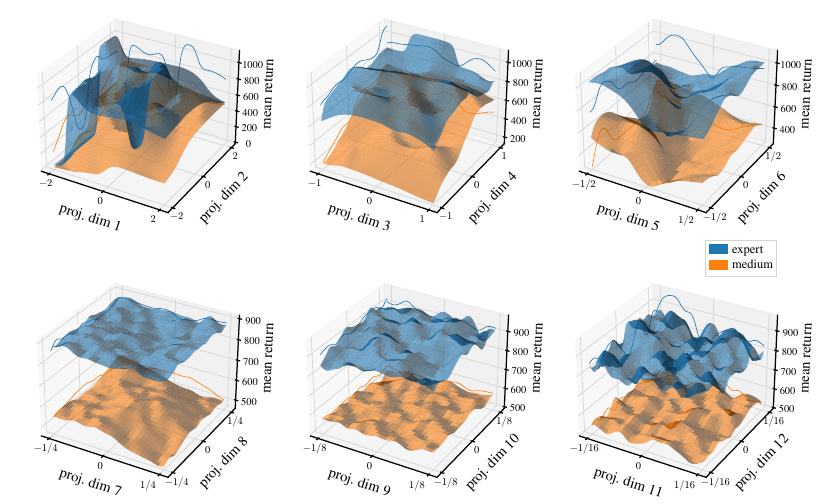}
    \caption{Value surfaces on the medium and expert trajectory manifold in hopper-medium-expert-v2 under six PCA 2D projections of state-only trajectories (\(\text{horizon}=32\), \(\gamma=0.997\)), shown at multiple resolutions. Within each behavioral mode, the projected value surface is relatively smooth, whereas it differs sharply across modes. This intra-mode smoothness supports aggressive scaling of guidance vectors along on-manifold return gradients. By contrast, inter-mode discontinuities require careful guidance scaling during sampling to avoid leaving the marginal distribution.}
    \label{fig:value-surfaces-hopper-medium-expert}
\end{figure}

In \secref{sec:approach}, we hypothesize that each behavioral mode (e.g., medium, expert) in the dataset defines a smooth manifold in trajectory space, on which the distribution of discounted future return (and therefore also the value function) varies continuously with trajectory perturbations. 
\Figref{fig:value-surfaces-hopper-medium-expert} illustrates this hypothesis using the hopper-medium-expert-v2 dataset. 
We project the value surfaces of the medium and expert modes onto six distinct 2D subspaces of the trajectory data (state sequences over a horizon of 32 steps, discounted with \(\gamma = 0.997\)) and show patches of varying resolution.
Note that this is a very coarse illustration as we marginalize over most dimensions of the trajectory space.
Within each behavioral mode, the projected return landscape varies gradually along the projection directions, whereas it differs sharply between modes.
This structure enables continuous optimization paths within a mode towards higher returns, by estimating and following the value gradients of the trajectory manifold. 
The smoothness within each manifold is critical for classifier-free guidance (and therefore TGDP), which combines conditional (i.e., return-guided) and unconditional predictions via the guide scale \(s\) to interpolate between, or even extrapolate beyond denoising targets that remain on the same manifold.
In contrast, inter-mode paths are typically discontinuous because the corresponding trajectory manifolds are often disjoint or separated by low-density regions.
When behavioral modes emit markedly different return statistics, reweighting the loss function induces strong shifts between unconditional and conditional denoising targets (see \appref{subapp:formalization-guidance-with-reweights}). 
Extrapolating denoising targets across modes can therefore divert sampling away from the noised marginal since vectors that connect disjoint manifolds do not represent meaningful directions in trajectory space.
This suggests distinct strategies: interpolation at critical timepoints when steering toward a higher-performing mode manifold; and extrapolation when exploiting the internal return gradients within one connected mode.

\subsection{Temperature-Based Reweighting of Sampling Distributions}\label{subapp:analysis-temperature-reweighting}
\begin{figure}
    \centering
    \includegraphics[width=\linewidth]{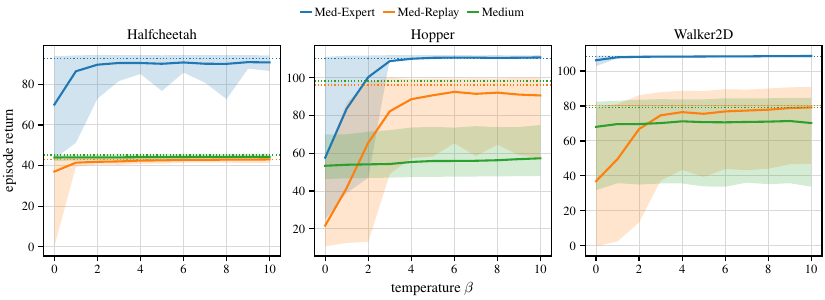}
    \caption{Episode returns in D4RL locomotion tasks under temperature-based loss reweighting averaged over three trainings × 300 evaluations; shaded areas show 90\% return quantiles; dotted lines, final performance as reported in \secref{sec:results}; higher is better. Higher temperatures bias sampling towards better-performing behaviors, with dataset-specific effects: near-optimal returns on \textit{medium-expert} due to sharp inter-mode return gaps; moderate gains for \textit{medium-replay} from upweighting well-performing behaviors; minimal improvement on \textit{medium} due to narrow, unimodal return distributions.}
    \label{fig:sweep-temperature-reweighting-only}
\end{figure}

In \secref{sec:approach} we describe a temperature-based loss reweighting to enable sampling from a shifted distribution.
In this appendix we empirically explore to what extent temperature-based training alone can yield effective conditioning on high return by simply following the temperature-conditioned denoising targets \(D_\theta(\mathbf{x}_t;\sigma,\beta)\) without extrapolation.
\Figref{fig:sweep-temperature-reweighting-only} shows mean episode return over three trainings × 300 evaluations for the D4RL locomotion environments when sampling from the reweighted distribution for different temperatures \(\beta\).
Models in this analysis are trained with \(\beta_\text{max}=10\), so all evaluated temperatures lie within the training range.
Note that peak episode-level performance requires tight concentration of plan-level samples within the high-performing subspace, as typically even few suboptimal decisions can lead to poor overall performance (see \figref{fig:diffusion-planning-operational-levels}).

Zero-temperature reweighting yields unbiased samples reflecting the original plan distribution, resulting in a broad distribution of episode returns. 
Increasing the temperature progressively biases the sampling towards high-performing subspaces of the data distribution.
Different datasets exhibit qualitatively distinct responses that reflect their manifold structure and return distributions.
For the \textit{medium-expert} datasets, conditioning on sufficiently high temperature achieves near-optimal performance. 
Our analysis in \appref{subapp:formalization-skewing-by-reweighting} indicates that the steep value function differences between behavioral modes, paired with balanced support across modes, enable reliable sampling of the expert mode through reweighting alone.
In contrast, \textit{medium-replay} datasets show poor performance for weak reweighting as occasional sampling of behaviors from the initial experiences of data-collection can lead to catastrophic failures.
At higher temperatures, probability mass shifts away from low-return behaviors but does not concentrate tightly enough to reach peak performance consistently.
Finally, \textit{medium} datasets show only modest gains across temperatures.
Our analysis in \appref{subapp:formalization-skewing-by-reweighting} indicates that, with a single behavioral mode and a narrow return distribution, reweighting alone cannot shift probability mass sufficiently within the mode to reliably enhance sampling of the highest-return behaviors.

\subsection{Guiding The Diffusion Process Via Different Temperatures}\label{subapp:analysis-static-guide-scale}
As empirically shown above, reweighting loss functions alone does not yield a reliable method to sample high-performing behaviors.
In \secref{sec:approach} we propose to blend unbiased and reweighted predictions through a guide scale \(s\) to push sampled behaviors towards high-performing long tails of the data distribution.
In \appref{subapp:formalization-guidance-with-reweights} we analyze how this exploits value gradients of the trajectory manifold, present in the reweighted denoising targets.
\begin{figure}[t]
    \centering
    \includegraphics[width=\linewidth]{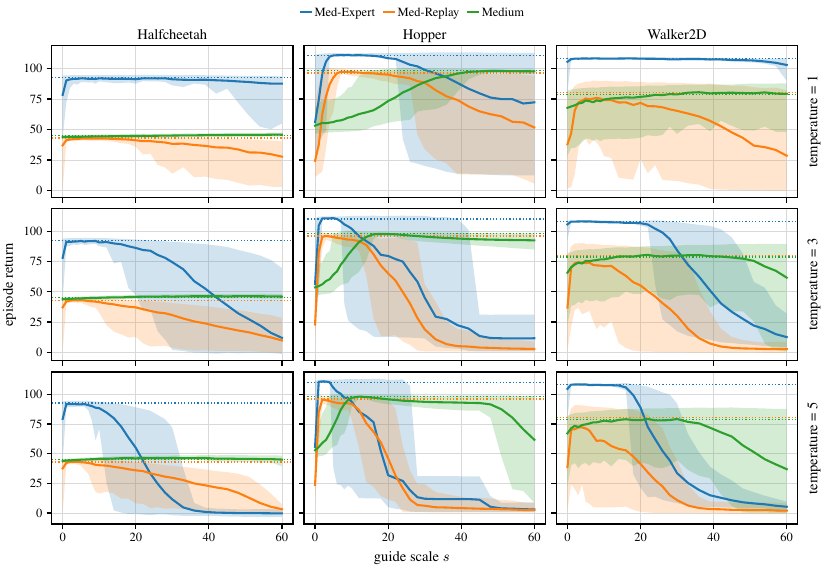}
    \caption{Episode returns in D4RL locomotion tasks as functions of guide scale \(s\) and reweighting temperature \(\beta\) averaged over three trainings × 300 evaluations; shaded areas show 90\% return quantiles; dotted lines, final performance of the full algorithm for the respective dataset; higher is better. Guide scale \(s\) blends unconditional and conditional denoising targets. Optimal guide scale depends on dataset and temperature: \textit{medium-expert} and \textit{medium-replay} datasets require moderate guidance, with performance dropping when encountering overguidance; \textit{medium} datasets require high scales to exploit value gradients. Static guidance scaling cannot optimize performance across all tasks, necessitating dataset-specific tuning or adaptive guidance.}
    \label{fig:sweep-static-guide-scale}
\end{figure}
\Figref{fig:sweep-static-guide-scale} shows episode returns, averaged over three trainings × 300 evaluations, for the D4RL locomotion environments and for different guide scales \(s\) and reweighting temperatures \(\beta\); for each \(\beta\), models are trained with \(\beta_\text{max}=\beta\) and conditioned on \(\beta\) at inference.
For every dataset and temperature \(\beta\) there exists a range of the guide scales \(s\) that yields maximal episode returns.
For lower temperatures, this range is generally higher, consistent with our analysis in \appref{subapp:formalization-guidance-with-reweights} that the guide scale acts as an amplifier of the temperature during \textit{intra-mode guidance}.
Unfortunately, the ranges of suitable guidance do not jointly overlap across all datasets for any given temperature.
In particular, the medium-expert and medium-replay datasets seem to profit from moderate guide scales as performance drops steeply for high values, supporting our analysis of excessive guidance leading to \textit{overguidance} as samples are pushed away from the noised marginals (see also \figref{fig:mode-separation-overview}e).
Medium datasets on the other hand seem to profit from high guide scales to fully exploit value gradient information present in the reweighted score.
Static guide scales thus cannot yield optimal performance across datasets, which may explain the reliance on per-task optimization of classifier-free guidance based diffusion planners.

\subsection{Adaptive Guidance Across Temperatures}\label{subapp:analysis-adaptive-guidance-temperatures}
\begin{figure}[t]
    \centering
    \includegraphics[width=\textwidth]{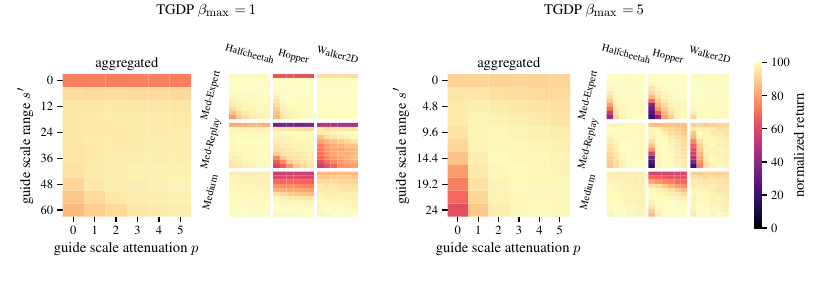}
    \caption{Hyperparameter grids of TGDP (guide scale range $s'$, guide scale attenuation $p$) for $\beta_{\max} = 1$ (left) and $\beta_{\max} = 5$ (right) on individual D4RL locomotion tasks and aggregated across tasks. Colors show mean episode return normalized to the per-task maximum, averaged over three trainings $\times$ 300 evaluations; higher is better. $\beta_{\max} = 5$ qualitatively reproduces the broad plateau of $\beta_{\max} = 3$ (\figref{fig:hp-grid-cfg-vs-tgdp-locomotion}); $\beta_{\max} = 1$ shows a similar plateau with slightly lower performance, presumably due to weaker protection against overguidance.}
    \label{fig:hp-grid-tgdp-beta-max}
\end{figure}

As shown above, static guide scales cannot jointly optimize performance across datasets for any temperature, whereas the adaptive guide scale yields a broad plateau of high-performing settings at $\beta_{\max} = 3$ (\figref{fig:hp-grid-cfg-vs-tgdp-locomotion}).
\Figref{fig:hp-grid-tgdp-beta-max} shows the corresponding hyperparameter grids for $\beta_{\max} = 1$ and $\beta_{\max} = 5$, with ranges of $s'$ adjusted to the temperature, as the guide scale approximately acts as a multiplier on the temperature (\appref{subapp:formalization-guidance-with-reweights}).
Colors show mean episode returns over three trainings $\times$ 300 evaluations, normalized to the per-task maximum; higher is better.
For $\beta_{\max} = 5$, the grid resembles that of $\beta_{\max} = 3$, with a broad plateau reaching 99.2\% of the per-task maxima.
For $\beta_{\max} = 1$, the grid shows a similar appearance but slightly lower performance (97.6\%), presumably as attenuation protects less against overguidance at large $s'$.

\subsection{Temperature Guidance As Gradient Ascent On The Value Surface}\label{subapp:analysis-value-gradient-ascent}
\begin{figure}
    \centering
    \includegraphics[width=\linewidth]{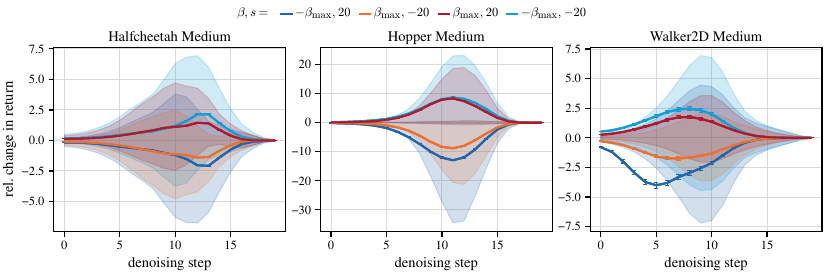}
    \caption{Change in predicted episode return from a single denoising step towards the extrapolated target relative to the unbiased target (zero temperature) across denoising steps in the D4RL \textit{medium} locomotion datasets, for combinations of high/low temperature \(\beta\) and positive/negative guide scale \(s\) without adaptive attenuation; estimated from 100{,}000 denoising processes; error bars show 95\% confidence intervals of the mean, shaded areas the 75\% quantiles. Extrapolating towards high-temperature targets aligns denoising updates with the value gradient of the data manifold, while low-temperature conditioning opposes it; inverting the sign of \(s\) approximately inverts return changes. This supports the hypothesis that displacement vectors between denoising targets under different temperatures act as noisy proxies for smoothed value gradients within a mode.}
    \label{fig:return-change-per-denoising-step}
\end{figure}

In \secref{sec:approach} we hypothesize that conditioning on high temperature incrementally aligns the denoising target with the within-component gradient of the value surface, while low-temperature conditioning induces movement counter to this gradient. 
We further hypothesize that for the case of unconditional and conditional targets residing on the same connected data component, extrapolating beyond the conditioned target can exploit these latent value gradients to further bias sampling towards high-return subspaces.
This behavior is illustrated in \figref{fig:return-change-per-denoising-step}, which plots changes in predicted return from a single denoising step towards the extrapolated target vs the unbiased target (zero temperature) across denoising steps, in the medium datasets of the locomotion benchmark (one behavioral mode).
We here compare this for different combinations of high and low conditioning temperature \(\beta\) and positive and negative guide scale \(s\) without adaptive attenuation, using models trained with the default \(\beta_\text{max}=3\). 
The plot shows mean values, 95\% confidence intervals of the mean estimation as error bars, and 75\% quantiles as shaded areas, from 100{,}000 initial states \(\mathbf{s}_0\) sampled from the dataset and corresponding denoising processes.

Despite substantial per-sample noise, extrapolating towards the high-temperature targets aligns denoising updates with the value gradient of the data manifold, whereas low-temperature conditioning opposes it.
Inverting the direction of extrapolation (i.e., switching the sign of \(s\)) also approximately inverts return changes, such that inverting temperature or inverting guide scale yield similar results. 
This supports our hypothesis that displacement vectors between denoising targets (i.e., score mismatches, see \appref{subapp:formalization-guidance-with-reweights}) under different temperature conditions serve as noisy proxies for smoothed value gradients within a probabilistic mode during intra-mode guidance. 
Smooth value surfaces inside a mode (see \figref{fig:value-surfaces-hopper-medium-expert}) suggest that local trajectory perturbations correlate predictably with return changes, enabling stable gradient-based ascent on the value surface during intra-mode guidance. 
However, when score mismatches connect distinct modes, they cease to trace valid manifold directions. These observations directly motivate the adaptive guidance strategy detailed in \secref{sec:approach}, which emphasizes strong intra-mode guidance while mitigating cross-mode interference by dynamically adjusting guide scales.
Notably, return changes concentrate in intermediate denoising steps, with diminishing effects at both ends. 
This is consistent with early steps being dominated by component scores rather than within-component value variation, and late steps refining samples within an already constrained subspace, leaving little room for further gradient ascent. 
Intermediate steps thus form the regime where intra-mode value-gradient ascent is both well-defined and effective.

\subsection{Illustration Of TGDP On Single Start States}\label{subapp:analysis-mode-separation}
\begin{figure}[t]
    \centering
    \includegraphics[width=\linewidth]{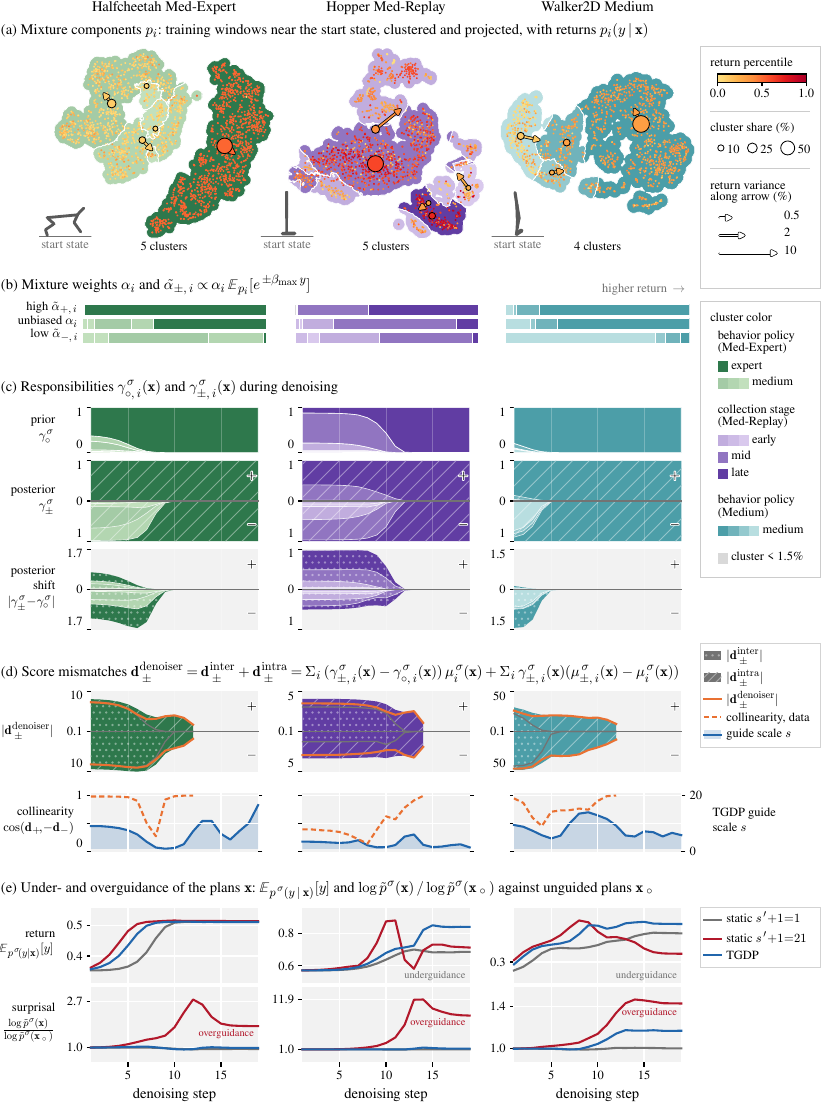}
    \caption{Visualization of the formalization in \appref{app:formalization} for one start state per dataset.}
    \label{fig:mode-separation-overview}
\end{figure}%
\Appref{app:formalization} formalizes TGDP in terms of mixture components, their responsibilities, and the resulting score mismatches; \figref{fig:mode-separation-overview} illustrates these quantities on real data near one start state per dataset.
For each dataset we select a state at which the data offer several behaviors, reached by the unguided planner a few planning steps after the environment reset, and take the nearby training windows as the local data distribution.
We cluster them by density modes, splitting a cluster wherever its mode separates as we lower the noise through the sampler's schedule, and use the clusters as the mixture components \(p_i\) of \appref{subapp:formalization-skewing-by-reweighting} and the normalized return \(g'\) of the training reweighting (\appref{subapp:formalization-practical-considerations}) as the measure \(y\).
We sample 512 plans per guidance setting and evaluate the quantities of \twoapprefs{subapp:formalization-guidance-with-reweights}{subapp:formalization-adaptive-guidance} under the neighborhood mixture noised to the current \(\sigma\).

\textit{(a) Mixture components:}
We show a t-SNE projection of the windows, colored by return percentile, with component regions filled by predominant behavior (policy on \textit{medium-expert}, collection stage on \textit{medium-replay}) and components below 1.5\% pooled in gray; it preserves the grouping of windows, not the distances between groups.
Circles mark each component's mean return and weight, arrows its return gradient, with length showing the share of return variance along it.
On the mixed-quality datasets, components separate along behaviors with clearly different returns, while the single policy of \textit{medium} still splits into several components with smaller return differences, as assumed in \appref{subapp:formalization-practical-considerations}.
The return gradients explain only a small share of the return variance, so intra-component value gradients are weak compared to the differences between components.

\textit{(b) Mixture weights:}
The bars show \(\alpha_i\) and \(\tilde{\alpha}_{\pm,i} \propto \alpha_i \cdot \mathbb{E}_{p_i}[\exp(\pm\beta_\text{max}\cdot y)]\) from \eqref{eq:skewed-mixture-distribution} with \(\beta_\text{max}=3\), components ordered by return.
The high-temperature weights \(\tilde{\alpha}_+\) place nearly all mass on the expert component of \textit{medium-expert}, lift the best but rare component of \textit{medium-replay} without removing the dominant one, and move the weights of \textit{medium} only slightly, where \(\tilde{\alpha}_-\) instead concentrates on a small low-return component.
Reweighting thus selects between components where their returns differ, consistent with \twoapprefs{subapp:formalization-skewing-by-reweighting}{subapp:analysis-temperature-reweighting}.

\textit{(c) Responsibilities:}
In denoiser form (\appref{subapp:formalization-practical-considerations}), the conjugate score mismatches of \appref{subapp:formalization-adaptive-guidance} decompose as in \eqref{eq:score-mismatch-decomposition} into \(\mathbf{d}^\text{denoiser}_\pm = \sum_i (\gamma^\sigma_{\pm,i} - \gamma^\sigma_{\circ,i})\cdot \mu^\sigma_i + \sum_i \gamma^\sigma_{\pm,i}\cdot(\mu^\sigma_{\pm,i} - \mu^\sigma_i) =: \mathbf{d}^\text{inter}_\pm + \mathbf{d}^\text{intra}_\pm\), with \(\mu^\sigma_i(\mathbf{x})\) and \(\mu^\sigma_{\pm,i}(\mathbf{x})\) the component-wise denoised means of the clean window given \(\mathbf{x}\) before and after reweighting (we write \(\mathbf{d}_\pm\) for short).
We plot, averaged over plans, the prior responsibilities \(\gamma^\sigma_{\circ,i}(\mathbf{x}) := \alpha_i\cdot p^\sigma_i(\mathbf{x})/p^\sigma(\mathbf{x})\) from \eqref{eq:smoothed-mixture-score}, the posterior responsibilities \(\gamma^\sigma_{\pm,i}(\mathbf{x})\) from \eqref{eq:posterior-responsibilities} (high temperature upwards, low temperature downwards), and the posterior shift \(|\gamma^\sigma_{\pm,i} - \gamma^\sigma_{\circ,i}|\).
At high noise, \(\gamma^\sigma_{\pm,i}\approx\tilde{\alpha}_{\pm,i}\), so the two posteriors concentrate on different components (on \textit{medium}, only the low-temperature one moves away from the prior), and \(\mathbf{d}_+\) and \(\mathbf{d}_-\) combine the terms of different components, which corresponds to \textit{inter-mode guidance}.
As \(\sigma\) falls, prior and both posteriors collapse onto one component, the shift vanishes, and both mismatches reduce to that component's intra-component terms, which corresponds to \textit{intra-mode guidance} (\appref{subapp:formalization-guidance-with-reweights}).
A single denoising process thus passes from strong to weak posterior shift.

\textit{(d) Score mismatches and guide scale:}
The upper row shows the length of \(\mathbf{d}_\pm\), averaged over plans and in each environment's data units, and the shares of \(\mathbf{d}^\text{inter}_\pm\) and \(\mathbf{d}^\text{intra}_\pm\).
The lower row shows the collinearity \(\cos(\mathbf{d}_+,-\mathbf{d}_-)\) of these data mismatches and TGDP's guide scale \(s\) from the model's targets via \eqref{eq:adaptive-guide-scale} with \(s'=20\), both as medians over plans.
The data curves end once each plan's posterior falls on a single training window.
As expected from (c), \(\mathbf{d}^\text{inter}_\pm\) dominates at high noise (except \(\mathbf{d}_-\) on \textit{medium-replay}) and \(\mathbf{d}^\text{intra}_\pm\) after the collapse.
The collinearity dips where components separate and approaches one once a single component remains, staying low longest on \textit{medium-replay}.
TGDP's guide scale broadly follows it and attenuates guidance where the noised components begin to separate, the intermediate smoothing regime in which \appref{subapp:formalization-adaptive-guidance} locates the risk of overguidance.
On \textit{medium-expert}, the collinearity stays high at the highest noise levels despite the posterior shift, consistent with the second breakdown case of \appref{subapp:formalization-adaptive-guidance}, in which the reweighting moves mass essentially between two groups of components.

\textit{(e) Under- and overguidance:}
We compare plans under static guide scales \(s' \in \{0, 20\}\) and under TGDP with unguided plans.
The upper row shows the posterior mean return percentile, averaged over plans.
The lower row shows the median surprisal \(-\log\tilde{p}^\sigma(\mathbf{x})\) under the reweighted noised neighborhood, measured relative to the peak of the noise kernel and hence non-negative, divided by that of unguided plans; values above one indicate plans less likely under the reweighted data than unguided ones.
Without extrapolation (\(s'=0\)), plans reach only part of TGDP's return on \textit{medium-replay} and \textit{medium} (\textit{underguidance}, \appref{subapp:formalization-adaptive-guidance}).
The large static scale moves plans furthest from the data on all three datasets, most strongly on \textit{medium-expert} and \textit{medium-replay}, with a surprisal that rises from intermediate noise levels on and does not fully recover by the end of denoising, the drift off the noised marginal described in \appref{subapp:formalization-adaptive-guidance}.
This \textit{overguidance} is consistent with the drops in \figref{fig:sweep-static-guide-scale}.
TGDP gains return while staying closer to the data, with surprisal ratios at the end of denoising clearly lower than for the large static scale.

These are single start states, with estimated density modes and data-space proxies for return and surprisal, so the figure illustrates the mechanism anecdotally and establishes neither its prevalence nor its effect on achieved return, which \secref{sec:results} and \appref{app:additional-experiments} quantify.

\subsection{Reweighting With Sample Returns}\label{subapp:analysis-sample-return-reweighting}
In \appref{subapp:formalization-practical-considerations}, we propose reweighting the loss by the discounted future return of data samples rather than by a learned value function.
\Tabref{tab:ablation-value-vs-return-reweighting} compares mean and standard deviation of episode returns from five trainings × 300 evaluations for the D4RL locomotion benchmark for reweighting with a learned value function versus reweighting directly with the discounted return (using the default set of hyperparameters derived in \secref{sec:results}).
Performance is comparable across all tasks, supporting the practicality of bypassing explicit value estimation.
\begin{table}[t]
\caption{Comparison of loss reweighting schemes on D4RL locomotion: mean ± standard deviation of episode returns over five trainings × 300 evaluations for discounted-return reweighting (TGDP default) and value-based reweighting, using default hyperparameters from \secref{sec:results}. Results show comparable performance across tasks, supporting the practicality of bypassing explicit value estimation.}
\centering
\resizebox{\linewidth}{!}{%
\setlength{\tabcolsep}{6pt}
\begin{tabular}{lcccccccccc}
\toprule
& \multicolumn{3}{c}{Halfcheetah} & \multicolumn{3}{c}{Hopper} & \multicolumn{3}{c}{Walker2D} \\
\cmidrule(lr){2-4} \cmidrule(lr){5-7} \cmidrule(lr){8-10}
Reweighting & Med-Expert & Med-Replay & Medium & Med-Expert & Med-Replay & Medium & Med-Expert & Med-Replay & Medium & \textbf{Average} \\
\midrule
sample return   & 92.8 ± 5.0 & 43.0 ± 2.5 & 45.2 ± 0.9 & 110.6 ± 3.4 & 96.1 ± 1.9 & 98.0 ± 2.0 & 108.5 ± 0.8 & 79.0 ± 15.0 & 78.3 ± 12.2 & 83.5 ± 4.8 \\
value           & 93.1 ± 4.6 & 42.9 ± 2.5 & 45.3 ± 1.1 & 109.4 ± 8.6 & 95.0 ± 5.8 & 97.6 ± 0.8 & 108.7 ± 0.7 & 76.6 ± 19.3 & 78.1 ± 12.4 & 83.0 ± 6.2 \\
\bottomrule
\end{tabular}%
}
\label{tab:ablation-value-vs-return-reweighting}
\end{table}

\section{Additional Experiments And Ablations}\label{app:additional-experiments}
This appendix extends the quantitative evaluation in \secref{sec:results}, providing additional evaluations for Temperature-Guided Diffusion Planning (TGDP) across different benchmarks.
We ablate the individual components of the final TGDP algorithm to showcase their individual contributions and motivate the full algorithm in \appref{subapp:experiments-component-ablation}.
We show runtime comparisons of advanced diffusion planning algorithms, outlining trade-offs between decision frequencies and task performance in \appref{subapp:experiments-runtime-tradeoffs}.
We provide additional evaluations on complex manipulation benchmarks and identify potential pitfalls of the TGDP framework in \appref{subapp:experiments-manipulation-tasks}.
We quantify the hyperparameter optimization burden of the guidance methods on D4RL locomotion in \appref{subapp:experiments-hpo-burden}.
Finally, in \appref{subapp:experiments-hyperparameter-retuning} we retune TGDP hyperparameters for environments in which TGDP with default settings underperformed.

\subsection{Ablation Of TGDP Components}\label{subapp:experiments-component-ablation}
In \tabref{tab:ablation-tgdp-components}, we present an ablation study across four benchmark domains: locomotion, maze2d, antmaze, and kitchen, evaluating the contributions of individual components within our TGDP framework.
We report episode return mean ± standard deviation of five trainings × 300 evaluations per dataset; higher is better.
The four experimental conditions are: (a) unbiased sampling without reweighting, guidance, or adaptive guide scale; (b) reweighting with \(\beta_\text{max}=3\) without guidance or adaptive scaling; (c) reweighting with  \(\beta_\text{max}=3\) combined with guidance at a fixed guide scale \(s'=20\), but no adaptive scaling; and (d) the full TGDP algorithm with reweighting, guidance, and adaptive guide scale enabled and full default parameters.
(a) Our results indicate that baseline unbiased sampling consistently yields suboptimal performance across all domains, confirming the necessity of reweighting. 
This is unsurprising as datasets contain mixed-quality behavior data.
(b) While reweighting alone improves performance in several tasks, it fails to reliably achieve maximal results across datasets.
This confirms our analysis in \appref{subapp:formalization-skewing-by-reweighting} and evaluations in \appref{subapp:analysis-temperature-reweighting} that in practice the effect of reweighting on the sampling distribution is limited.
(c) Guided sampling with a fixed scale is unable to reliably maximize performance across tasks and even adversely affects performance in many settings as overguidance can lead to manifold deviation. 
(d) The full TGDP algorithm, which adaptively adjusts the guide scale during inference, improves performance on average and most consistently across domains, underscoring the critical role of adaptive scaling in balancing under- and overguidance across datasets.
These findings clarify the individual contributions and synergistic effects of TGDP components, validate the design choices underpinning the TGDP framework, and highlight the importance of adaptive guidance for robust performance across diverse planning tasks while reducing the burden of per-task hyperparameter tuning.
\begin{table}[t]
\centering
\caption{Ablation of TGDP components. (tmp-cnd): Temperature conditioning; (guide): Guided sampling via combining conditioned targets; (adpt-sc): Adaptive guide scale based on collinearity of targets. We show episode return mean ± standard deviation of five trainings × 300 evaluations; higher is better; \textbf{best results} are in bold. 
(a) Unbiased sampling yields suboptimal performance, (b) reweighting alone provides inconsistent gains, (c) fixed-scale guidance can degrade results due to overguidance, and (d) the full adaptive TGDP consistently improves performance on average for default hyperparameter values, validating its design choices.}
\resizebox{\linewidth}{!}{%
\setlength{\tabcolsep}{6pt}
\begin{tabular}{llcccc}
\toprule
 & & (a) & (b) & (c) & (d) \\
\cmidrule(lr){2-6}
incl. components & & --- & (tmp-cnd) & (tmp-cnd), (guide) & (tmp-cnd), (guide), (adpt-sc) \\
excl. components & & (tmp-cnd), (guide), (adpt-sc) & (guide), (adpt-sc) & (adpt-sc) & --- \\
\midrule
\midrule
\textbf{Environment} & \textbf{Dataset} & & & \\
\midrule
\multirow{3}{*}{Halfcheetah} 
    & Med-Expert & 80.7 ± 20.7 & \textbf{92.8 ± 5.2} & 82.9 ± 20.1 & \textbf{92.8 ± 5.0} \\
    & Med-Replay & 38.5 ± 7.7  & 41.9 ± 4.1 & 39.8 ± 6.4 & \textbf{43.0 ± 2.5} \\
    & Medium & 44.2 ± 1.4  & 44.3 ± 1.1 & \textbf{46.1 ± 0.9} & 45.2 ± 0.9 \\
\cmidrule(lr){2-6}
\multirow{3}{*}{Hopper} 
    & Med-Expert & 52.8 ± 18.1 & 105.8 ± 16.9 & 87.0 ± 42.0 & \textbf{110.6 ± 3.4}  \\
    & Med-Replay & 23.6 ± 13.2 & 80.3 ± 18.2 & 58.1 ± 39.0 & \textbf{96.1 ± 1.9} \\
    & Medium & 54.1 ± 9.4 & 56.0 ± 9.0 & 96.4 ± 1.4 & \textbf{98.0 ± 2.0} \\
\cmidrule(lr){2-6}
\multirow{3}{*}{Walker2D} 
    & Med-Expert & 101.3 ± 16.4 & 108.2 ± 2.4 & 106.9 ± 11.5 & \textbf{108.5 ± 0.8} \\
    & Med-Replay & 31.0 ± 32.8 & 65.4 ± 23.5 & 48.6 ± 29.1 & \textbf{79.0 ± 15.0} \\
    & Medium & 66.5 ± 17.7 & 68.6 ± 16.7 & 75.7 ± 15.0 & \textbf{78.3 ± 12.2} \\
\cmidrule(lr){2-6}
& \textbf{Average} & 54.7 ± 15.3 & 73.7 ± 10.8 & 71.3 ± 18.4 & \textbf{83.5 ± 4.8} \\
\midrule
\multirow{3}{*}{Maze2D} 
    & Umaze & 93.6 ± 61.0 & 128.8 ± 45.4 & \textbf{141.2 ± 38.7} & 135.5 ± 42.3 \\
    & Medium & 108.9 ± 59.9 & 147.1 ± 33.5 & 142.0 ± 48.5 & \textbf{150.0 ± 35.5} \\
    & Large & 132.1 ± 92.2 & \textbf{192.9 ± 50.3} & 180.6 ± 73.1 & 192.1 ± 56.1 \\
\cmidrule(lr){2-6}
& \textbf{Average} & 111.6 ± 71.0 & 156.3 ± 43.1 & 154.6 ± 53.4 & \textbf{159.2 ± 44.6} \\
\midrule
\multirow{4}{*}{AntMaze}
    & Medium-Play & 0.1 ± 2.6 & 0.7 ± 8.5 & \textbf{29.5 ± 45.6} & 24.2 ± 42.8 \\
    & Medium-Diverse & 0.2 ± 4.5 & 0.5 ± 7.3 & \textbf{24.3 ± 42.9} & 24.1 ± 42.8 \\
    & Large-Play & 0.0 ± 0.0 & 0.0 ± 0.0 & 0.0 ± 0.0 & 0.0 ± 0.0 \\
    & Large-Diverse & 0.0 ± 0.0 & 0.0 ± 0.0 & 0.0 ± 0.0 & 0.0 ± 0.0 \\
\cmidrule(lr){2-6}
& \textbf{Average} & 0.1 ± 1.8 & 0.3 ± 4.0 & \textbf{13.4 ± 22.1} & 12.1 ± 21.4 \\
\midrule
\multirow{2}{*}{Kitchen} 
    & Mixed & 37.9 ± 16.4 & 49.8 ± 20.7 & 10.9 ± 19.3 & \textbf{67.7 ± 11.4} \\
    & Partial & 38.6 ± 23.5 & 55.5 ± 28.3 & 3.6 ± 9.7 & \textbf{71.9 ± 33.9} \\
\cmidrule(lr){2-6}
& \textbf{Average} & 38.3 ± 19.9 & 52.7 ± 24.5 & 7.3 ± 14.5 & \textbf{69.8 ± 22.7} \\
\bottomrule
\end{tabular}%
}
\label{tab:ablation-tgdp-components}
\end{table}

\subsection{Performance And Runtime Trade-Offs Of Diffusion Planners}\label{subapp:experiments-runtime-tradeoffs}
Practical deployment of diffusion planners faces the challenge of computational overhead due to the iterative sampling procedure.
Many approaches accelerate sampling through optimized noise schedules and deterministic samplers (e.g., DDIM~\citep{song_denoising_2021}), progressive distillation~\citep{salimans_progressive_2022}, or flow matching~\citep{lipman_flow_2023, liu_flow_2023}.
Specifically in diffusion planning, inference times are often minimized through warm-starting the diffusion process with partially re-noised plans from a previous decision step~\citep{dong_cleandiffuser_2024} or by distilling the computationally expensive planner into a lightweight policy~\citep{lu_habitizing_2025}.
DiffuserLite~\citep{dong_diffuserlite_2024} significantly speeds up diffusion planning through a combination of a fast DiT architecture~\citep{peebles_scalable_2023}, a hierarchical decomposition of planning horizons with few planning steps and CFG applied only to the lowest layer, and advanced samplers with very few denoising steps.
In particular they compare three sampling methods: DDIM~\citep{song_denoising_2021} with three denoising steps per hierarchical level (Diffusion), rectified-flow~\citep{liu_flow_2023} with three denoising steps (RecFlow) and rectified-flow with subsequent reflow training and one denoising step (RecFlow+Reflow).
While neither Diffusion Veteran (DV)~\citep{lu_what_2025} nor our work primarily focuses on inference speed, both implement fast DiT architectures and hierarchical jump-step planning for longer effective horizons (DV and TGDP-V).
We here compare trade-offs of performance and computational overhead by reducing the number of denoising steps of the respective sampler (DV uses DDIM, TGDP uses EDM~\citep{karras_elucidating_2022}) from the default 20 down to 8 or 4.
\begin{table}[t]
\centering
\caption{Performance and runtime trade-offs of advanced diffusion planners. Values show episode return mean ± standard error of five trainings × 300 evaluations (higher is better). Runtime is compared in terms of neural evaluations (lower is better) and decision frequency when controlling a single environment or 100 in parallel (higher is better). Marked results* are from respective papers. Values in (brackets) show decision frequency of DV and TGDP-V in the antmaze environment. Frequency values are obtained on AMD Ryzen 9 7950X CPU @ 4.5 GHz and NVIDIA GeForce RTX 4090. Diffusion planners show similar performance at their slowest settings, with faster variants trading off accuracy for speed. DiffuserLite achieves superior computational efficiency but requires per-task tuning. While DV requires many neural evaluations, due to batched inference, DV and TGDP-V exhibit comparable decision rates for single environments. However, DV’s speed drops with large parallel batches due to hardware limits. TGDP-V suffers steep declines at low step counts, likely due to its adaptive guide scale requiring smaller step sizes to avoid misadjusted guidance.}
\resizebox{\columnwidth}{!}{
\begin{tabular}{llccccccccc}
\toprule
& & \multicolumn{3}{c}{\textbf{DiffuserLite}} & \multicolumn{3}{c}{\textbf{Diffusion Veteran}} & \multicolumn{3}{c}{\textbf{TGDP-Veteran (Ours)}} \\
\cmidrule(lr){3-5} \cmidrule(lr){6-8} \cmidrule{9-11}
\textbf{Environment} & \textbf{Dataset}  & Diffusion* & RecFlow* & RecFlow+Reflow* & Steps=20* & Steps=8 & Steps=4 & Steps=20 & Steps=8 & Steps=4 \\
\midrule
\multirow{3}{*}{Halfcheetah} 
    & Med-Expert & 88.5 ± 0.4 & 90.8 ± 0.9 & 84.0 ± 2.9 & 92.7 ± 0.3 & 93.1 ± 0.1 & 93.3 ± 0.1 & 92.9 ± 0.1 & 92.8 ± 0.1 & 92.3 ± 0.1 \\
    & Med-Replay & 41.6 ± 0.4 & 42.9 ± 0.4 & 39.6 ± 0.4 & 45.8 ± 0.1 & 45.3 ± 0.0 & 44.3 ± 0.0 & 43.0 ± 0.1 & 42.7 ± 0.0 & 41.5 ± 0.1 \\
    & Medium     & 48.9 ± 1.1 & 48.6 ± 0.7 & 45.3 ± 0.5 & 50.4 ± 0.0 & 48.3 ± 0.1 & 46.9 ± 0.0 & 45.2 ± 0.0 & 45.0 ± 0.0 & 44.7 ± 0.0  \\
\cmidrule(lr){2-11}
\multirow{3}{*}{Hopper} 
    & Med-Expert      & 111.6 ± 0.2 & 110.3 ± 0.3 & 110.1 ± 0.5 & 110.0 ± 0.5 & 109.9 ± 0.1 & 110.2 ± 0.1 & 110.3 ± 0.1 & 109.7 ± 0.2 & 86.7 ± 1.0  \\
    & Med-Replay      &  96.6 ± 0.3 &  97.8 ± 1.3 &  93.2 ± 0.7 & 91.9 ± 0.0 & 91.6 ± 0.0 & 91.6 ± 0.0 & 93.4 ± 0.2 & 92.2 ± 0.3 & 71.3 ± 0.7 \\
    & Medium          & 100.9 ± 1.1 &  99.5 ± 0.7 &  96.8 ± 0.3 & 83.6 ± 1.2 & 71.2 ± 0.3 & 67.3 ± 0.3 & 97.4 ± 0.0 & 97.9 ± 0.0 & 97.1 ± 0.0  \\
\cmidrule(lr){2-11}
\multirow{3}{*}{Walker2D} 
    & Med-Expert    & 107.1 ± 0.6 & 106.4 ± 0.3 & 106.1 ± 0.7 & 109.2 ± 0.0 & 109.5 ± 0.0 & 109.4 ± 0.0  & 108.7 ± 0.0 & 108.5 ± 0.1 & 97.8 ± 0.6 \\
    & Med-Replay    &  90.2 ± 0.5 &  84.6 ± 1.7 &  78.2 ± 1.7 & 85.0 ± 0.5  & 85.7 ± 0.1 & 84.4 ± 0.2 & 81.7 ± 0.3 & 77.0 ± 0.5 & 55.9 ± 0.7 \\
    & Medium        &  88.8 ± 0.6 &  85.1 ± 0.5 &  83.7 ± 1.0 &  82.8 ± 0.1 & 81.5 ± 0.1 & 81.7 ± 0.1 & 79.1 ± 0.3 & 79.4 ± 0.3 & 77.8 ± 0.3 \\
\cmidrule(lr){2-11}
    & \textbf{Average} & 86.0 & 85.1 & 81.9 & 83.5 & 81.8 & 81.0 & 83.5 & 82.8 & 73.9 \\
\midrule
\multirow{3}{*}{Maze2D} 
    & Umaze     & -- & -- & -- & 136.6 ± 1.3  & 137.3 ± 1.0  & 132.8 ± 1.1 & 137.7 ± 1.1 & 138.1 ± 1.1 & 134.6 ± 1.3  \\
    & Medium    & -- & -- & -- & 150.7 ± 1.0  & 153.0 ± 0.8 & 146.4 ± 0.9 & 153.7 ± 0.8 & 150.5 ± 0.8 & 115.2 ± 1.8 \\
    & Large     & -- & -- & -- & 203.6 ± 1.4 & 201.0 ± 1.2 & 198.4 ± 1.2 & 202.3 ± 1.1 & 204.1 ± 1.1 & 157.9 ± 2.3 \\
\cmidrule(lr){2-11}
    & \textbf{Average} & -- & -- & -- & 163.6  & 163.8 & 159.2 & 164.6 & 164.2 & 135.9 \\
\midrule
\multirow{3}{*}{AntMaze} 
    & Medium-Play    & 78.0 ± 2.2 & 88.0 ± 2.2 & 88.8 ± 3.2 & 89.0 ± 1.6  & 71.9 ± 1.2  & 62.9 ± 1.2 & 80.7 ± 1.0 & 82.5 ± 1.0 & 62.9 ± 1.2  \\
    & Medium-Diverse & 92.4 ± 3.2 & 89.2 ± 2.0 & 87.6 ± 2.0 & 87.4 ± 1.6  & 78.1 ± 1.1 & 67.3 ± 1.2 & 70.9 ± 1.2 & 73.9 ± 1.1 & 66.3 ± 1.2 \\
    & Large-Play     & 72.0 ± 6.2 & 72.4 ± 2.3 & 69.4 ± 6.5 & 76.4 ± 2.0 & 72.1 ± 1.2 & 66.0 ± 1.2 & 70.7 ± 1.2 & 77.9 ± 1.1 & 32.3 ± 1.2 \\
    & Large-Diverse  & 68.0 ± 2.8 & 80.4 ± 5.1 & 75.2 ± 3.5 & 80.0 ± 1.8 & 71.0 ± 1.2 & 71.2 ± 1.2 & 75.8 ± 1.1 & 76.3 ± 1.1 & 48.6 ± 1.3 \\
\cmidrule(lr){2-11}
    & \textbf{Average} & 77.6 & 82.5 & 80.3 & 83.2 & 73.3 & 66.9 & 74.5 & 77.6 & 52.5 \\
\midrule
\multirow{2}{*}{Kitchen} 
    & Mixed     & 73.6 ± 0.7 & 71.9 ± 1.4 & 64.8 ± 1.8 & 73.6 ± 0.1 & 69.6 ± 0.3 & 67.9 ± 0.4 & 69.9 ± 0.3 & 60.4 ± 0.6 & 41.9 ± 0.8 \\
    & Partial   & 74.4 ± 0.6 & 69.9 ± 0.7 & 71.4 ± 1.2 & 94.0 ± 0.3 & 73.0 ± 0.2 & 74.0 ± 0.2 & 93.6 ± 0.5 & 63.1 ± 0.9 & 4.4 ± 0.3 \\
\cmidrule(lr){2-11}
    & \textbf{Average} & 74.0 & 70.9 & 68.1 & 83.8 & 71.3 & 70.9 & 81.7 & 61.7 & 23.1 \\
\midrule
\midrule
\multicolumn{2}{l}{Neural evaluations per planning step} & 12 & 12 & 4 & 1050 & 450 & 250 & 60 & 24 & 12 \\
\cmidrule(lr){1-11}
\multirow{2}{*}{Decision Freq. [Hz] }
& single env & 168 & 170 & 414 & 45.0 (22.3) & 84.1 (46.6) & 117.2 (73.9) & 38.1 (18.8) & 78.0 (40.8) & 120.5 (67.6) \\
& parallel envs & 151 & 156 & 360 & 1.8 (0.4) & 3.9 (1.0) & 6.5 (1.7) & 26.2 (6.5) & 56.9 (10.9) & 92.1 (13.8) \\
\bottomrule
\end{tabular}
}
\label{tab:runtime}
\end{table}

\Tabref{tab:runtime} compares computational overhead in terms of neural evaluations (lower is better) and decision frequency (higher is better) as well as performance (higher is better) for DiffuserLite, DV, and our TGDP guidance algorithm paired with the Diffusion Veteran architecture (TGDP-Veteran/TGDP-V).
We report decision frequency for the case of controlling a single environment and for 100 environments in parallel.
Values show episode return mean ± standard error of five trainings × 300 evaluations for three different versions per algorithm.
Frequency values in brackets denote DV's and TGDP-V's decision frequencies on the antmaze environment, where DV and TGDP-V use a deeper transformer (eight layers) than the other environments (two layers).
Decision frequency crucially depends on hardware and implementation, with shown values obtained on a machine with an AMD Ryzen 9 7950X CPU @ 4.5 GHz and an NVIDIA GeForce RTX 4090.
We here re-ran the DiffuserLite and DV experiments using the CleanDiffuser implementations~\citep{dong_cleandiffuser_2024} on our hardware for an unbiased speed comparison.
As planning horizon strongly affects performance, we here compare decision frequency for an effective horizon of 128 across methods, achieved through three levels with 5, 5, and 9 waypoints (temporal jumps 32, 8 and 1) in DiffuserLite; and through jump-step planning with stride 4 and horizon of 32 in DV and TGDP-V.
Even though DV denoises 150 parallel samples in the kitchen environment (leading to much slower inference), we here only report computational cost for the default value of 50.
All diffusion planners show approximately comparable average performance when using their respective best but slowest version.
Faster variants show gradually increasing sampling speed but decreasing performance across methods.
The deliberately accelerated architecture of DiffuserLite consistently outperforms both DV and TGDP-V in terms of computational overhead, but requires per-task hyperparameter optimization for optimal performance.
DV requires significantly more neural evaluations per planning step than either DiffuserLite or TGDP-V.
For a single environment, DV and TGDP-V exhibit comparable decision frequencies since both parallelize computation through batching neural evaluations. 
However, with 100 parallel environments, DV’s sampling speed drops sharply as batch sizes approach GPU limits. 
DV’s computational overhead of large parallel ensemble sampling can thus be mitigated with powerful hardware -- however, this may not be feasible in resource-constrained robotic systems.
While DV's performance decreases moderately when reducing the number of denoising steps down to 4, TGDP-V shows a steep decline when reducing from 8 to 4 (we observed a similar decrease when reducing DV's sampling steps to 2, not shown). 
We hypothesize that this is a consequence of the adaptive guide scale, which needs smaller step sizes to successfully adapt during inter-mode steering, thus risking poorly adjusted guidance for very few denoising steps.

\subsection{Additional Experimental Results On Manipulation Tasks}\label{subapp:experiments-manipulation-tasks}
We evaluate several diffusion planners on advanced manipulation benchmarks: adroit hand~\citep{rajeswaran_learning_2018} in \tabref{tab:results-adroit-hand} and robomimic low-dimensional~\citep{mandlekar_what_2021} in \tabref{tab:results-robomimic-lowdim}. 
Dataset details are provided in \appref{app:environment-details}.
For adroit hand, we use results from~\citet{lu_what_2025}; for robomimic, we re-implement several methods in our framework.
DV and TGDP(-V) use default configurations; for Diffuser~\citep{janner_planning_2022} and Decision Diffuser (DD)~\citep{ajay_is_2023} we optimized sampling parameters using Optuna~\citep{akiba_optuna_2019} over 100 trials.

On adroit hand, all methods achieve strong performance on expert datasets but exhibit poor performance on cloned datasets. 
This pattern suggests that diffusion planners effectively capture system dynamics in high-DoF dexterous manipulation, while steering sampling toward high-performing behavioral subspaces presents a substantial challenge across all approaches.
On the cloned datasets, TGDP falls behind IDQL~\citep{hansen-estruch_idql_2023}, DD, and DV on average, largely due to Pen-Cloned.
TGDP-V only partially closes this gap, indicating that the simpler architecture already adequately models system dynamics.
\begin{table}[t]
\centering
\caption{Performance on adroit hand~\citep{rajeswaran_learning_2018}. TGDP and TGDP-V results show episode return mean ± standard error of five trainings × 300 evaluations; higher is better. Best per row in \textbf{bold}; within 5\% of the best \underline{underlined}. Marked results* are from~\citet{lu_what_2025}. All diffusion planners excel on expert but struggle on cloned datasets, highlighting challenges in steering toward high-performing behaviors. On the cloned datasets, TGDP falls behind on average, largely due to Pen-Cloned; TGDP-V recovers part of this gap.}
\resizebox{\columnwidth}{!}{
\begin{tabular}{llccccccc}
\toprule
\textbf{Environment} & \textbf{Dataset} & \textbf{IDQL*} & \textbf{DQL*} & \textbf{Diffuser*} & \textbf{DD*} & \textbf{DV*} & \textbf{TGDP (Ours)} & \textbf{TGDP-V (Ours)} \\
\midrule
\multirow{2}{*}{Pen}
    & Expert & \underline{137.8 ± 2.4} & \underline{133.5 ± 3.9} & 99.7 ± 4.8 & \textbf{139.8 ± 3.5} & 122.2 ± 1.8 & \underline{137.4 ± 0.9} & \underline{133.7 ± 1.0} \\
    & Cloned & \textbf{82.3 ± 5.0} & 23.3 ± 4.0 & 61.7 ± 5.0 & 72.0 ± 4.2 & \underline{80.2 ± 2.0} & 47.0 ± 1.6 & 66.5 ± 1.8 \\
\cmidrule(lr){2-9}
\multirow{2}{*}{Door}
    & Expert & \underline{105.0 ± 0.3} & \underline{104.8 ± 0.3} & \underline{103.0 ± 0.5} & \textbf{105.5 ± 0.3} & \underline{104.7 ± 0.5} & \underline{104.4 ± 0.1} & \underline{103.8 ± 0.0} \\
    & Cloned & 4.4 ± 0.6 & -0.3 ± 0.0 & 0.1 ± 0.1 & \textbf{15.4 ± 0.5} & 1.5 ± 0.0 & 2.1 ± 0.1 & 0.8 ± 0.0 \\
\cmidrule(lr){2-9}
\multirow{2}{*}{Hammer}
    & Expert & \underline{127.6 ± 0.1} & \textbf{128.3 ± 0.1} & 103.1 ± 3.8 & \underline{124.8 ± 2.1} & \underline{125.8 ± 1.1} & \underline{126.4 ± 0.2} & \underline{125.1 ± 0.2} \\
    & Cloned & 3.5 ± 0.5 & 0.2 ± 0.0 & 1.2 ± 0.1 & 1.6 ± 0.1 & \textbf{11.9 ± 0.7} & 1.8 ± 0.1 & 2.8 ± 0.2 \\
\cmidrule(lr){2-9}
\multirow{2}{*}{Relocate}
    & Expert & \underline{107.0 ± 0.8} & \underline{108.5 ± 0.6} & 102.2 ± 1.5 & \textbf{110.3 ± 1.1} & \underline{108.9 ± 0.2} & \underline{107.4 ± 0.2} & \underline{106.5 ± 0.2} \\
    & Cloned & 0.0 ± 0.1 & 0.1 ± 0.0 & -0.0 ± 0.0 & 0.3 ± 0.0 & \textbf{0.6 ± 0.0} & -0.2 ± 0.0 & -0.2 ± 0.0 \\
\cmidrule(lr){2-9}
    & \textbf{Average} & \underline{71.0} & 62.3 & 58.9 & \textbf{71.2} & \underline{69.5} & 65.8 & 67.4 \\
\bottomrule
\end{tabular}
}
\label{tab:results-adroit-hand}
\end{table}%
\begin{table}[t]
\centering
\caption{Performance on robomimic low-dimensional~\citep{mandlekar_what_2021}. TGDP, TGDP-V, and marked* (obtained from our own re-implementation) results show mean ± standard error over five trainings × 300 evaluations; higher is better. DP and DiffuserLite results are taken from~\citet{chi_diffusion_2025} and~\citet{dong_diffuserlite_2024}, respectively. Best per row in \textbf{bold}; within 5\% of the best \underline{underlined}. DP and DV outperform other approaches, including TGDP-V. TGDP-V recovers most of TGDP's gap, indicating that the base architecture accounts for the larger part of it; we hypothesize that the residual gap reflects human data's non-Markovian characteristics and blurred behavioral modes, which challenge TGDP's mode-separation assumptions.}
\resizebox{\columnwidth}{!}{
\begin{tabular}{llccccccc}
\toprule
\textbf{Environment} & \textbf{Dataset}  & \textbf{DP} & \textbf{Diffuser*} & \textbf{DD*} & \textbf{DiffuserLite} & \textbf{DV*} & \textbf{TGDP (Ours)} & \textbf{TGDP-V (Ours)} \\
\midrule
\multirow{2}{*}{Lift} 
    & Prof-Human & \textbf{100.0} & 85.7 ± 0.9 & \underline{99.1 ± 0.2} & \textbf{100.0} & \underline{99.0 ± 0.3} & 94.5 ± 0.6 & \underline{99.0 ± 0.3} \\
    & Multi-Human & \textbf{100.0} & 89.7 ± 0.8 & 18.7 ± 1.0 & -- & \underline{97.0 ± 0.4} & 84.5 ± 0.9 & 90.7 ± 0.8 \\
\cmidrule(lr){2-9}
\multirow{2}{*}{Can} 
    & Prof-Human & \textbf{100.0} & 88.1 ± 0.8 & \underline{95.9 ± 0.5} & \textbf{100.0} & \underline{97.5 ± 0.4} & 78.6 ± 1.1 & 89.1 ± 0.8 \\
    & Multi-Human & \underline{94.0} & 87.5 ± 0.9 & \underline{91.5 ± 0.7} & -- & \textbf{95.5 ± 0.5} & 68.5 ± 1.2 & 86.5 ± 0.9 \\
\cmidrule(lr){2-9}
\multirow{2}{*}{Square} 
    & Prof-Human & 89.0 & 67.4 ± 1.2 & 65.1 ± 1.2 & 81.8 & \textbf{95.7 ± 0.5} & 59.3 ± 1.3 & 88.9 ± 0.8 \\
    & Multi-Human & 81.0 & 59.7 ± 1.3 & 31.5 ± 1.2 & -- & \textbf{90.5 ± 0.8} & 41.4 ± 1.3 & 66.8 ± 1.2 \\
\cmidrule(lr){2-9}
    & \textbf{Average} & \underline{94.0} & 79.7 & 67.0 & -- & \textbf{95.9} & 71.1 & 86.8 \\
\bottomrule
\end{tabular}
}
\label{tab:results-robomimic-lowdim}
\end{table}

On robomimic low-dimensional, Diffusion Policy (DP)~\citep{chi_diffusion_2025} and DV show strong results, outperforming other approaches.
We hypothesize that the human-generated nature of this data results in dataset characteristics that differ substantially from those of the D4RL locomotion benchmark, challenging our core assumptions about well-separated behavioral modes with smooth performance surfaces (\appref{app:formalization}).
Specifically, human demonstrations often exhibit non-Markovian characteristics due to external factors like teleoperation devices, episode history, or operator-dependent strategies, violating i.i.d. assumptions~\citep{mandlekar_what_2021}. 
They further feature continuously varying proficiency levels, inconsistent strategies across demonstrators, and temporal dependencies that blur mode boundaries and increase and vary return variance.
These properties may lead to misadjusted adaptive guide scales and poorly aligned guidance directions, ultimately hindering guidance toward high-performing subspaces during diffusion sampling.
In further experiments in \appref{subapp:experiments-hyperparameter-retuning} we retune hyperparameters for the robomimic environments, but observe minimal performance improvements.
This suggests that the limitation reflects a genuine tension with our structural assumptions on this data.
However, the comparatively weak performance of DD, despite per-task tuning, suggests that these pathologies may not be specific to TGDP but also affect classifier-free-guidance-style approaches more broadly.

\subsection{Hyperparameter Optimization Burden On D4RL Locomotion}\label{subapp:experiments-hpo-burden}
\begin{figure}[t]
    \centering
    \includegraphics[width=\textwidth]{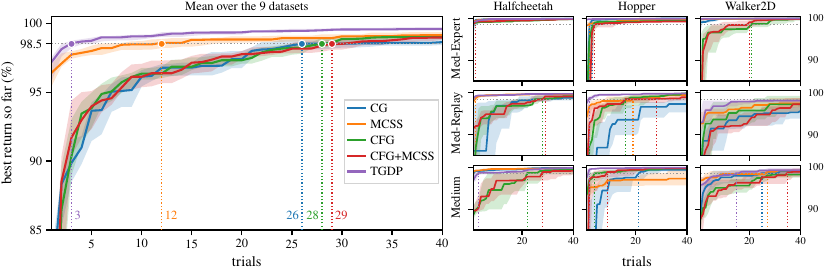}
    \caption{Hyperparameter optimization burden on D4RL locomotion. Held-out return of the best setting found so far over Optuna trials (first 20 random, then TPE), normalized to the method's best (absolute returns in \tabref{tab:results-guidance-mechanisms-locomotion}); higher is better. Left: average over datasets, median and 25--75\% range over three trainings $\times$ five searches; numbers mark the first trial at which the median reaches 98.5\%. Right: individual datasets. TGDP and MCSS find near-optimal settings within few trials, whereas CG, CFG, and CFG+MCSS require extensive search to locate their narrow, task-specific optima.}
    \label{fig:hpo-burden-locomotion}
\end{figure}
We quantify the tuning cost behind \tabref{tab:results-guidance-mechanisms-locomotion} on D4RL locomotion.
Beyond peak performance, the burden of hyperparameter optimization shapes the practical value of a guidance method on a new task, especially where each trial requires costly rollouts, such as on physical systems.
For each method and dataset, we run five Optuna~\citep{akiba_optuna_2019} searches of 40 trials (20 random, then TPE) on each of three trainings, with search ranges $s_{\text{CG}} \in [2 \cdot 10^{-4}, 1]$ (log-scale), $k \in [0, 10]$, $s_{\text{CFG}} \in [0.5, 7]$, $c \in [0.5, 1.2]$, $n \in [1, 50]$ for MCSS and $[1, 25]$ for CFG+MCSS, $s' \in [0, 40]$, and $p \in [0, 10]$.
\(\beta_\text{max}\) is fixed to 3 throughout; unlike in \tabref{tab:results-guidance-mechanisms-locomotion}, \(n\) is tuned for MCSS and CFG+MCSS here.
Each trial is evaluated on 50 episodes; a trial that outperforms the current best only replaces it if it also achieves a higher return on 100 held-out episodes, such that the held-out return of the best setting found so far never decreases and is unaffected by favorable evaluation noise.

\Figref{fig:hpo-burden-locomotion} shows this held-out return over the number of trials, normalized per method to separate the speed of convergence from the final performance level, such that 100\% corresponds to a different absolute return for each method (compared in Table~\ref{tab:results-guidance-mechanisms-locomotion}). We mark the first trial at which the median reaches 98.5\% of the method's best, approximately two standard errors of the held-out evaluation below it. 
TGDP reaches this threshold after 3 trials, as almost any setting lies on its broad high-performing plateau, and MCSS after 12 trials. 
CG, CFG, and CFG+MCSS require 26, 28 and 29 trials, respectively, and thus rely on extensive search to locate their narrow, task-specific optima.
Fixing one of the three CFG+MCSS hyperparameters to a well-performing global value and tuning the remaining two yields comparable convergence, indicating that its high burden stems from the sensitivity to parameter settings rather than from the size of the 3D search space. 
TGDP's adaptive guidance thus not only provides a robust default configuration but also reduces the cost of tuning.

\subsection{Retuning Hyperparameters On Selected Benchmarks}\label{subapp:experiments-hyperparameter-retuning}
\begin{figure}
    \centering
    \includegraphics{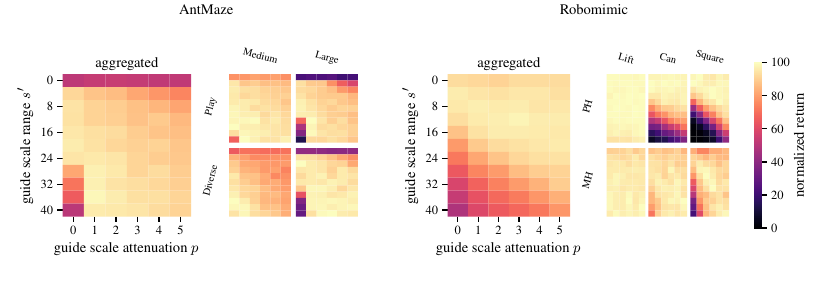}
    \caption{Hyperparameter grids for TGDP-V (guide scale range \(s'\), guide scale attenuation \(p\)) for individual antmaze (left) and robomimic (right) environments and aggregated across tasks. Colors show mean episode return normalized to the per-task maximum, averaged over three trainings × 300 evaluations; higher is better. Each benchmark exhibits a plateau of settings that optimize performance across tasks, with optima at \((s'=36, p=1)\) for antmaze and \((s'=12, p=3)\) for robomimic, recovering \(98.5\%\) and \(97.8\%\) of the per-task maxima, respectively. However, for antmaze, the plateau does not cover the default configuration tuned on D4RL locomotion (\(s'=20, p=4\)), indicating that TGDP's robustness reduces but does not eliminate per-benchmark hyperparameter retuning.}
    \label{fig:hp-grid-tgdp-v-antmaze-robomimic}
\end{figure}

Our experimental evaluations in \secref{sec:results} and \appref{subapp:experiments-manipulation-tasks} show that our TGDP framework increases the robustness of CFG approaches for return optimization, as a single set of hyperparameters approximately maximizes performance on all D4RL locomotion tasks.
In addition, this robustness lets TGDP match or surpass comparable non-hierarchical diffusion planners on several additional benchmarks, and lets the same configuration transfer to a different planner architecture without hyperparameter retuning.
However, this robustness does not extend to all tested environments (specifically, TGDP underperforms on the antmaze and robomimic benchmarks).
We here investigate whether this weaker performance stems from the default hyperparameter set not extending to all tested environments or from a more fundamental interaction of our framework with certain environment and dataset settings.
\Figref{fig:hp-grid-tgdp-v-antmaze-robomimic} displays hyperparameter grids for TGDP-V, showing both individual task performance and task-aggregated results for the antmaze (left) and robomimic (right) benchmarks.
High aggregated values indicate configurations that generalize across tasks.
The grids show that each benchmark individually exhibits a plateau of hyperparameter configurations of high performance across all tasks.
The best-performing per-benchmark hyperparameter set here is \((s'=36, p=1)\) for antmaze and \((s'=12, p=3)\) for robomimic, recovering \(98.5\%\) and \(97.8\%\) of the best per-task performance, respectively.
While these plateaus support TGDP's hyperparameter robustness, the default set optimized for the D4RL locomotion tasks (\(s'=20, p=4)\) lies at the borders of the plateau for robomimic and outside the plateau for antmaze, indicating that TGDP's robustness reduces but does not eliminate the burden of hyperparameter optimization.
\begin{table}[t]
\caption{Mean episode return ± standard error over five trainings × 300 evaluations on antmaze and robomimic for default hyperparameters (optimized on D4RL locomotion, \((s'=20, p=4)\)) and per-benchmark retuned sets \((s'=36, p=1)\) for antmaze; \((s'=12, p=3)\) for robomimic; higher is better. Retuning closes the gap to competing diffusion planners on antmaze (\tabref{tab:results-diffusion-planners}) but yields only marginal gains on robomimic, indicating that the residual gap to DV (\tabref{tab:results-robomimic-lowdim}) reflects a structural mismatch rather than miscalibrated hyperparameters.}
\centering
\resizebox{\linewidth}{!}{%
\setlength{\tabcolsep}{6pt}
\begin{tabular}{lccccc|ccccccc}
\toprule
& \multicolumn{5}{c}{AntMaze} & \multicolumn{7}{c}{Robomimic} \\
\cmidrule(lr){2-6} \cmidrule(lr){7-13}
Param. Set & Medium-Play & Medium-Div & Large-Play & Large-Div & \textbf{Avg} & Lift-PH & Lift-MH & Can-PH & Can-MH & Square-PH & Square-MH & \textbf{Avg} \\
\midrule
default   & 80.7 ± 1.0 & 70.9 ± 1.2 & 70.7 ± 1.2 & 75.8 ± 1.1 & 74.5 & 99.0 ± 0.3 & 90.7 ± 0.8 & 89.1 ± 0.8 & 86.5 ± 0.9 & 88.9 ± 0.8 & 66.8 ± 1.2 & 86.8 \\
retuned & 85.9 ± 0.9 & 83.7 ± 1.0 & 80.5 ± 1.0 & 79.3 ± 1.0 & 82.4 & 98.5 ± 0.3 & 91.5 ± 0.7 & 94.5 ± 0.6 & 85.8 ± 0.9 & 91.4 ± 0.7 & 65.1 ± 1.2 & 87.8 \\
\bottomrule
\end{tabular}%
}
\label{tab:results-retuned-antmaze-robomimic}
\end{table}
\Tabref{tab:results-retuned-antmaze-robomimic} compares mean episode return of TGDP-V ± standard error over five trainings × 300 evaluations for the default hyperparameters optimized on D4RL locomotion (\(s'=20, p=4\)) and for per-benchmark retuned sets (antmaze: \(s'=36, p=1\); robomimic: \(s'=12, p=3\)).
On the antmaze benchmark, retuning significantly improves episode returns and recovers the high performance of other diffusion planners from \tabref{tab:results-diffusion-planners}.
As suggested in \figref{fig:hp-grid-tgdp-v-antmaze-robomimic} the individual optimization on the robomimic benchmark yields minimal improvement above the default settings, retaining the performance gap between TGDP-V and DV from \tabref{tab:results-robomimic-lowdim}.
This suggests a mismatch of the robomimic dataset with our structural assumptions, as already discussed in \appref{subapp:experiments-manipulation-tasks}.

\section{Implementation Details}\label{app:implementation-details}
This appendix provides additional information about the implementation of our approach, including pseudocode of the full algorithm, hyperparameter choices, and training procedures used in our experiments. 
The goal is to facilitate reproducibility and enable readers to better understand the technical aspects of our method.
Code and configuration files are available at \url{https://github.com/lasr-lab/tgdp}.

\subsection{Algorithm}\label{subapp:implementation-algorithm}
\begin{algorithm}[H]
\caption{Temperature-Guided Diffusion Planning}
\label{algo:tgdp}
\SetAlgoLined
\DontPrintSemicolon
\KwIn{
Diffusion model \(D_\theta(\boldsymbol{\tau};\sigma,\beta)\), 
policy \(\pi_\phi(\boldsymbol{\tau})\), 
horizon \(H\), 
max. temperature \(\beta_{\max}\)
}

\BlankLine
\underline{\textbf{Training:}}

\KwIn{
Dataset \(\mathcal{D}\),
batch size \(B\), 
learning rate \(\eta\),
dropout prob. \(p_\text{drop}\),
noise distribution \(p(\sigma)\),
noise-level weights \(\lambda(\sigma)\)
}

\While{not converged}{
    Sample batch \(\{(\boldsymbol{s}_{0:H}^{(i)}, \boldsymbol{a}_{0:H}^{(i)}, g_{0}^{(i)})\}_{i=0}^{B-1} \sim \mathcal{D}\)\;

    Sample temperature \(\beta \sim \mathcal{U}(-\beta_\text{max}, \beta_\text{max})\)\;
    
    Sample number of samples for reweighting \(b \sim \text{Bin}(B,1-p_\text{drop})\)\;
    
    \ForEach{sample \(i \in 0..B-1\)}{
            
        Compute per sample \((w_i, \beta_i) \leftarrow \begin{cases} \Big(\frac{b\cdot\exp(\beta \cdot g_0^{(i)})}{{\sum_{j=0}^{b-1}}\exp(\beta\cdot g_0^{(j)})},\ \beta\Big) & \text{if } i<b \\ (1,\ 0) & \text{otherwise}\end{cases}\)\; \tcp*{Eq.~\ref{eq:temperature-sample-weights}}

        Sample sigma \(\sigma_i \sim p(\sigma)\)\;
        
        Sample noise vector \(\boldsymbol{\epsilon}_i \sim \mathcal{N}(\boldsymbol{0}, \boldsymbol{I})\)\;
                
        Extract (state-)trajectory \(\boldsymbol{\tau}_i \leftarrow \boldsymbol{s}_{0:H}^{(i)}\)\;
        
        Compute sample loss: \(\mathcal{L}_D^{(i)} \leftarrow w_i \cdot \lambda(\sigma_i) \cdot ||D_\theta(\boldsymbol{\tau}_i + \sigma_i \cdot \boldsymbol{\epsilon}_i; \sigma_i, \beta_i) - \boldsymbol{\tau}_i||_2^2\)\;  \tcp*{Eq. \ref{eq:edm-denoising-loss}}
    }
    
    Compute average loss: \(\mathcal{L}_D \leftarrow \frac{1}{B} \sum_{i=0}^{B-1} \mathcal{L}_D^{(i)}\)\;
    
    Update diffusion model: \(\theta \leftarrow \theta - \eta\nabla_\theta \mathcal{L}_D\)\;
    
    (Update policy \(\pi_\phi\)\;)  
}
\BlankLine
\underline{\textbf{Inference:}}

\KwIn{
Current state \(\boldsymbol{s}_0\),
noise schedule \(\rho(i)\), 
sampler \(S(\boldsymbol{\tau}, \boldsymbol{\tau}', \sigma, \sigma')\),
diffusion steps \(N\),
guidance scaling parameters \(s',\:p\)
}

Initial noise sample: \(\boldsymbol{\tau}_{N} \sim \rho(N)\cdot\mathcal{N}(\boldsymbol{0}, \boldsymbol{I})\)\;

State conditioning: \(\boldsymbol{\tau}_{N,0}\leftarrow \boldsymbol{s}_0\)

\ForEach{\(i \in N..1\)}{
    Get noise levels \(\sigma_i, \sigma_{i-1} \leftarrow \rho(i), \rho(i-1)\)\; 
    
    Compute low/zero/high temp. targets: \(\hat{\boldsymbol{\tau}}^{-/\circ/+}_0 \leftarrow D_\theta(\boldsymbol{\tau}_i; \sigma_i, -\beta_\text{max}/0/\beta_\text{max})\)\;

    Compute target mismatches \(\mathbf{d}_{-/+} = \mathbf{\hat{\boldsymbol{\tau}}}^{-/+}_0 - \mathbf{\hat{\boldsymbol{\tau}}}^{\circ}_0\)
    
    Compute adaptive guide scale: \(s \leftarrow 1 + s' \cdot \left[ \frac{\langle \mathbf{d}_+, -\mathbf{d}_- \rangle}{\|\mathbf{d}_+\| \cdot \|\mathbf{d}_-\|} \right]_+^p\)\; \tcp*{Eq.~\ref{eq:adaptive-guide-scale}}
    
    Denoising target: \(\hat{\boldsymbol{\tau}}_0 \leftarrow \hat{\boldsymbol{\tau}}^{\circ}_0 + s \cdot (\hat{\boldsymbol{\tau}}^{+}_0 - \hat{\boldsymbol{\tau}}^{\circ}_0)\)\; \tcp*{Eq.~\ref{eq:temperature-guided-target}}
    
    Sampling step: \(\boldsymbol{\tau}_{i-1} \leftarrow S(\boldsymbol{\tau}_i, \hat{\boldsymbol{\tau}}_0, \sigma_i, \sigma_{i-1})\)\; \tcp*{Eq.~\ref{eq:edm-probability-flow-ode}}

    State conditioning: \(\boldsymbol{\tau}_{i-1,0}\leftarrow \boldsymbol{s}_0\)
} 

(Predict action: \(\mathbf{a}_0 = \pi_\phi(\boldsymbol{\tau}_0))\)\;
\end{algorithm}

\subsection{Parameter Settings And Model Architecture}\label{subapp:implementation-parameter-settings}
\begin{table}[t]
\centering
\renewcommand{\arraystretch}{1.1}
\caption{Summary of all used hyperparameters.}
\begin{tabularx}{\columnwidth}{>{\hsize=0.22\hsize}X >{\hsize=0.78\hsize}X}
\toprule
\textbf{Component} & \textbf{Parameter Setting} \\
\midrule
\multicolumn{2}{c}{\textbf{Architecture}} \\
\midrule
Diffusion Planner network & DiT (hidden size: 256, attention heads: 8, depth: 2 [default] / 8 [antmaze], condition embedding size: 128, non-linearity: Mish, preconditioning: Karras [locomotion, maze2d] / TrajectoryKarras-Epsilon [kitchen, antmaze, adroit hand, robomimic]) \\
Classifier network \hspace{2em}(CG/MCSS only) & Half-DiT (hidden size: 256, attention heads: 8, depth: 2, non-linearity: Mish, preconditioning: Karras) \\
Policy network & 2-layer FFNN (units: 512, non-linearity: ReLU, output: Tanh) \\
Diff. policy network (TGDP-V only) & 3-layer FFNN (units: 256, non-linearity: Mish, preconditioning: Karras)\\
Horizon \(H\) & 32 \\
Jump-step stride  (TGDP-V only) & 1 [locomotion] / 2 [adroit hand, robomimic] / 4 [kitchen] / 15 [maze2d] / 25 [antmaze] \\
Plan features & States \\
\midrule
\multicolumn{2}{c}{\textbf{Sampling}} \\
\midrule
Diffusion steps \(N\) & 20\\
Noise scheduler & Karras (\(\sigma_\mathrm{min}\): 0.002, \(\sigma_\mathrm{max}\): 80, \(\rho\): 7.0) \\
\(\sigma\) distribution & RandLogLogistic (loc: 0.5, scale: 0.5, \(\sigma_\mathrm{min}\): 0.002, \(\sigma_\mathrm{max}\): 80) \\
Sampler & Euler (\(s_\mathrm{churn}\): 80, \(s_\mathrm{noise}\): 0.5 [default] / 1.0 [MCSS]) \\
Guidance & TGDP (\(s'\): 20.0, \(\beta_\text{max}\): 3.0, \(p\): 4.0)  \\
Diff. policy sampl. (TGDP-V only) & Diffusion steps: 10, sampler: DDPM, guidance: None \\
\midrule
\multicolumn{2}{c}{\textbf{Training}} \\
\midrule
Training steps & 1,000,000 \\
Batch size & 256 \\
Dropout probability & 0.25 \\
Optimizer & AdamW (lr: \(2\times10^{-4}\), weight decay: \(0.01\), cosine annealing schedule) \\
Discount factor \(\gamma\) & 0.997 \\
EMA alpha \(\alpha\) & 0.9999 (updated every step) \\
Losses & Weighted L2 (next obs. weight 10.0) \\
\bottomrule
\end{tabularx}
\label{tab:hyperparameters}
\end{table}
This appendix provides details on the model architectures, training procedures, and sampling strategies used in our experiments. 
All hyperparameter values are summarized in \tabref{tab:hyperparameters} for reproducibility.

\paragraph{Model architecture}
As diffusion backbone we use a transformer-based DiT model~\citep{peebles_scalable_2023} that has been shown to outperform other architectures such as UNets for diffusion planning~\citep{lu_what_2025}. 
To encode the noise scale, we use sinusoidal embeddings, while global conditioning is achieved via an MLP embedding. 
For classifier-guided and Monte-Carlo selection variants, we employ a Half-DiT to estimate value functions. 
The (diffusion) inverse dynamics model is implemented as a multi-layer feedforward network.
All models utilize an exponential moving average (EMA) variant during inference.

\paragraph{Diffusion sampling}
For trajectory generation, we use an Euler-Maruyama sampler.
We tried out different samplers such as the second order Heun sampler proposed in \citet{karras_elucidating_2022}, but found the difference in performance negligible.
As is common in diffusion planners, we use low temperature sampling, which encourages the generation of higher-quality samples by reducing stochasticity~\citep{ajay_is_2023}.
The exception is the planner in MCSS, which relies on broad sampling distributions.
Noise levels are scheduled according to the Karras schedule~\citep{karras_elucidating_2022}, which interpolates between minimum and maximum noise levels (linearly in \(\sigma^{1/\rho}\), \(\rho=7\)) to prioritize fine detail in later diffusion steps. 
We apply Karras scaling or epsilon data + Karras noise scaling (TrajectoryKarras-Epsilon) to adaptively normalize model inputs and outputs at each noise level, improving numerical stability and preventing gradient explosion.

\paragraph{Model training}
Model training is performed using the AdamW optimizer with initial learning rate of \(2\times 10^{-4}\), weight decay \(0.01\), and a cosine annealing schedule. 
To ensure stable training with batch-wise reweighting, we use a batch size of 256, which is larger than the typical 128. 
During training, sigma values are sampled from a random log-logistic distribution, which provides a diverse range of noise scales and encourages better generalization.
We use a simple (weighted) L2 loss to train all models.
In accordance with previous methods, we weight the first observations at time \(t+1\) with a weight of 10 to decrease errors for the first transition~\citep{dong_cleandiffuser_2024} which increases performance in a receding horizon control setting.

\section{Evaluation Environment Details}\label{app:environment-details}
\paragraph{D4RL locomotion: behavioral mode separation}
The D4RL MuJoCo locomotion datasets~\citep{fu_d4rl_2020} for hopper, halfcheetah, and walker2d provide standardized offline reinforcement learning benchmarks with three main dataset types, each reflecting a distinct data generation process:

\begin{itemize}
    \item \textbf{Medium}: Collected by running a frozen policy trained with Soft Actor-Critic (SAC) \citep{haarnoja_soft_2018} that has been stopped early during training. 
    The resulting episode distribution features mostly episodes of intermediate performance with relatively long tails towards higher or lower performance.
    The challenge here is to consistently sample from the high-performing tail of the data.
    \item \textbf{Medium-Replay}: Consists of all transitions stored in the replay buffer during the training of the medium policy.
    This dataset contains a mix of data from early (less skilled) and later (more skilled) stages of training, resulting in a broader distribution of behaviors.
    The challenge here is to avoid sampling from poorly performing behaviors while exploiting the knowledge of the episodes from the replay buffer.
    \item \textbf{Medium-Expert}: Formed by mixing equal amounts of data from the medium policy and an expert policy (SAC trained to near-optimal performance).
    This dataset provides a heterogeneous set of trajectories, combining both suboptimal and expert behaviors.
    The challenge here is to avoid the medium mode completely and consistently sample from the expert mode as it delivers consistent near-optimal performance.
\end{itemize}
These differences allow for systematic evaluation of offline RL algorithms under varying data quality and distributional scenarios.
We therefore use these datasets to develop our methodology and heavily leverage the idea of latent probabilistic modes with distinct performance statistics in our formalization in \appref{app:formalization} and experimental analysis in \appref{app:qualitative-analysis}.

\paragraph{Maze2D: Long-horizon planning}
The D4RL maze2d~\citep{fu_d4rl_2020} environments require an agent to navigate a ball with mass through two-dimensional mazes of varying complexity. 
The environments feature three maze layouts of increasing difficulty: umaze, medium, and large. 
Each layout features random initial locations and a single goal location, which counts as reached within a radius around it.
Rewards are given for reaching the goal.
This tests the agent's ability to derive long-horizon plans with delayed rewards.
We here apply the data preprocessing pipeline of~\citet{lu_what_2025}.

\paragraph{AntMaze: Combination of high- and low-level behavior}
The D4RL AntMaze~\citep{fu_d4rl_2020} environments extend the Maze2D navigation challenges by replacing the ball with a high-dimensional quadruped robot (Ant), requiring the agent to integrate low-level locomotion control with high-level navigation.
The environments feature medium and large maze layouts, each with two dataset variants that differ in the distribution of start and goal locations:
\begin{itemize}
    \item \textbf{Diverse}: Features trajectories with varied start and goal configurations, providing broad spatial coverage across the maze.
    \item \textbf{Play}: Features trajectories from a more constrained set of start and goal configurations, yielding more structured navigation data.
\end{itemize}
This environment tests the agent's ability to simultaneously stitch together subtrajectories to solve goal-reaching tasks and solve the locomotion style low-level control of the ant.
We here apply the data preprocessing pipeline of~\citet{lu_what_2025}, but do not filter out unsuccessful episodes, as we aim to learn from mixed-quality data rather than imitate successful behavior.

\paragraph{Franka kitchen: Multi-task composition}
The D4RL kitchen environment~\citep{fu_d4rl_2020} is a challenging multitask benchmark in which a 9-DoF Franka robotic arm must interact with various household objects---such as a microwave, kettle, light switch, and cabinet doors---to achieve specific goal configurations within a simulated kitchen. 
We use two of D4RL's kitchen datasets, each posing distinct compositional challenges:
\begin{itemize}
    \item \textbf{Partial}: Contains demonstrations where the four main subtasks are sometimes completed in sequence, so the task can be solved by selecting these demonstrations without stitching.
    \item \textbf{Mixed}: Features a variety of subtasks but never includes a trajectory where all four target subtasks are completed together, requiring agents to compose successful behaviors from disparate segments of demonstration data.
\end{itemize}
The environment is designed to test an agent's ability to generalize and compose relevant behaviors from complex trajectories.

\paragraph{Adroit Hand: Dexterous manipulation with multi-finger hand}
The adroit hand environments~\citep{rajeswaran_learning_2018} feature a 24-DoF Shadow Dexterous Hand performing precise manipulation tasks and requiring fine motor control.
It includes four tasks---hammer, door, pen, and relocate---each with two dataset qualities:
\begin{itemize}
    \item \textbf{Expert}: Demonstrations collected by an RL policy trained to near-optimal performance, providing high-quality reference trajectories that achieve task success consistently.
    The challenge is to accurately imitate expert dexterity.
    \item \textbf{Cloned}: An equal mixture of the human demonstrations and rollouts of a behavioral-cloning policy trained on them, resulting in mixed optimal and suboptimal behaviors.
    The challenge lies in distilling robust dexterous skills from imperfect, error-prone demonstrations.
\end{itemize}
These datasets test the ability to learn precise, high-dimensional manipulation from both optimal and noisy imitation data, making adroit hand a key benchmark for dexterous offline RL.

\paragraph{Robomimic: Object manipulation with gripper}
The robomimic datasets~\citep{mandlekar_what_2021} provide high-fidelity data from human demonstration for a Franka Emika Panda robot arm performing tabletop manipulation tasks.
While the dataset provides both low-dimensional state representations and high-dimensional image-based states, we here only utilize the former.
We focus on three tasks---lift, can, and square---each with datasets from two human performance levels:
\begin{itemize}
    \item \textbf{Proficient-Human (ph)}: Demonstrations from a highly skilled human teleoperator with efficient, near-optimal motions.
    The challenge is precise imitation of expert manipulation strategies.
    \item \textbf{Multi-Human (mh)}: Successful demonstrations from six human operators of varying proficiency, including inefficient and suboptimal trajectories.
    The challenge is robust policy learning from heterogeneous human data exhibiting diverse strategies and proficiency levels.
\end{itemize}
These datasets emphasize realistic object manipulation with human-collected data of varying quality, testing selective imitation capabilities.